\documentclass[10pt,twocolumn,letterpaper]{article}

\usepackage[pagenumbers]{cvpr} %

\usepackage{pifont}
\usepackage{colortbl}
\usepackage{tabularx}
\newcolumntype{Y}{>{\centering\arraybackslash}X}
\newcommand{\name}{\textsc{SuperArt}}
\newcommand{\R}{\mathbb{R}}

\newcommand{\RigidMotionGroup}{\mathrm{SE}(3)}
\newcommand{\cmark}{\ding{51}}
\newcommand{\xmark}{\ding{55}}
\definecolor{rankfirst}{rgb}{0.753,0.898,0.804}
\definecolor{ranksecond}{rgb}{0.894,0.933,0.745}
\definecolor{rankthird}{rgb}{0.996,0.972,0.780}

\newcommand{\cgray}{\leavevmode\color{black!55}}

\newcommand{\rvec}[1]{\mathbf{#1}}
\newcommand{\vt}{\rvec{t}}
\newcommand{\vu}{\rvec{u}}
\newcommand{\vx}{\rvec{x}}
\newcommand{\vv}{\rvec{v}}
\newcommand{\vq}{\rvec{q}}

\newcommand{\vomega}{\boldsymbol{\omega}}

\newcommand{\NumPoints}{N}
\newcommand{\NumPrim}{P}
\newcommand{\NumStates}{K}

\newcommand{\PrimIdx}{p}
\newcommand{\StateIdx}{k}
\newcommand{\AnchorIdx}{a}
\newcommand{\AssignMatrix}{W}
\newcommand{\pc}{\mathcal{P}}
\newcommand{\PrimitiveSet}{\mathcal{S}}

\newcommand{\FeatureDim}{D}
\newcommand{\SQTokens}{\mathrm{t}_{\mathrm{SQ}}}
\newcommand{\RefinedSQTokens}{\hat{\mathrm{t}}_{\mathrm{SQ}}}
\newcommand{\MotionTokens}{\mathrm{t}_{\mathrm{M}}}
\newcommand{\MotionToken}[1]{\mathrm{t}_{\mathrm{M},#1}}
\newcommand{\GroupMotionToken}[1]{\mathrm{t}_{\mathrm{G},#1}}

\newcommand{\SQEncoder}{\mathcal{E}_{\mathrm{SQ}}}

\newcommand{\GroupDecoder}{\mathcal{D}_{\mathrm{G}}}
\newcommand{\SQHead}{\mathcal{H}_{\mathrm{SQ}}}
\newcommand{\MotionHead}{\mathcal{H}_{\mathrm{S}}}
\newcommand{\MotionAmountHead}{\mathcal{H}_{\theta}}

\newcommand{\NumGroups}{G}
\newcommand{\GroupIdx}{g}
\newcommand{\MotionGroupMatrix}{M}

\newcommand{\vtheta}{\Theta}
\newcommand{\existparm}{\mathbf{e}}
\newcommand{\Network}{f}

\newcommand{\Rotation}{R}
\newcommand{\translation}{\vt}

\newcommand{\DeltaPose}{\Delta T}

\newcommand{\lrecon}{\mathcal{L}_{\mathrm{recon}}}
\newcommand{\lmotion}{\mathcal{L}_{\mathrm{motion}}}
\newcommand{\lgrouping}{\mathcal{L}_{\mathrm{group}}}
\newcommand{\liou}{\mathcal{L}_{\mathrm{IoU}}}
\newcommand{\lsdf}{\mathcal{L}_{\mathrm{SDF}}}
\newcommand{\lexist}{\mathcal{L}_{\mathrm{exist}}}
\newcommand{\lsparsity}{\mathcal{L}_{\mathrm{sparsity}}}
\newcommand{\loverlap}{\mathcal{L}_{\mathrm{overlap}}}
\newcommand{\lrigid}{\mathcal{L}_{\mathrm{rigid}}}
\newcommand{\rpc}{\mathcal{R}_{\text{p-c}}}

\newcommand{\ltto}{\mathcal{L}_{\mathrm{TTO}}}
\newcommand{\lcd}{\mathcal{L}_{\mathrm{CD}}}
\newcommand{\rupdate}{\mathcal{R}_{\Delta}}

\newcommand{\ScrewAxis}{S}
\newcommand{\ScrewPitch}{h}
\newcommand{\JointDisp}{\theta}

\usepackage{tikz}
\usepackage{tikz-3dplot}
\usetikzlibrary{arrows.meta, fit, patterns, patterns.meta, shapes.geometric}
\DeclareRobustCommand{\toksym}[1]{\tikz[baseline=-0.6ex]{%
  \definecolor{toksymfill}{HTML}{#1}%
  \draw[line width=0.45pt, fill=toksymfill, rounded corners=0.6pt] (-0.09cm,-0.09cm) rectangle (0.09cm,0.09cm);}}
\DeclareRobustCommand{\copysym}{\tikz[baseline=-0.6ex]{%
  \draw[line width=0.45pt, fill=white, rounded corners=0.6pt] (-0.04cm,-0.04cm) rectangle (0.11cm,0.11cm);%
  \draw[line width=0.45pt, fill=white, rounded corners=0.6pt] (-0.11cm,-0.11cm) rectangle (0.04cm,0.04cm);}}
\DeclareRobustCommand{\motionopsym}[2]{\tikz[baseline=-0.6ex]{%
  \node[draw=black, line width=0.5pt, fill=white, minimum size=0.28cm,
    inner sep=0pt, outer sep=0pt, font=\sffamily\fontsize{7.5}{7.5}\selectfont, #1] {#2};}}
\DeclareRobustCommand{\motionconcatsym}{%
  \motionopsym{circle}{C}}
\usepackage{amsmath}

\definecolor{cvprblue}{rgb}{0.21,0.49,0.74}
\usepackage[pagebackref,breaklinks,colorlinks,allcolors=cvprblue]{hyperref}
\hypersetup{
    pdftitle={SuperArt: Articulated Object Decomposition with Consistent Superquadrics},
    pdfauthor={Daeun Lee, Minkyun Seo, Tiago Novello, Elisabetta Fedele, Jaesik Park, Francis Engelmann}
} %

\def\confName{CVPR}
\def\confYear{2027}

\title{\name{}: Articulated Object Decomposition with Consistent Superquadrics}

\author{
Daeun Lee$^{1}$ \hspace{7px} Minkyun Seo$^{1}$ \hspace{7px} Tiago Novello$^{2}$\\
Elisabetta Fedele$^{3}$ \hspace{7px} Jaesik Park$^{1}$\thanks{Co-corresponding authors.} \hspace{7px} Francis Engelmann$^{4\dagger}$\\
{\small $^{1}$Seoul National University \hspace{10px} $^{2}$IMPA \hspace{10px} $^{3}$ETH Zurich \hspace{10px} $^{4}$USI Lugano}
}

\begin{document}
\setcounter{footnote}{1}
\maketitle
\begin{abstract}
Superquadric decomposition provides compact and interpretable representations of 3D objects.
Recent works have explored superquadrics for jointly modeling the geometry and motion of articulated objects through per-instance optimization.
Meanwhile, current feed-forward methods process point clouds from each articulation state independently, making it difficult to obtain consistent decompositions and recover motion.
To this end, we present \name{}, a framework that jointly recovers a shared superquadric decomposition and articulated motion from multi-state point clouds.
It alternates attention within and across states to predict shared geometry and groups superquadrics that move together.
Each group is assigned a shared screw axis and state-specific joint parameters.
On PartNet-Mobility, it achieves competitive L1 Chamfer errors with less variation across states than per-state decomposition methods.
Beyond reconstruction, our superquadric representation yields more accurate articulation estimates than the baselines without primitive representations.
We further demonstrate its applicability to robotic manipulation and rearticulable object generation.

\end{abstract}

\section{Introduction}
\label{sec:intro}

Superquadrics~\cite{Barr1981SuperquadricsAA,pentland1986parts,jaklic2000segmentation} provide compact yet expressive abstractions of 3D objects using a small set of explicit parameters.
With only shape and pose parameters, a union of superquadrics can represent complex shapes.
Optimization-based methods~\cite{Solina1990RecoveryOP,chevalier2003segmentation,liu2022robust,liu2023marching,monnier2023dbw} estimate these parameters from observations through iterative fitting to each input instance, whereas learning-based methods~\cite{Paschalidou2019CVPR,Paschalidou2020CVPR,fedele2025superdec,tavernini2026superflex} predict them directly using a trained network.
However, these methods reconstruct each articulation state independently, even though the object's rigid components retain their geometry as they move.

\begin{figure}[t]
    \centering
    \definecolor{teasercheck}{RGB}{46,160,90}
    \newcommand{\teaserpanel}[3]{%
        \node[inner sep=0pt] at (#1, #2) {#3};%
    }
    \begin{tikzpicture}[x=1mm, y=1mm]
        \def\tzL{7}
        \def\tzw{18.0}
        \def\tzg{1.1}
        \def\tzh{14.6}
        \pgfmathsetmacro{\tzYin}{-3.5 - \tzh/2}
        \pgfmathsetmacro{\tzYps}{\tzYin - \tzh - 1}
        \pgfmathsetmacro{\tzYcnt}{\tzYps - \tzh/2 - 1.8}
        \pgfmathsetmacro{\tzSaH}{\tzh + 3.4}
        \pgfmathsetmacro{\tzYsa}{\tzYcnt - 3 - \tzSaH/2 - 1}
        \pgfmathsetmacro{\tzRight}{\tzL + 4*\tzw + 3*\tzg}
        \pgfmathsetmacro{\tzSaW}{2*\tzw + \tzg}
        \pgfmathsetmacro{\tzSaX}{\tzL + \tzSaW/2}
        \foreach \k/\tzN/\tzInput/\tzFlex/\tzZoom in {
            1/9/{\includegraphics[width=\tzw mm,height=\tzh mm,keepaspectratio]{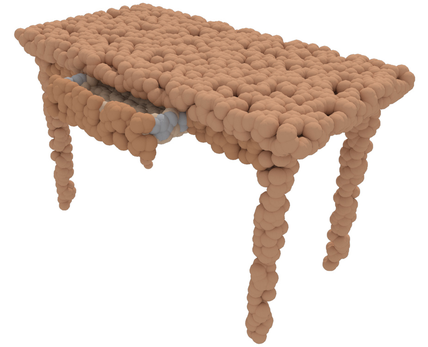}}/{\includegraphics[width=\tzw mm,height=\tzh mm,keepaspectratio]{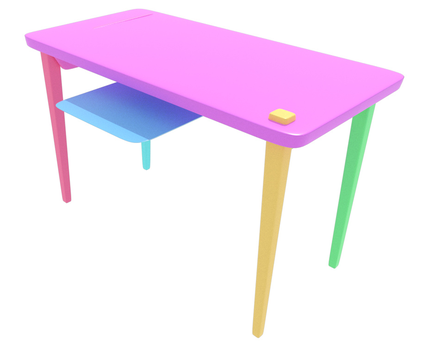}}/{\includegraphics[width=10.5mm]{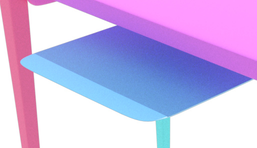}},
            2/10/{\includegraphics[width=\tzw mm,height=\tzh mm,keepaspectratio]{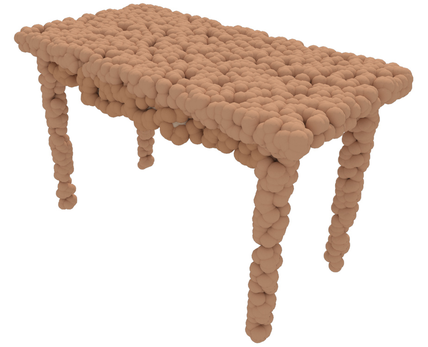}}/{\includegraphics[width=\tzw mm,height=\tzh mm,keepaspectratio]{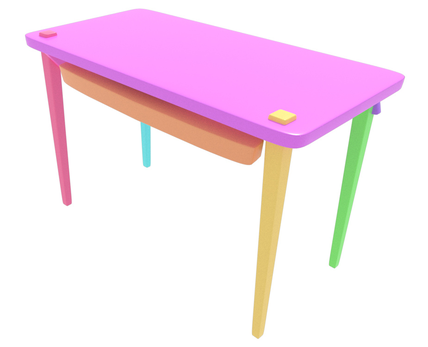}}/{\includegraphics[width=10.5mm]{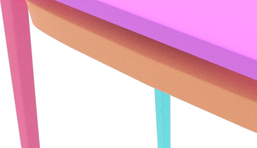}},
            3/10/{\includegraphics[width=\tzw mm,height=\tzh mm,keepaspectratio]{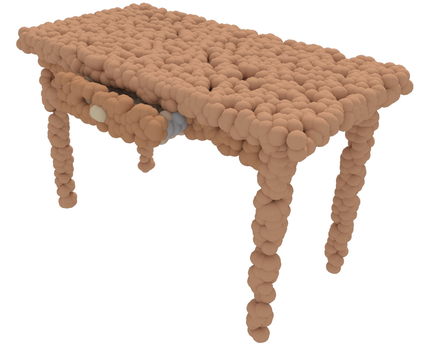}}/{\includegraphics[width=\tzw mm,height=\tzh mm,keepaspectratio]{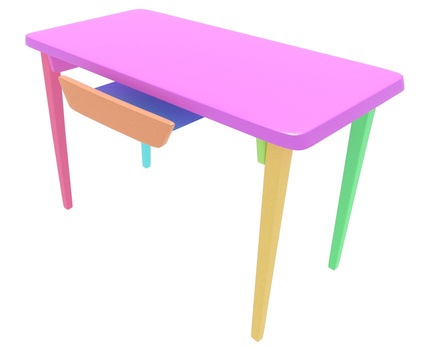}}/{\includegraphics[width=10.5mm]{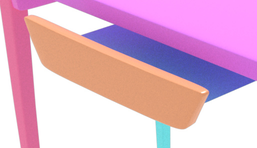}},
            4/9/{\includegraphics[width=\tzw mm,height=\tzh mm,keepaspectratio]{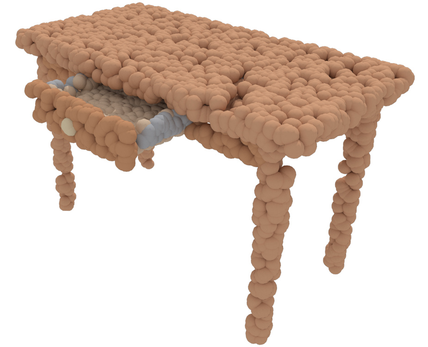}}/{\includegraphics[width=\tzw mm,height=\tzh mm,keepaspectratio]{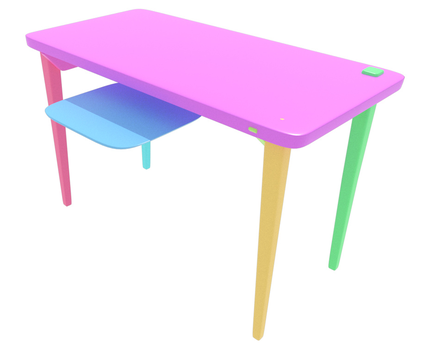}}/{\includegraphics[width=10.5mm]{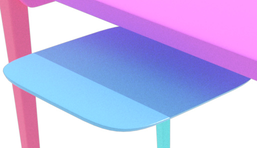}}
        } {
            \pgfmathsetmacro{\tzX}{\tzL + \tzw/2 + (\k - 1)*(\tzw + \tzg)}
            \node[font=\footnotesize, anchor=base, inner sep=0pt] at (\tzX, -2.4) {State \k};
            \teaserpanel{\tzX}{\tzYin}{\tzInput}
            \teaserpanel{\tzX}{\tzYps}{\tzFlex}
            \draw[red!75!black, line width=0.9pt] (\tzX - \tzw/2 + 0.10*\tzw, \tzYps + \tzh/2 - 0.19*\tzh) rectangle (\tzX - \tzw/2 + 0.48*\tzw, \tzYps + \tzh/2 - 0.46*\tzh);
            \node[inner sep=0pt, anchor=south east, fill=white] (tzzoom)
                at (\tzX + \tzw/2 - 0.3, \tzYps - \tzh/2 + 0.3) {\tzZoom};
            \draw[red!75!black, line width=0.9pt] (tzzoom.south west) rectangle (tzzoom.north east);
            \node[font=\scriptsize, inner sep=0pt] at (\tzX, \tzYcnt) {\tzN{} superquadrics};
        }
        \node[rotate=90, font=\footnotesize, inner sep=0pt, align=center] at (3, \tzYin) {Input\\point clouds};
        \node[rotate=90, font=\footnotesize, inner sep=0pt] at (3, \tzYps - 0.9) {SuperFlex~\cite{tavernini2026superflex}};
        \node[rotate=90, font=\footnotesize, inner sep=0pt] at (3, \tzYsa) {\textbf{\name{}}};
        \foreach \k/\tzOurs in {
            1/{\includegraphics[width=\tzw mm,height=\tzh mm,keepaspectratio]{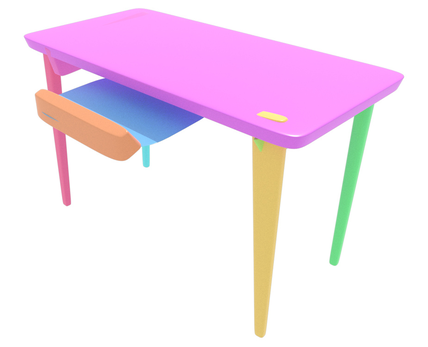}},
            2/{\includegraphics[width=\tzw mm,height=\tzh mm,keepaspectratio]{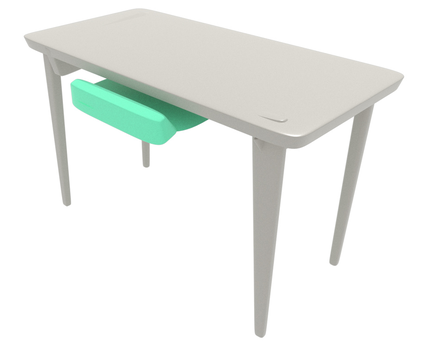}},
            3/{\includegraphics[width=\tzw mm,height=\tzh mm,keepaspectratio]{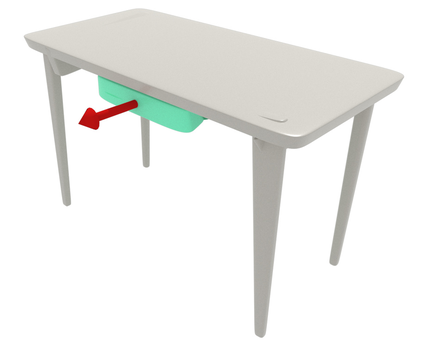}}
        } {
            \pgfmathsetmacro{\tzX}{\tzL + (2*\k - 1)*(\tzRight - \tzL)/6}
            \teaserpanel{\tzX}{\tzYsa + 1.7}{\tzOurs}
        }
        \pgfmathsetmacro{\tzYcap}{\tzYsa - \tzSaH/2 + 0.4}
        \pgfmathsetmacro{\tzSix}{(\tzRight - \tzL)/6}
        \node[font=\scriptsize, inner sep=0pt, anchor=base] at (\tzL + \tzSix, \tzYcap) {Shared superquadrics};
        \node[font=\scriptsize, inner sep=0pt, anchor=base] at (\tzL + 3*\tzSix, \tzYcap) {Motion groups};
        \node[font=\scriptsize, inner sep=0pt, anchor=base] at (\tzL + 5*\tzSix, \tzYcap) {Screw axes};
    \end{tikzpicture}
    \caption{We propose \name{}, an approach that jointly recovers shared superquadrics, motion groups, and joint parameters from multi-state point clouds.
    The input point clouds are colored for visualization, and \name{} uses only their 3D coordinates.}
    \label{fig:teaser}
\end{figure}

More recently, optimization-based methods~\cite{yu2026dprism,artykov2026aip} have extended superquadric modeling to articulated objects observed in video sequences, demonstrating their potential for jointly recovering geometry and motion.
However, these methods require expensive per-instance optimization for each new sequence.
Meanwhile, applying feed-forward superquadric decomposition~\cite{fedele2025superdec,tavernini2026superflex} independently to each articulation state can yield inconsistent decompositions, making it difficult to establish correspondences across states and recover motion.
This motivates us to extend these methods to jointly predict geometry and articulated motion from multi-state point clouds.
Such prediction requires integrating information across states to recover a shared superquadric decomposition and identify motion groups of superquadrics that move together.

To address this problem, we introduce \name{}, a feed-forward framework for state-consistent superquadric decomposition of articulated objects.
Our model aligns superquadric features through alternating attention within and across states to jointly predict shared canonical geometry and group-wise rigid motions.
Each motion group has a shared screw axis and state-specific joint parameters, while its superquadrics retain their intrinsic geometry across states.
We use these predictions to initialize multi-state test-time optimization (TTO), which further refines geometry and motion in only a few seconds.

Experiments on PartNet-Mobility~\cite{xiang2020sapien} show that \name{} achieves competitive reconstruction accuracy with lower cross-state error variation than the evaluated per-state decomposition methods.
The same representation also supports more accurate motion group segmentation and motion recovery than the evaluated articulation baselines.
Beyond reconstruction, the recovered geometry and group-wise motions support robotic manipulation and guide the generation of rearticulable objects for simulation.

In summary, our key contributions are the following:
\begin{itemize}
    \item We formulate state-consistent superquadric decomposition from unordered multi-state point clouds.
    The representation shares primitive geometry across articulation states and groups superquadrics that move together.
    \item We introduce a feed-forward model that alternates attention within and across states to predict the shared decomposition and group-wise screw motions, with multi-state test-time optimization for refinement.
    \item We demonstrate that our unified representation of superquadric geometry and group-wise screw motion supports robotic manipulation and rearticulable object generation.
\end{itemize}

\section{Related Work}

\subsection{Superquadric Decomposition}

Superquadrics have long been used as compact parametric representations for shape abstraction and part-based modeling~\cite{Barr1981SuperquadricsAA,terzopoulos1990dynamic,jaklic2000segmentation}.
Optimization-based approaches fit primitive shape and pose parameters to each input instance~\cite{Solina1990RecoveryOP,liu2022robust,wu2022primitive,zhao2026holistic}.
Recent fitting methods further use signed distance fields and structural priors to guide primitive placement and decomposition~\cite{liu2023marching,wang2025lightsq,wu2026hitops}.
Learning-based methods instead predict superquadric decompositions directly from observations~\cite{Paschalidou2019CVPR,Paschalidou2020CVPR,liu2023ddm,liu2023deformer,li2025repeatable}.
In particular, SuperDec~\cite{fedele2025superdec} demonstrates feed-forward scene decomposition with superquadrics, while SuperFlex~\cite{tavernini2026superflex} improves the flexibility of the representation through additional deformations.
While superquadrics are suitable for representing articulated objects as they preserve their intrinsic geometry under rigid motion, these methods still process each articulation state independently.
In contrast, \name{} jointly predicts a shared superquadric decomposition across multiple states of the same object.

\subsection{Superquadric-based Articulation Modeling}

Early work used superquadric models for articulated motion tracking~\cite{metaxas1991constrained} and kinematic skeleton recovery~\cite{theobalt2004marker}.
Recently, Watch It Move~\cite{noguchi2022watch} combines ellipsoids with an implicit representation to recover articulated structure from multi-view video and reanimate objects.
D-Prism~\cite{yu2026dprism} couples moving superquadrics with surface-bound 3D Gaussians to reconstruct dynamic geometry and appearance from monocular video.
Similarly, Articulation in Prime~\cite{artykov2026aip} recovers articulated parts from monocular video by grouping superquadrics under screw-based joint motions.
These methods, however, recover geometry and motion through per-instance optimization over video sequences.
\name{} instead jointly predicts articulated motion from multi-state point clouds in a feed-forward manner.

\subsection{Screw-based Articulation Modeling}

Prior methods recover articulation by modeling revolute and prismatic joints separately~\cite{li2020ancsh,jiang2022ditto,liu2023paris,weng2024digitaltwinart,liu2025artgs,wu2025reartgs,li2026particulate,lee2026rest2art}.
Screw theory~\cite{lynch2017modern} instead provides a unified motion representation for both joint types, as explained in \cref{sec:prelim_screw}.
Using this unified representation, ScrewNet~\cite{jain2021screwnet} estimates single-joint articulation models from depth image sequences without assuming the joint type.
ReArt~\cite{liu2023reart} applies this formulation to point-cloud sequences, jointly optimizing part segmentation, rigid transformations, and kinematics to recover rearticulable models.
More recently, ScrewSplat~\cite{kim2025screwsplat} and REArtGS++~\cite{wu2026reartgspp} integrate screw motion with 3D Gaussian Splatting~\cite{kerbl3Dgaussians} to jointly recover geometry and articulation from RGB observations.
Articulation in Prime~\cite{artykov2026aip} also estimates articulation by fitting superquadric proxies to video observations using screw parameters.
Building on this formulation, we model both revolute and prismatic motion using unified group-wise screw parameters.

\section{Preliminaries}
\label{sec:prelim}
We first introduce \emph{superquadrics}~\cite{Barr1981SuperquadricsAA}, which we use to represent object geometry, and \emph{screw theory}~\cite{lynch2017modern}, which we use to describe how object parts move.

\subsection{Superquadrics}
\label{sec:prelim_sq}

Superquadrics are geometric primitives parameterized by positive scales \(\mathbf{s}=(s_x,s_y,s_z)\), which control their size along each axis, and shape exponents \(\boldsymbol{\epsilon}=(\epsilon_1,\epsilon_2)\), which control their roundness.
In their canonical pose, superquadric surface points \(\mathbf{u}\in\mathbb{R}^3\) satisfy
\begin{equation}
\label{eq:superquadric_surface}
F(\mathbf{u};\mathbf{s},\boldsymbol{\epsilon})=
\left(
\left|\frac{u_x}{s_x}\right|^{\frac{2}{\epsilon_2}}
+
\left|\frac{u_y}{s_y}\right|^{\frac{2}{\epsilon_2}}
\right)^{\frac{\epsilon_2}{\epsilon_1}}
+
\left|\frac{u_z}{s_z}\right|^{\frac{2}{\epsilon_1}}
=1.
\end{equation}
Following SuperFlex~\cite{tavernini2026superflex}, we extend these primitives with tapering and bending, denoting their composition by \(D_{\boldsymbol{\tau},\boldsymbol{\beta}}\).
Tapering \(\boldsymbol{\tau}=(\tau_x,\tau_y)\) widens or narrows cross-sections in the \(x\)- and \(y\)-directions as a function of height \(u_z\).
Bending \(\boldsymbol{\beta}=(\beta_x,\beta_y,\beta_z)\) comprises pairs \(\beta_j=(k_j,\alpha_j)\), where \(k_j\) controls curvature and \(\alpha_j\) controls bending direction for each axis \(j\in\{x,y,z\}\).
A canonical surface point \(\mathbf{u}\) is deformed, then rotated and translated into scene coordinates:
\begin{equation}
\label{eq:superquadric_transform}
\mathbf{x}
=
\mathbf{R}\,D_{\boldsymbol{\tau},\boldsymbol{\beta}}(\mathbf{u})
+\mathbf{t},
\end{equation}
where \(\mathbf{R}\in\mathrm{SO}(3)\) and \(\mathbf{t}\in\mathbb{R}^3\) define its pose.
Each primitive is described by only 19 scalar parameters: 3 each for translation, rotation, and scale, 2 each for shape and tapering, and 6 for bending.

\subsection{Screw Theory}
\label{sec:prelim_screw}
\begin{figure}[t]
    \centering
    \captionsetup[subfigure]{font=small,skip=2pt}
    \definecolor{screwglyph}{rgb}{0.17,0.24,0.33}
    \begin{subfigure}[b]{0.447\linewidth}
        \centering
        \parbox[c][25mm][c]{\linewidth}{
            \centering
            \begin{tikzpicture}
                \node[inner sep=0pt, anchor=south west] (img) at (0, 0) {\includegraphics[height=23.5mm]{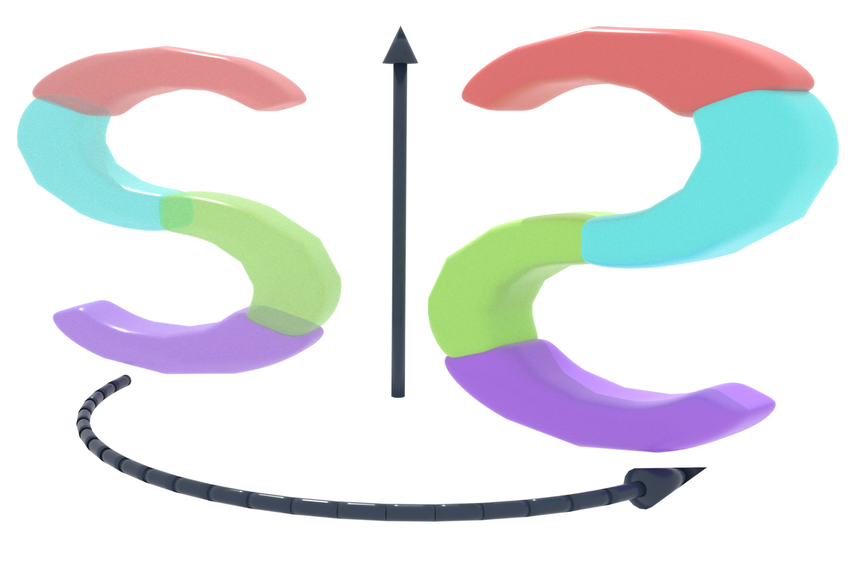}};
                \begin{scope}[x={(img.south east)}, y={(img.north west)}, every node/.style={inner sep=0pt, text=screwglyph}]
                    \node[anchor=east, font=\fontsize{9.71pt}{9.71pt}\selectfont] at (0.4477, 0.9001) {$\vomega$};
                    \node[anchor=west, font=\fontsize{9.71pt}{9.71pt}\selectfont] at (0.8131, 0.0993) {$\JointDisp$};
                \end{scope}
            \end{tikzpicture}}
        \caption{Revolute: $\vv=\mathbf{0}$}
    \end{subfigure}\hfill
    \begin{subfigure}[b]{0.533\linewidth}
        \centering
        \parbox[c][25mm][c]{\linewidth}{%
            \centering
            \begin{tikzpicture}
                \node[inner sep=0pt, anchor=south west] (img) at (0, 0) {\includegraphics[height=23.5mm]{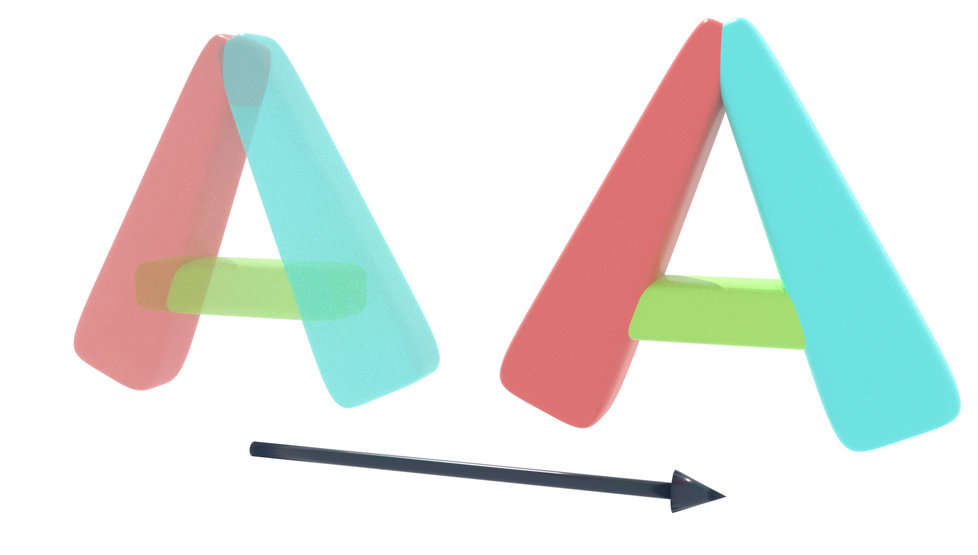}};
                \begin{scope}[x={(img.south east)}, y={(img.north west)}, every node/.style={inner sep=0pt, text=screwglyph}]
                    \node[anchor=west, font=\fontsize{10.22pt}{10.22pt}\selectfont] at (0.7575, 0.1051) {$\vv$};
                    \node[anchor=east, font=\fontsize{10.22pt}{10.22pt}\selectfont] at (0.2416, 0.1913) {$\JointDisp$};
                \end{scope}
            \end{tikzpicture}}
        \caption{Prismatic: $\vomega=\mathbf{0}$}
    \end{subfigure}
    \caption{\textbf{Revolute and Prismatic Motions as Screw Motions.}
    Representative motions of articulated objects can be expressed as screw parameters.
    }
    \label{fig:screw-theory}
\end{figure}

Screw theory represents a 3D rigid motion as a single screw motion that combines rotation about an axis with translation along the same axis~\cite{lynch2017modern}.
A motion is specified by a normalized 6D screw axis $\ScrewAxis=(\vomega^\top,\vv^\top)^\top\in\R^6$ and a one-dimensional joint parameter $\JointDisp\in\R$.
The vectors $\vomega$ and $\vv$ encode its angular and linear components, respectively, with matrix representation
\begin{equation}
\label{eq:screw_matrix}
[\ScrewAxis]=\begin{bmatrix}
[\vomega]_\times&\vv\\
\mathbf 0^\top&0
\end{bmatrix}\in\R^{4\times 4},
\end{equation}
where $[\vomega]_\times\in\R^{3\times 3}$ is the skew-symmetric matrix.
The exponential and logarithm maps convert between this screw representation and a rigid transformation:
\begin{equation}
\label{eq:screw_transport}
\DeltaPose(\JointDisp)=\exp([\ScrewAxis]\JointDisp)=\begin{bmatrix}
\Delta\Rotation(\theta)&\Delta\translation(\theta)\\
\mathbf 0^\top&1
\end{bmatrix}\in\RigidMotionGroup.
\end{equation}
Representative examples include revolute and prismatic motions, as illustrated in \cref{fig:screw-theory}.
The joint parameter $\JointDisp$ is the joint angle for revolute joints and the translation distance for prismatic joints.
Further details are provided in~\cref{sec:supp_screw}.

\begin{figure*}[t]
    \centering
    \includegraphics[width=\textwidth]{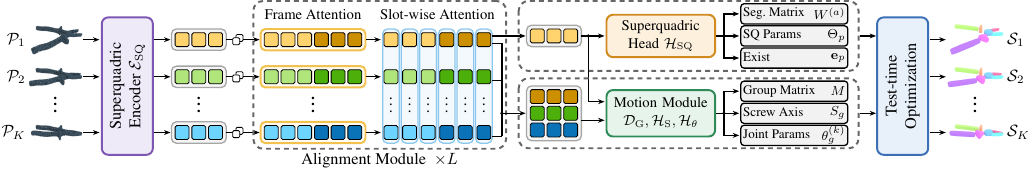}
    \caption{\textbf{Overview of the \name{} Pipeline.}
    Light tokens (\toksym{FFD36E}) represent superquadric tokens, and dark tokens (\toksym{CC8F00}) represent motion tokens.
    Here, yellow indicates the reference state $\pc_1$, while green and blue indicate $\pc_2$ and $\pc_{\NumStates}$.
    The symbol \copysym{} denotes copying superquadric tokens to initialize motion tokens.
    The alignment module alternates between frame- and slot-wise attention and is repeated $L$ times.
    }
    \label{fig:method-model}
\end{figure*}

\section{Method}
\label{sec:method}

Given multi-state point clouds, \name{} predicts a shared superquadric decomposition and group-wise rigid motions.
We formalize the problem in \cref{sec:method-problem}, present our architecture in \cref{sec:method-nn}, and describe training in \cref{sec:method-training}.

\subsection{Problem Statement}
\label{sec:method-problem}
The input is a set of $\NumStates$ point clouds $\{\pc_{\StateIdx}\}_{\StateIdx=1}^{\NumStates}$, where $\pc_{\StateIdx} \in \R^{\NumPoints \times 3}$ is a point cloud of $\NumPoints$ points depicting the object at articulation state $\StateIdx$.
We assume neither temporal ordering nor point correspondences across articulation states.
\name{} predicts a shared set of up to $\NumPrim$ superquadrics and their relative motions across articulation states.
We formulate this prediction as the mapping:
\begin{equation}
\label{eq:network_output}
\Network\bigl(\{\pc_{\StateIdx}\}_{\StateIdx=1}^{\NumStates}\bigr)=\left\{\left(\vtheta_{\PrimIdx},\existparm_{\PrimIdx},\{\DeltaPose_{\PrimIdx}^{(\StateIdx)}\}_{\StateIdx=1}^{\NumStates}\right)\right\}_{\PrimIdx=1}^{\NumPrim}.
\end{equation}
Here, $\vtheta_{\PrimIdx}$ denotes the canonical parameters of superquadric $\PrimIdx$, including its intrinsic geometry and pose in a selected observed reference state indexed by $\AnchorIdx$.
The scalar $\existparm_{\PrimIdx}\in[0,1]$ denotes its existence probability.
The relative motion $\DeltaPose_{\PrimIdx}^{(\StateIdx)}\in\RigidMotionGroup$ maps superquadric $\PrimIdx$ from the reference state to articulation state $\StateIdx$ and is the identity in the reference state.
While relative motions are expressed per superquadric, our model predicts shared motions for motion groups.
We define a motion group as a set of one or more superquadrics that share the same rigid motion across the observed articulation states.
Applying these motions to the existing superquadrics yields the posed superquadric set $\PrimitiveSet_{\StateIdx}$ that reconstructs the object in articulation state $\StateIdx$.

\subsection{\name{}}
\label{sec:method-nn}
An overview of the pipeline is shown in \cref{fig:method-model}.

\paragraph{Superquadric Token Encoding.}
Our shared encoder $\SQEncoder$ combines a PVCNN~\cite{liu2019point} point encoder and a Transformer query decoder, following SuperDec~\cite{fedele2025superdec}.
For each input point cloud $\pc_{\StateIdx}$, the point encoder extracts point-wise features.
We initialize $\NumPrim$ queries with sinusoidal positional encodings, using the same encoding for a given superquadric slot index across articulation states.
Through self-attention among the queries and cross-attention to these point-wise features, the encoder produces state-specific superquadric tokens $\SQTokens^{(\StateIdx)}\in\R^{\NumPrim\times\FeatureDim}$, where $\FeatureDim$ is the feature dimension.
See~\cref{sec:supp_architecture_details} for query decoder details.

\paragraph{Cross-state Feature Alignment.}
We initialize motion tokens by copying superquadric tokens $\SQTokens^{(\StateIdx)}$, providing each superquadric slot with a corresponding motion representation.
We add learnable token-type and reference state embeddings and sinusoidal state positional encodings with a learnable scale.
We then aggregate information across the superquadric and motion tokens by alternating self-attention within each point cloud~(frame attention) and slot-wise attention across articulation states~\cite{wang2025vggt,bertasius2021timesformer}.
We define slot-wise attention as self-attention across articulation states among tokens sharing the same superquadric slot index and token type.
After cross-state feature alignment, the reference superquadric tokens $\RefinedSQTokens^{(\AnchorIdx)}$ support shared canonical prediction, while motion tokens $\{\MotionTokens^{(\StateIdx)}\}_{\StateIdx=1}^{\NumStates}$ support grouping and relative motion prediction.

\paragraph{Shared Superquadric and Group-wise Motion.}
The superquadric prediction branch $\SQHead$ decodes the shared superquadric parameters $\vtheta_{\PrimIdx}$ and existence probabilities $\existparm_{\PrimIdx}$ from the aligned reference tokens $\RefinedSQTokens^{(\AnchorIdx)}$, which aggregate geometric information across articulation states.
Following SuperDec~\cite{fedele2025superdec}, a segmentation head applies a softmax to dot products between point-wise features~\cite{liu2019point} from the reference state and projected superquadric tokens to predict the point-to-superquadric assignment matrix $\AssignMatrix^{(\AnchorIdx)}$.

\begin{figure}[t]
    \centering
    \includegraphics[width=\linewidth]{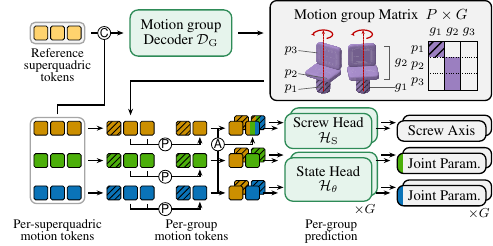}
    \caption{\textbf{Motion Module.}
    Token colors follow \cref{fig:method-model}.
    The symbols \motionconcatsym{}, \motionopsym{circle}{P}, and \motionopsym{circle}{A} denote concatenation, group-wise pooling, and averaging across states, respectively.
    }
    \label{fig:motion-detail}
\end{figure}

We model articulated motion by grouping superquadrics that move together across articulation states and predicting shared motion parameters for each motion group, as detailed in~\cref{fig:motion-detail}.
The motion group decoder $\GroupDecoder$ computes the state-shared motion group matrix $\MotionGroupMatrix\in[0,1]^{\NumPrim\times\NumGroups}$ from the reference superquadric tokens $\RefinedSQTokens^{(\AnchorIdx)}$, motion tokens from all observed states, and $\NumGroups$ learnable group tokens, analogously to the point-to-superquadric assignments.
Further details of the motion group decoder are provided in~\cref{sec:supp_architecture_details}.
We then use the motion group matrix and existence probabilities to pool per-superquadric motion tokens into per-group motion tokens:
\begin{equation}
\label{eq:group_motion_pooling}
\GroupMotionToken{\GroupIdx}^{(\StateIdx)}=
\frac{\sum_{\PrimIdx=1}^{\NumPrim}\MotionGroupMatrix_{\PrimIdx\GroupIdx}\existparm_{\PrimIdx}\MotionToken{\PrimIdx}^{(\StateIdx)}}
{\sum_{\PrimIdx=1}^{\NumPrim}\MotionGroupMatrix_{\PrimIdx\GroupIdx}\existparm_{\PrimIdx}}.
\end{equation}
Here, $\MotionToken{\PrimIdx}^{(\StateIdx)}$ denotes row $\PrimIdx$ of $\MotionTokens^{(\StateIdx)}$.
The screw head $\MotionHead$ predicts a shared screw axis $\ScrewAxis_{\GroupIdx}$ from group motion tokens averaged across states, while the state head $\MotionAmountHead$ predicts state-specific joint parameters $\JointDisp_{\GroupIdx}^{(\StateIdx)}$.
Applying the exponential map in~\cref{eq:screw_transport} yields the group-wise rigid motion
\begin{equation}
\label{eq:group_screw_motion}
\DeltaPose_{\GroupIdx}^{(\StateIdx)}=\DeltaPose_{\GroupIdx}(\JointDisp_{\GroupIdx}^{(\StateIdx)})=\exp([\ScrewAxis_{\GroupIdx}]\JointDisp_{\GroupIdx}^{(\StateIdx)}).
\end{equation}
For the reference state, we set the joint parameters to zero to ensure identity motion.
Each superquadric $\PrimIdx$ inherits the motion of the motion group maximizing $\MotionGroupMatrix_{\PrimIdx\GroupIdx}$ over $\GroupIdx$, yielding $\DeltaPose_{\PrimIdx}^{(\StateIdx)}$, which transforms its reference pose as
\begin{equation}
\label{eq:state_pose}
\begin{aligned}
\Rotation_{\PrimIdx}^{(\StateIdx)}&=\Delta\Rotation_{\PrimIdx}^{(\StateIdx)}\Rotation_{\PrimIdx},\\
\translation_{\PrimIdx}^{(\StateIdx)}&=\Delta\Rotation_{\PrimIdx}^{(\StateIdx)}\translation_{\PrimIdx}+\Delta\translation_{\PrimIdx}^{(\StateIdx)}.
\end{aligned}
\end{equation}
Here, $\Delta\Rotation_{\PrimIdx}^{(\StateIdx)}$ and $\Delta\translation_{\PrimIdx}^{(\StateIdx)}$ denote the rotation and translation components of $\DeltaPose_{\PrimIdx}^{(\StateIdx)}$, respectively.

\paragraph{Test-time Optimization.}
\label{sec:method-optim}
To further refine the network predictions, we perform multi-state test-time optimization~(TTO).
We jointly optimize the shared superquadric geometry, including tapering and bending, and group-wise motion parameters using all observed states.
We first retain superquadrics with $\existparm_{\PrimIdx}>0.5$ and keep their existence probabilities and motion group assignments fixed.
We then minimize the following objective:
\begin{equation}
\label{eq:tto_objective}
\ltto=\frac{1}{\NumStates}\sum_{\StateIdx=1}^{\NumStates}\lcd^{(\StateIdx)}+\mu_{\Delta}\rupdate.
\end{equation}
Here, $\lcd^{(\StateIdx)}$ is a bidirectional squared Chamfer loss between observed points and exterior samples of the superquadric surfaces.
Nearest-neighbor matching uses the whole object, with fixed sampling weights for the surface-to-point term.
The regularizer $\rupdate$ sums the mean squared parameter changes from the initial network predictions, with its weight controlled by $\mu_{\Delta}$.

\subsection{Training}
\label{sec:method-training}

We train \name{} with a weighted sum of reconstruction, motion, and grouping losses:
\begin{equation}
\label{eq:training_objective}
\mathcal{L}=\lambda_{\mathrm r}\lrecon+\lambda_{\mathrm m}\lmotion+\lambda_{\mathrm g}\lgrouping.
\end{equation}

\paragraph{Reconstruction.}
By combining the predicted superquadric parameters with screw motions, we obtain a decomposition for each observed articulation state.
We then average the corresponding reconstruction losses over all $\NumStates$ states, including the reference:
\begin{equation}
\label{eq:reconstruction_average}
\begin{aligned}
\lrecon={}&\frac{1}{\NumStates}\sum_{\StateIdx=1}^{\NumStates}\bigl[\lambda_{\mathrm{IoU}}\liou^{(\StateIdx)}+\lambda_{\mathrm{SDF}}\lsdf^{(\StateIdx)}\\
&+\lambda_{\mathrm e}\lexist^{(\StateIdx)}+\lambda_{\mathrm s}\lsparsity^{(\StateIdx)}+\lambda_{\mathrm o}\loverlap^{(\StateIdx)}\bigr].
\end{aligned}
\end{equation}
We follow the same loss terms as SuperFlex~\cite{tavernini2026superflex} for $\lsdf$, $\lsparsity$, and $\lexist$.
We extend IoU supervision over regions $r\in\mathcal R^{(\StateIdx)}$, with $r=0$ denoting the whole object and $r>0$ its annotated motion groups:
\begin{equation}
\label{eq:iou_reconstruction}
\liou^{(\StateIdx)}=-\sum_{r\in\mathcal R^{(\StateIdx)}}\log\!\bigl[\operatorname{softIoU}_r(U_r^{(\StateIdx)},G_r^{(\StateIdx)})+\epsilon_r\bigr].
\end{equation}
Here, $U_r^{(\StateIdx)}$ and $G_r^{(\StateIdx)}$ denote the predicted superquadric unions and ground-truth~(GT) occupancies, and $\epsilon_r$ is a numerical stabilizer.
For IoU supervision, we assign each superquadric to an annotated GT motion group using point-to-superquadric assignments $\AssignMatrix^{(\StateIdx)}$ and point-wise GT group labels, rather than the predicted matrix $\MotionGroupMatrix$.
For $r>0$, $U_r^{(\StateIdx)}$ is the union of superquadrics assigned to region $r$.
We penalize overlap both within and between annotated motion groups in $\loverlap$, as detailed in~\cref{eq:overlap_components}.

\paragraph{Motion.}
We supervise the shared screw axes $\ScrewAxis_{\GroupIdx}$ and state-specific joint parameters $\JointDisp_{\GroupIdx}^{(\StateIdx)}$ through the relative rigid motions decoded by \cref{eq:group_screw_motion}.
Each superquadric receives a GT motion group label by majority vote over the GT labels of points assigned to it through $\AssignMatrix^{(\AnchorIdx)}$.
The matched group's GT relative motions then serve as the superquadric's motion targets.
The motion loss is $\lmotion=\lambda_{\mathrm{rigid}}\lrigid+\lambda_{\text{p-c}}\rpc$, where $\lrigid$ compares predicted rotations and displacements with these targets:
\begin{equation}
\label{eq:motion_supervision}
\begin{aligned}
\lrigid=\frac{1}{\NumStates}\sum_{\StateIdx=1}^{\NumStates}\mathbb{E}_{\PrimIdx\in\mathcal V_{\StateIdx}}\Bigl[
&\|\Delta\Rotation_{\PrimIdx}^{(\StateIdx)}-\Delta\Rotation_{\PrimIdx}^{*(\StateIdx)}\|_F^2/9\\
&+\|\rvec{d}_{\PrimIdx}^{(\StateIdx)}-\rvec{d}_{\PrimIdx}^{*(\StateIdx)}\|_2^2/3\Bigr].
\end{aligned}
\end{equation}
Here, $\rvec{d}_{\PrimIdx}^{(\StateIdx)}$ denotes the displacement used for translation supervision, computed as $\rvec{d}_{\PrimIdx}^{(\StateIdx)}=\Delta\Rotation_{\PrimIdx}^{(\StateIdx)}\rvec{c}_{\PrimIdx}+\Delta\translation_{\PrimIdx}^{(\StateIdx)}-\rvec{c}_{\PrimIdx}$.
We measure displacement at the center $\rvec{c}_{\PrimIdx}$ of the predicted motion group assigned to superquadric $\PrimIdx$.
We compute this center as a weighted average of superquadric centers in the reference state, using the same weights as for motion-token pooling in \cref{eq:group_motion_pooling}.
We average the loss over superquadrics whose matched GT motion groups have motion annotations for state $\StateIdx$, with $\mathcal V_{\StateIdx}$ denoting their indices.

The reference-relative parameterization does not directly constrain the relative motions between parent and child motion groups.
We therefore use GT motion group labels and parent-child annotations to select superquadric pairs for regularization.
For each pair, $\rpc$ encourages the predicted relative motions to share a screw axis across states, as detailed in~\cref{eq:screw_consistency_loss}.

\paragraph{Grouping.}
We supervise grouping using the same GT motion group labels as in motion supervision.
For each superquadric pair, the binary target $c^{*}_{\PrimIdx\PrimIdx'}$ is 1 if these labels match and 0 otherwise.
From the predicted motion group matrix $\MotionGroupMatrix$, we compute the probability that two superquadrics share a motion group as $\hat c_{\PrimIdx\PrimIdx'}=\sum_{\GroupIdx}\MotionGroupMatrix_{\PrimIdx\GroupIdx}\MotionGroupMatrix_{\PrimIdx'\GroupIdx}$.
We average the binary cross-entropy between the predicted probabilities and GT targets over distinct superquadric pairs with sufficient point support:
\begin{equation}
\label{eq:grouping_loss}
\lgrouping=\mathbb{E}_{\PrimIdx\ne\PrimIdx'}\bigl[\operatorname{BCE}(\hat c_{\PrimIdx\PrimIdx'},c^{*}_{\PrimIdx\PrimIdx'})\bigr].
\end{equation}

\section{Experiments}
\label{sec:exp}
\begin{table*}[t]
\centering
\small
\setlength{\tabcolsep}{2.5pt}
\renewcommand{\arraystretch}{1.12}
\begin{tabularx}{\textwidth}{@{}lcc|*{7}{Y}>{\columncolor{white}[\tabcolsep][0pt]}Y@{}}
\toprule
\multicolumn{3}{c|}{} & \multicolumn{3}{c}{\textbf{Reconstruction}} & \multicolumn{3}{c}{\textbf{Consistency}} & \multicolumn{1}{c}{\textbf{Sparsity}} & \multicolumn{1}{c}{\textbf{Latency}} \\
\cmidrule(lr){4-6}\cmidrule(lr){7-9}\cmidrule(lr){10-10}\cmidrule(l){11-11}
\textbf{Method} & \textbf{T\&B} & \textbf{Motion group} & \textbf{L1-s} $\downarrow$ & \textbf{L1-m} $\downarrow$ & \textbf{L1-w} $\downarrow$ & \textbf{Std-s} $\downarrow$ & \textbf{Std-m} $\downarrow$ & \textbf{Std-w} $\downarrow$ & \textbf{\#\,Prim.} $\downarrow$ & \textbf{Time} $\downarrow$ \\
\midrule
\rowcolor{black!5}
\multicolumn{11}{l}{\textit{Optimization-based, per-state}} \\
\cgray EMS~\cite{liu2022robust} & \cgray\xmark & \cgray\xmark & \cgray$6.077$ & \cgray$9.695$ & \cgray$3.612$ & \cgray$2.502$ & \cgray$3.108$ & \cgray$0.782$ & \cgray$12.809$ & \cgray$4.015$ \\
\cgray MP~\cite{liu2023marching} & \cgray\xmark & \cgray\xmark & \cgray$1.787$ & \cgray$2.245$ & \cgray$1.808$ & \cgray$0.268$ & \cgray$0.681$ & \cgray$0.207$ & \cgray$107.447$ & \cgray$559.670$ \\
\midrule
\rowcolor{black!5}
\multicolumn{11}{l}{\textit{Learning-based, per-state}} \\
SQ~\cite{Paschalidou2019CVPR} & \xmark & \xmark & $4.762$ & $7.834$ & $3.130$ & $1.079$ & $1.657$ & $0.290$ & \cellcolor{rankfirst}$\mathbf{4.000}$ & \cellcolor{rankfirst}$\mathbf{0.015}$ \\
SuperDec~\cite{fedele2025superdec} & \xmark & \xmark & \cellcolor{ranksecond}$2.727$ & \cellcolor{ranksecond}$3.417$ & $1.825$ & \cellcolor{ranksecond}$0.906$ & \cellcolor{ranksecond}$1.341$ & \cellcolor{ranksecond}$0.134$ & $6.776$ & \cellcolor{ranksecond}$2.156$ \\
SuperFlex~\cite{tavernini2026superflex} & \cmark & \xmark & $3.182$ & $4.800$ & \cellcolor{rankfirst}$\mathbf{1.718}$ & $1.395$ & $1.856$ & $0.296$ & \cellcolor{ranksecond}$4.863$ & $66.783$ \\
\midrule
\rowcolor{black!5}
\multicolumn{11}{l}{\textit{Learning-based, multi-state}} \\
\textbf{\name{} (Ours)} & \cmark & \cmark & \cellcolor{rankfirst}$\mathbf{2.268}$ & \cellcolor{rankfirst}$\mathbf{2.865}$ & \cellcolor{ranksecond}$1.740$ & \cellcolor{rankfirst}$\mathbf{0.191}$ & \cellcolor{rankfirst}$\mathbf{0.423}$ & \cellcolor{rankfirst}$\mathbf{0.038}$ & $5.824$ & $2.262$ \\
\bottomrule
\end{tabularx}
\caption{\textbf{Reconstruction on PartNet-Mobility.}
s, m, and w denote static parts, moving parts, and the whole object, respectively.
L1 and Std are scaled by $10^2$.
Time is the mean per-object processing time for all states, in seconds.
The \colorbox{rankfirst}{\textbf{best}} and \colorbox{ranksecond}{second-best} results among learning-based methods are highlighted.}
\label{tab:eval-shape}
\end{table*}

We evaluate \name{} in terms of reconstruction quality across articulation states in \cref{sec:exp-reconstruction} and articulated motion recovery in \cref{sec:exp-articulation}.
We present ablation studies in \cref{sec:exp-ablations} and demonstrate potential applications in \cref{sec:exp-applications}.

\subsection{Experimental Setup}
\label{sec:exp-setup}

\paragraph{Dataset.}
We use approximately 1.9K objects across 36 categories from PartNet-Mobility~\cite{xiang2020sapien} and Articraft~\cite{zhou2026articraft}.
We generate ground-truth occupancy annotations for these objects as described in~\cref{sec:supp_data_preparation}.
During training, we generate diverse articulation states on the fly by sampling joint configurations, rejecting those with excessive interpenetration.
For evaluation, we use the same fixed set of 12 articulation states per object across all methods.
We primarily report results on PartNet-Mobility in this section and provide results on Articraft in~\cref{sec:supp_articraft}.

\paragraph{Implementation Details.}
\label{sec:exp-implementation}
We implement \name{} with $\NumPrim=\NumGroups=16$ superquadric and motion group slots, a token dimension of $\FeatureDim=128$, and $L=4$ alignment blocks.
During training, we sample 2 to 4 articulation states per object.
We first pretrain $\SQEncoder$ and $\SQHead$ together, feeding the encoder output directly to the head.
We then jointly train the full model for 364k updates using Adam~\cite{kingma2015adam}.
We run experiments on NVIDIA RTX 4090 GPUs and an AMD EPYC 9654 CPU.
Further details are in~\cref{sec:supp_implementation}.

\subsection{Reconstruction Quality}
\label{sec:exp-reconstruction}
\begin{figure}[t]
    \centering
    \captionsetup[subfigure]{font=small,skip=2pt}
    \begin{subfigure}[t]{0.495\linewidth}
        \centering
        \includegraphics[width=\linewidth]{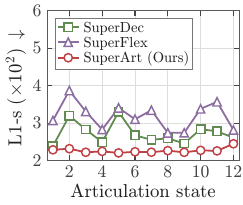}
        \captionsetup{margin={0.19430\linewidth,0.01521\linewidth}}
        \caption{Static parts}
        \label{fig:statewise-cd-static}
    \end{subfigure}\hfill
    \begin{subfigure}[t]{0.495\linewidth}
        \centering
        \includegraphics[width=\linewidth]{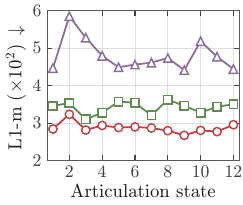}
        \captionsetup{margin={0.19430\linewidth,0.01521\linewidth}}
        \caption{Moving parts}
        \label{fig:statewise-cd-moving}
    \end{subfigure}
    \caption{\textbf{Reconstruction Across States.}
    L1 ($\times 10^{2}$) for (a) static parts and (b) moving parts on PartNet-Mobility.}
    \label{fig:statewise-cd}
\end{figure}

We compare reconstruction quality with superquadric decomposition methods, including EMS~\cite{liu2022robust}, Marching Primitives~(MP)~\cite{liu2023marching}, Superquadrics Revisited~(SQ)~\cite{Paschalidou2019CVPR}, SuperDec~\cite{fedele2025superdec}, and SuperFlex~\cite{tavernini2026superflex}.
These baselines process each articulation state independently.

\paragraph{Quantitative Evaluation.}
We measure reconstruction accuracy with L1 Chamfer distances for the whole object, static parts, and moving parts, and compactness with the mean number of active superquadrics.
Consistency is measured by the average of each object's standard deviation of L1 Chamfer distance across states.

\Cref{tab:eval-shape} shows that \name{} achieves competitive whole-object reconstruction and the lowest L1-s and L1-m among learning-based methods.
These results show that our use of motion cues enables effective decomposition of articulated objects whose rigid components undergo different motions.
In contrast, per-state methods seek the best geometric fit for each observed state without necessarily preserving the separation of static and moving parts across states.
This sensitivity is reflected in the L1 variation across states in \cref{fig:statewise-cd} and the table's consistency metrics.
The trade-off is a modest increase in the number of superquadrics relative to SuperFlex.

\paragraph{Qualitative Evaluation.}
\begin{figure*}[t]
    \centering
    \begingroup
    \small
    \setlength{\tabcolsep}{2pt}
    \renewcommand{\arraystretch}{1}
    \newcommand{\reconqualiimage}[1]{\raisebox{-0.5\height}{#1}}
    \newcommand{\reconqualilabel}[1]{\raisebox{-0.5\height}{\rotatebox{90}{#1}}}
    \begin{tabularx}{\textwidth}{@{}c*{3}{Y}@{}}
        \reconqualilabel{\shortstack{Input\\Point Cloud}}
        & \reconqualiimage{\includegraphics[width=\linewidth]{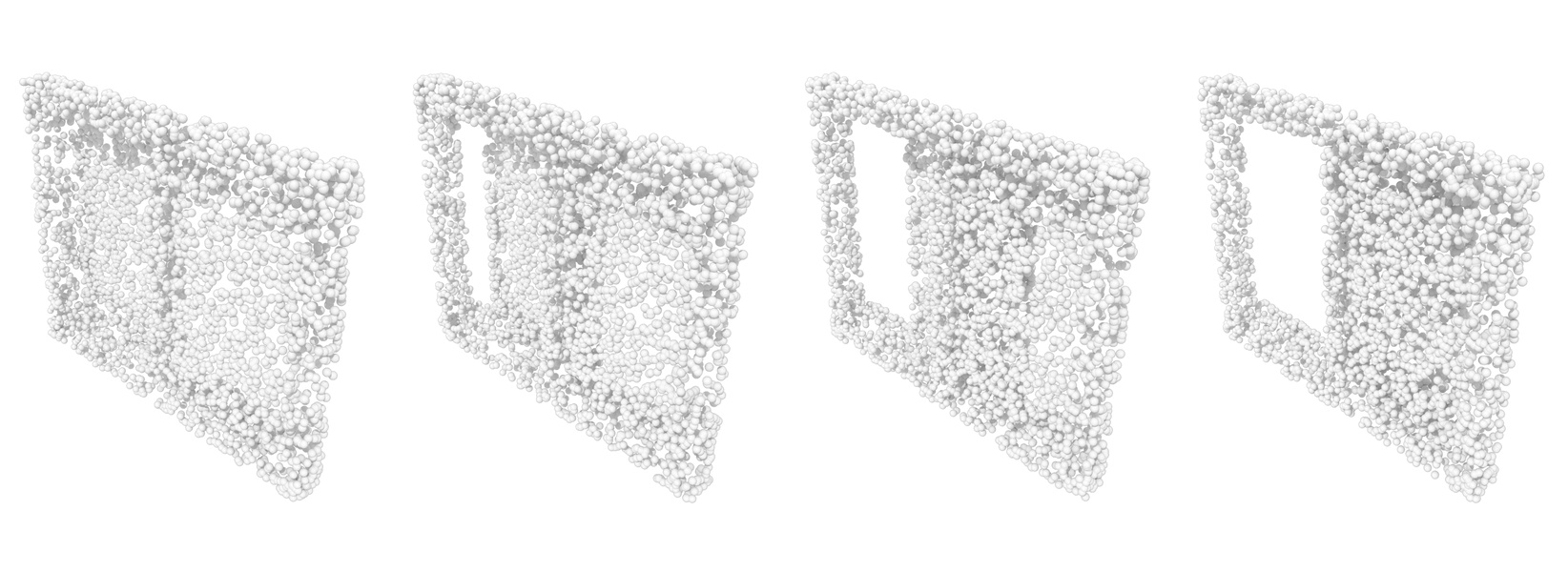}}
        & \reconqualiimage{\includegraphics[width=\linewidth]{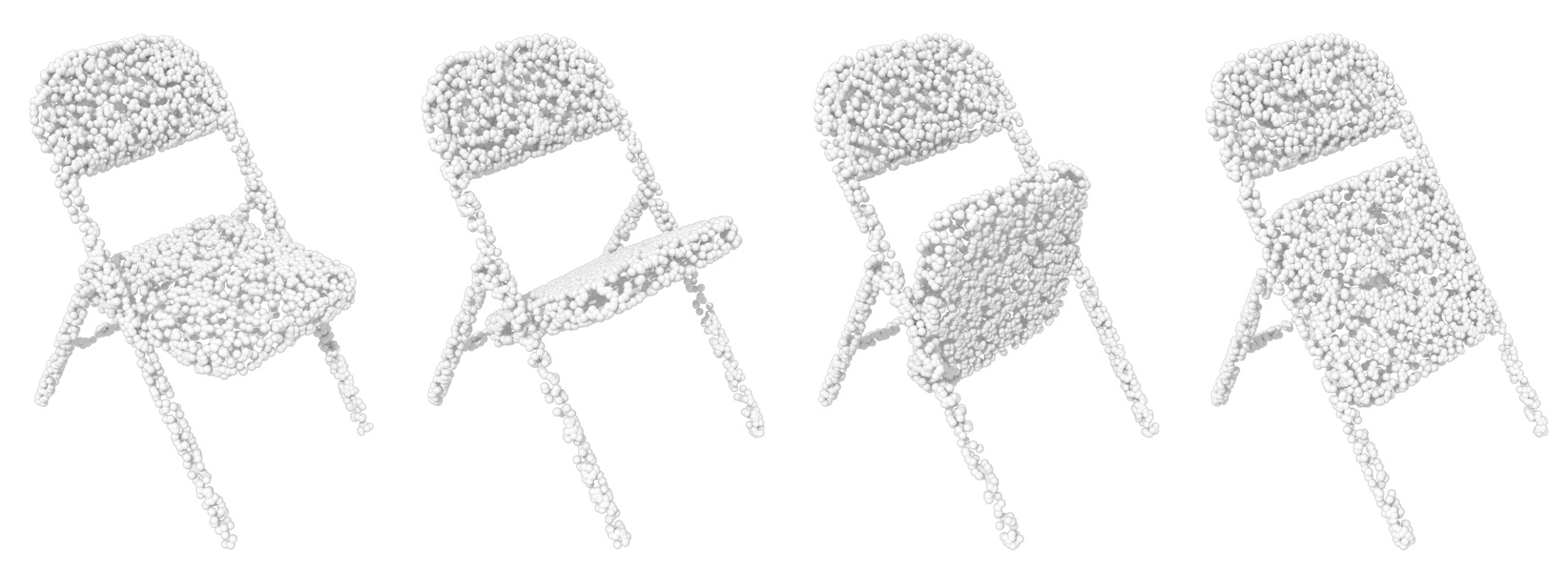}}
        & \reconqualiimage{\includegraphics[width=\linewidth]{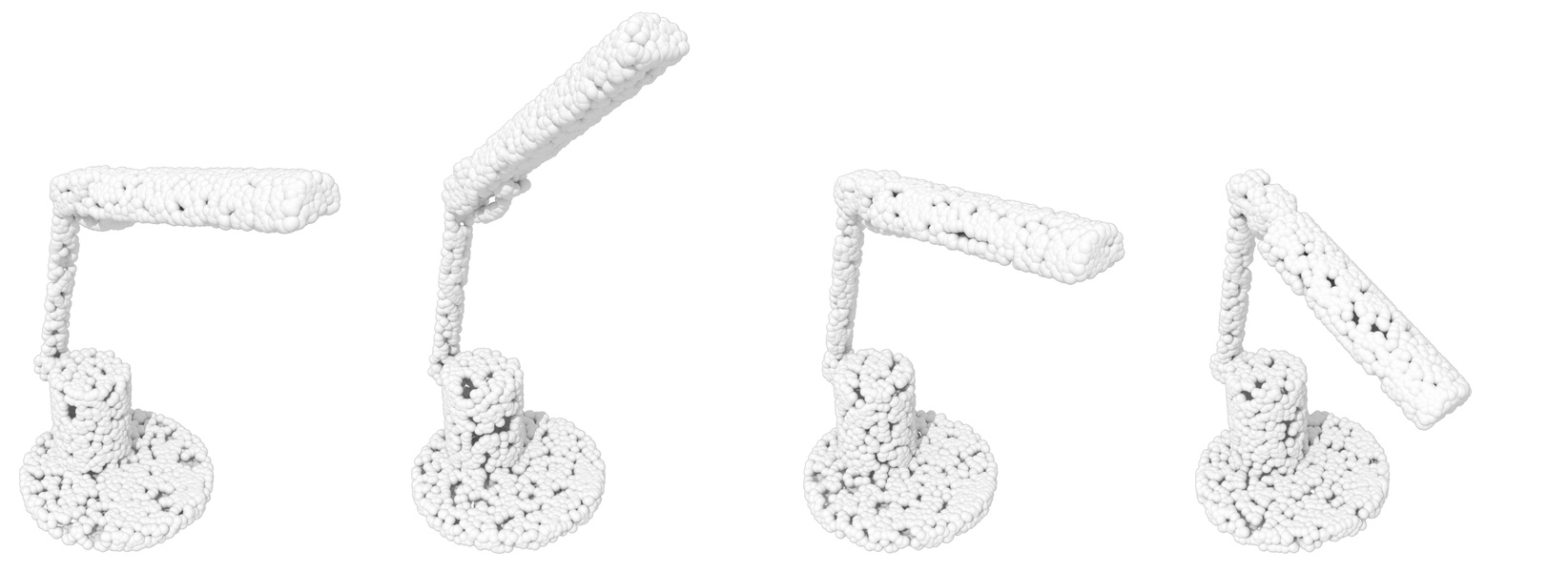}} \\ \addlinespace[2pt]
        \reconqualilabel{EMS~\cite{liu2022robust}}
        & \reconqualiimage{\includegraphics[width=\linewidth]{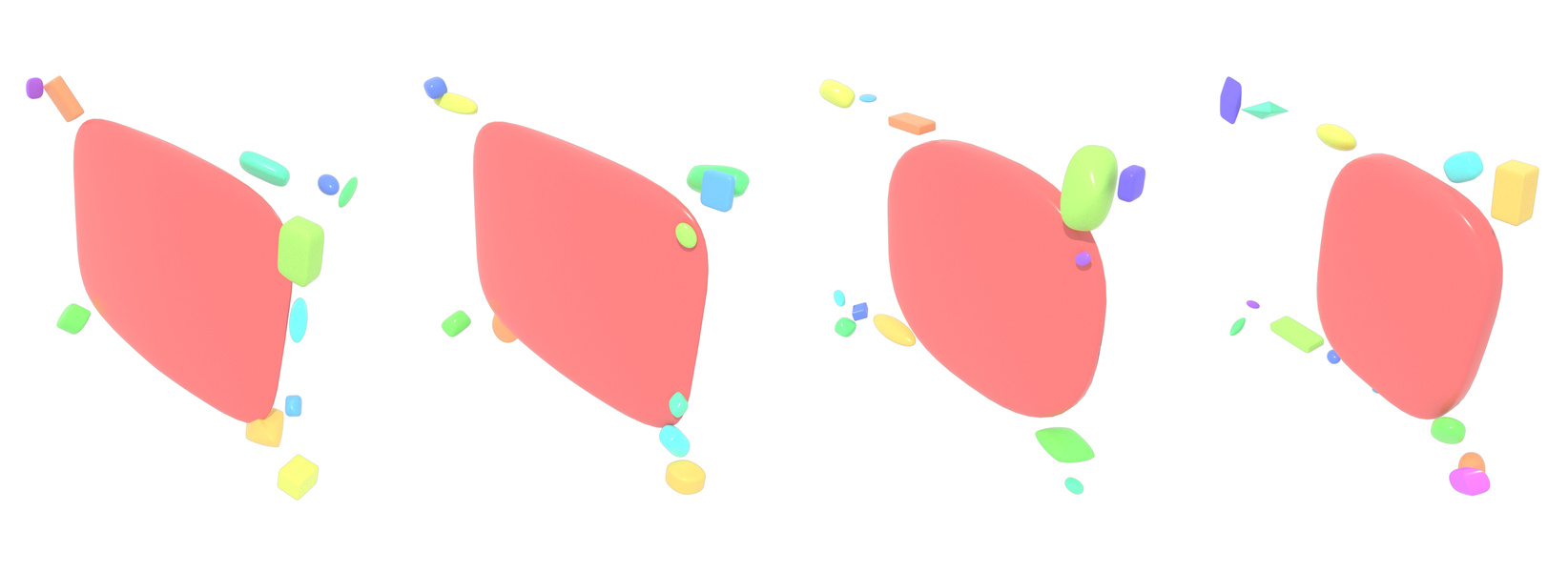}}
        & \reconqualiimage{\includegraphics[width=\linewidth]{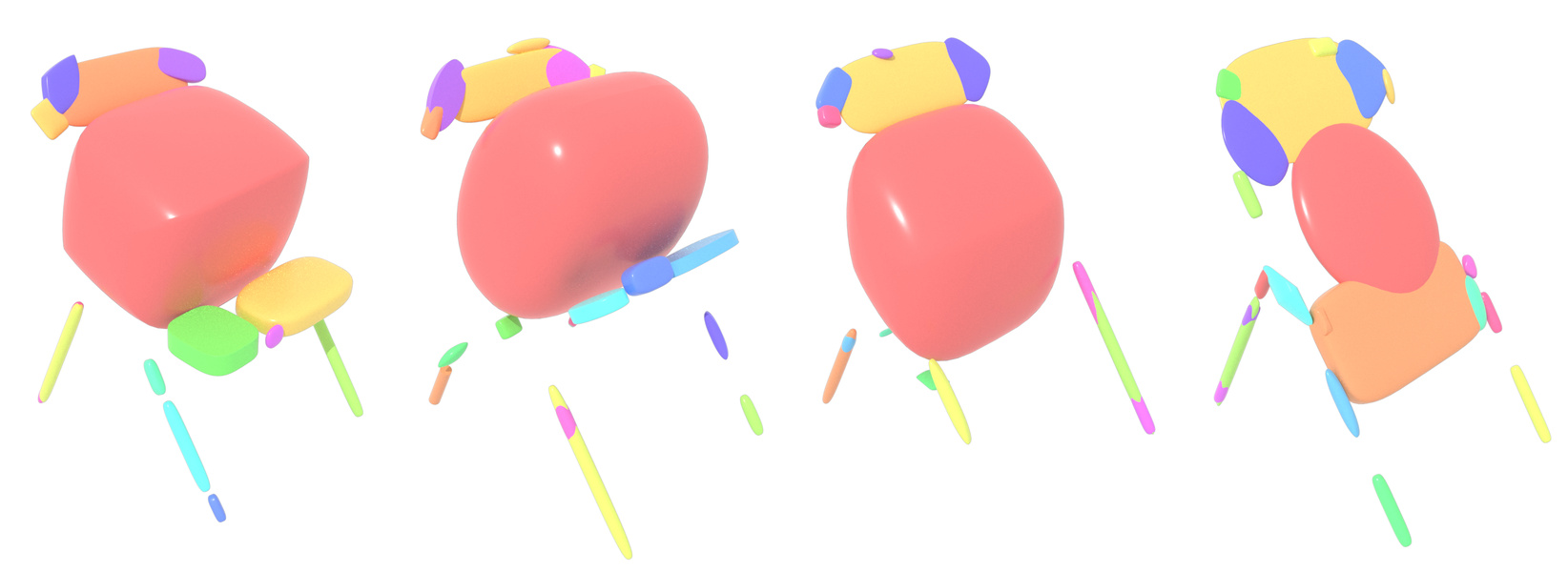}}
        & \reconqualiimage{\includegraphics[width=\linewidth]{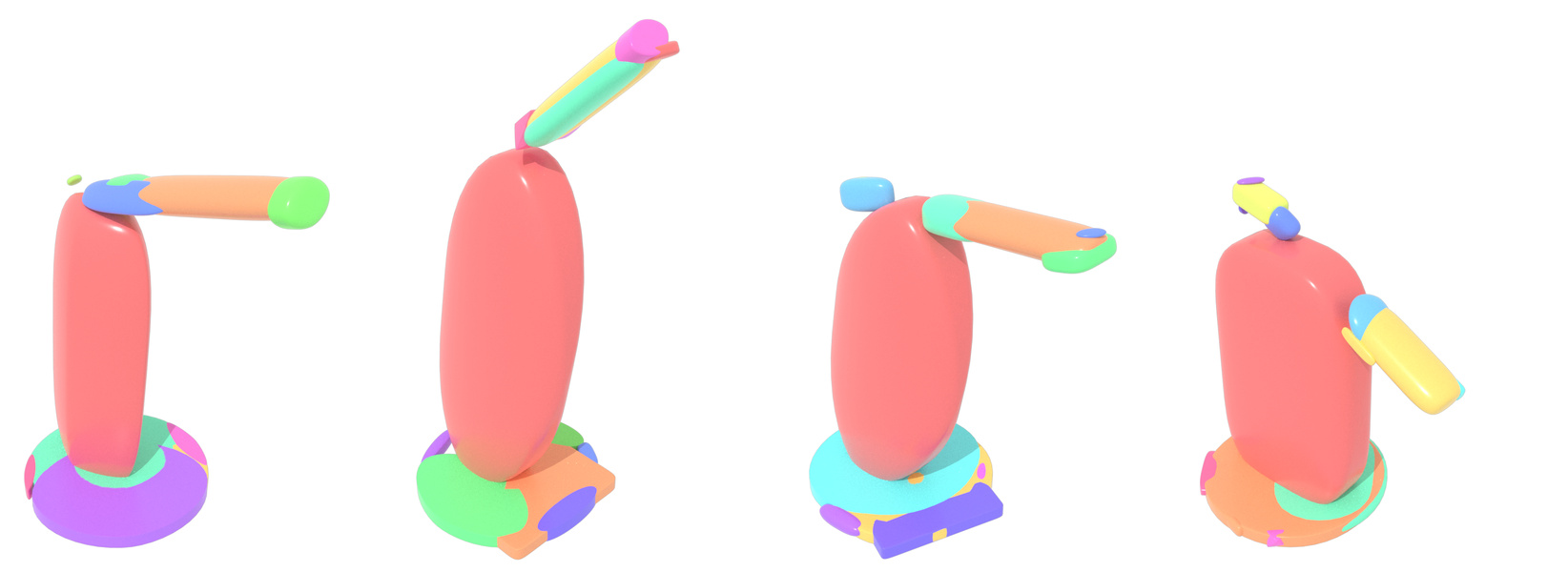}} \\ \addlinespace[2pt]
        \reconqualilabel{MP~\cite{liu2023marching}}
        & \reconqualiimage{\includegraphics[width=\linewidth]{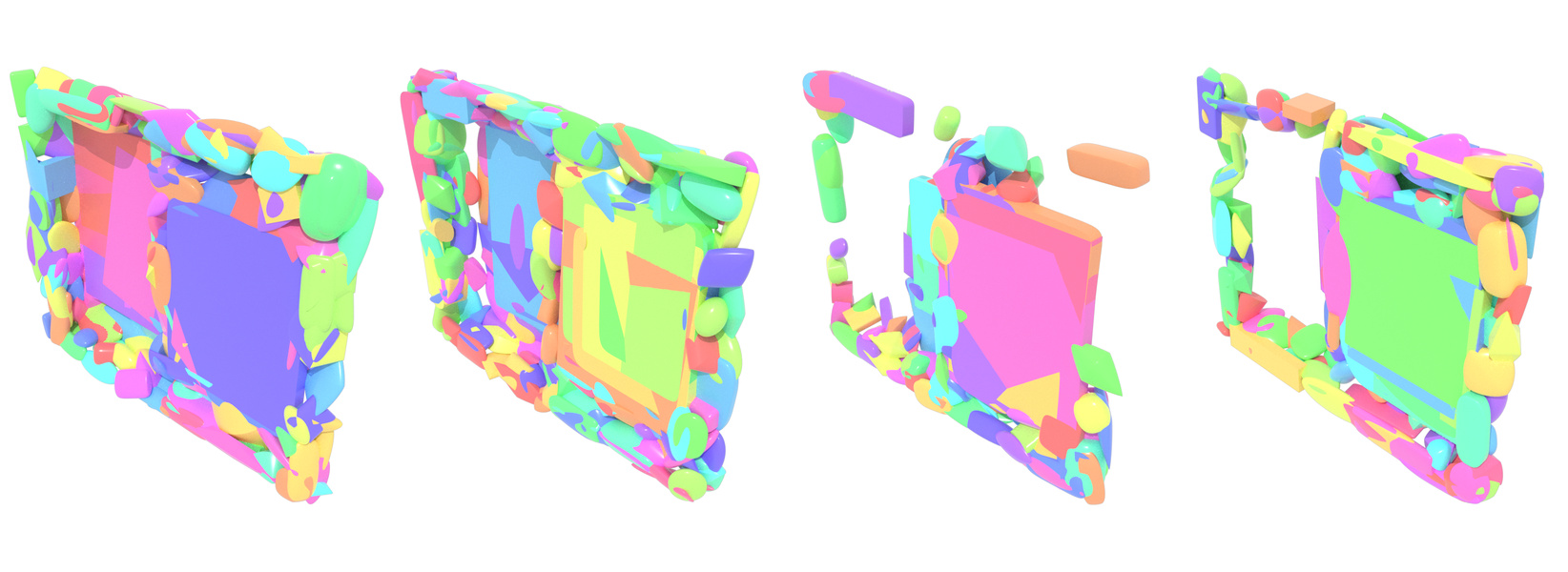}}
        & \reconqualiimage{\includegraphics[width=\linewidth]{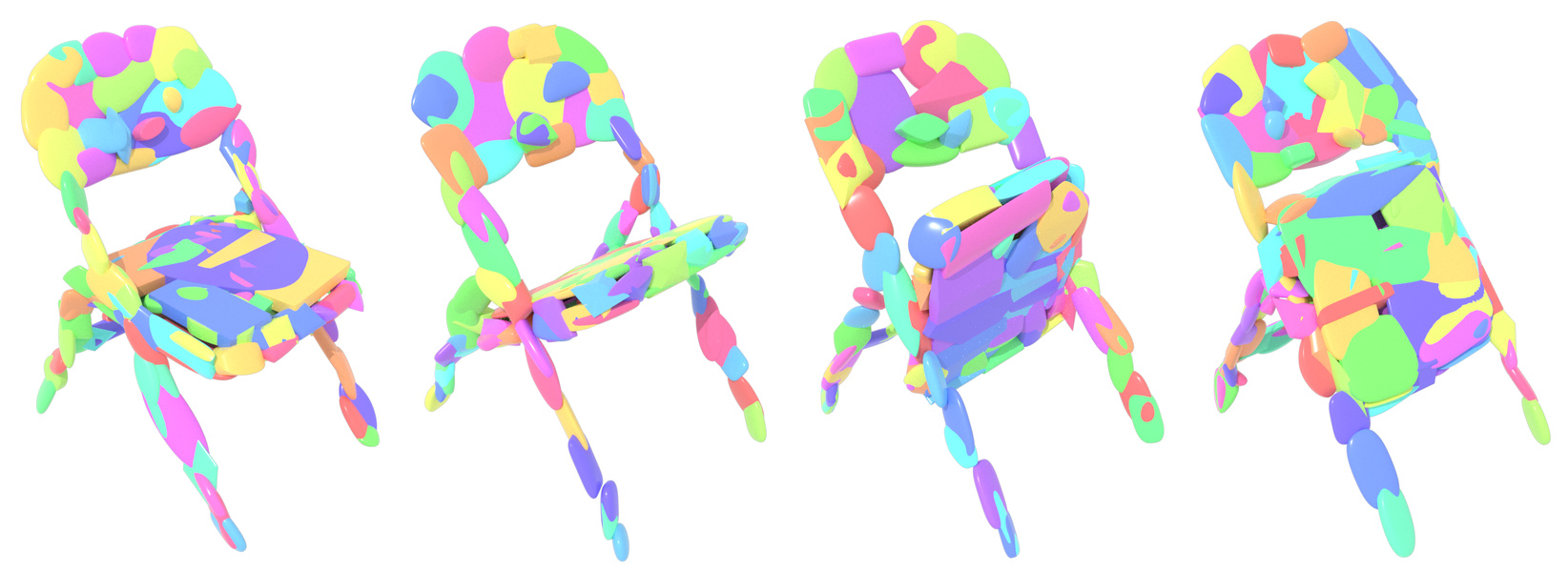}}
        & \reconqualiimage{\includegraphics[width=\linewidth]{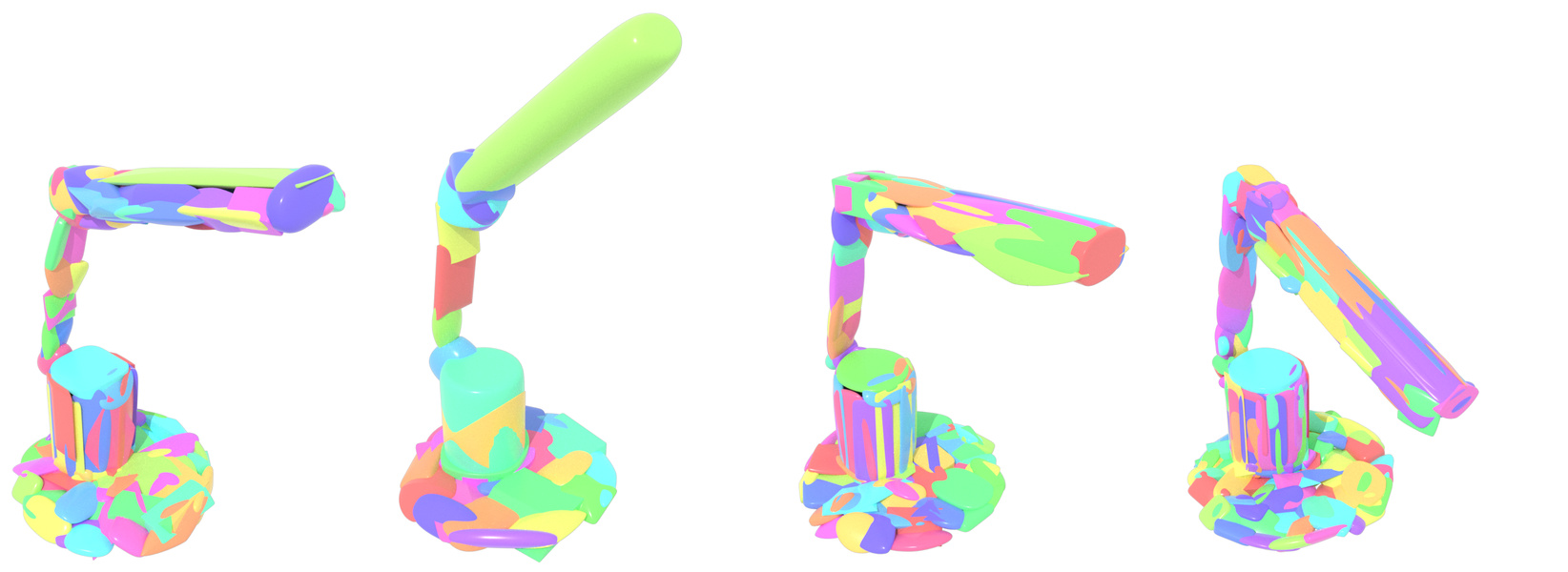}} \\ \addlinespace[2pt]
        \reconqualilabel{SQ~\cite{Paschalidou2019CVPR}}
        & \reconqualiimage{\includegraphics[width=\linewidth]{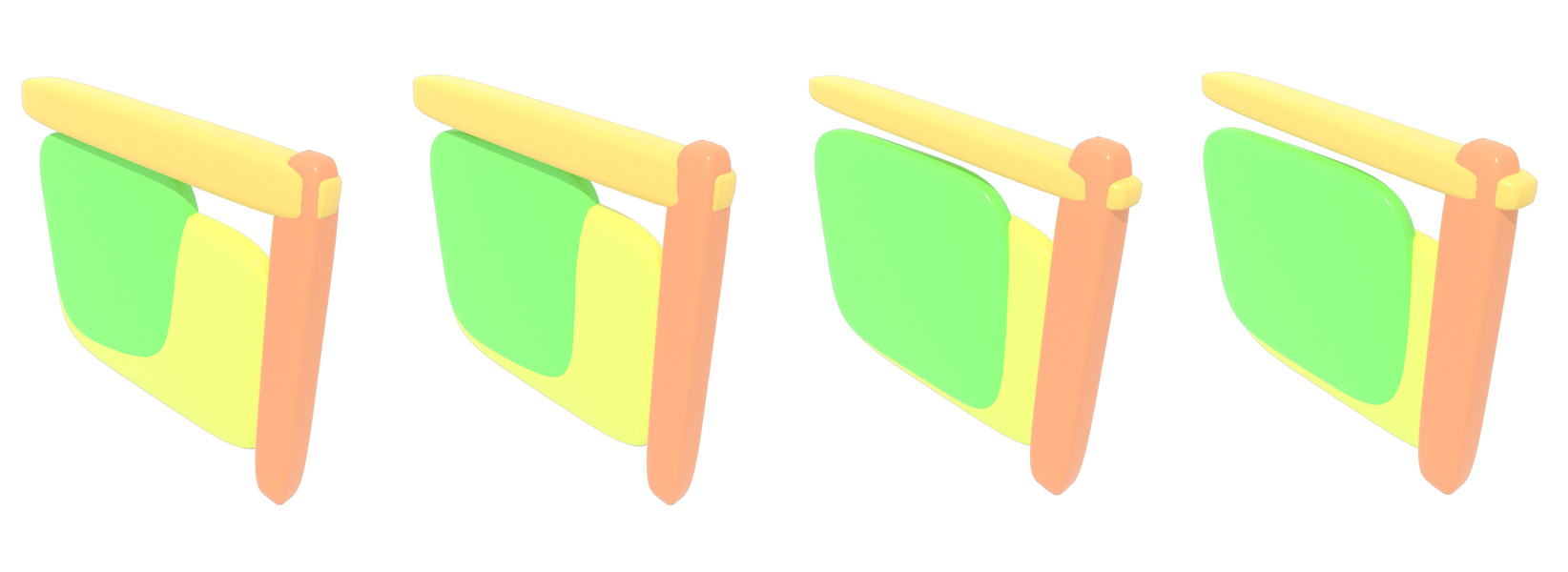}}
        & \reconqualiimage{\includegraphics[width=\linewidth]{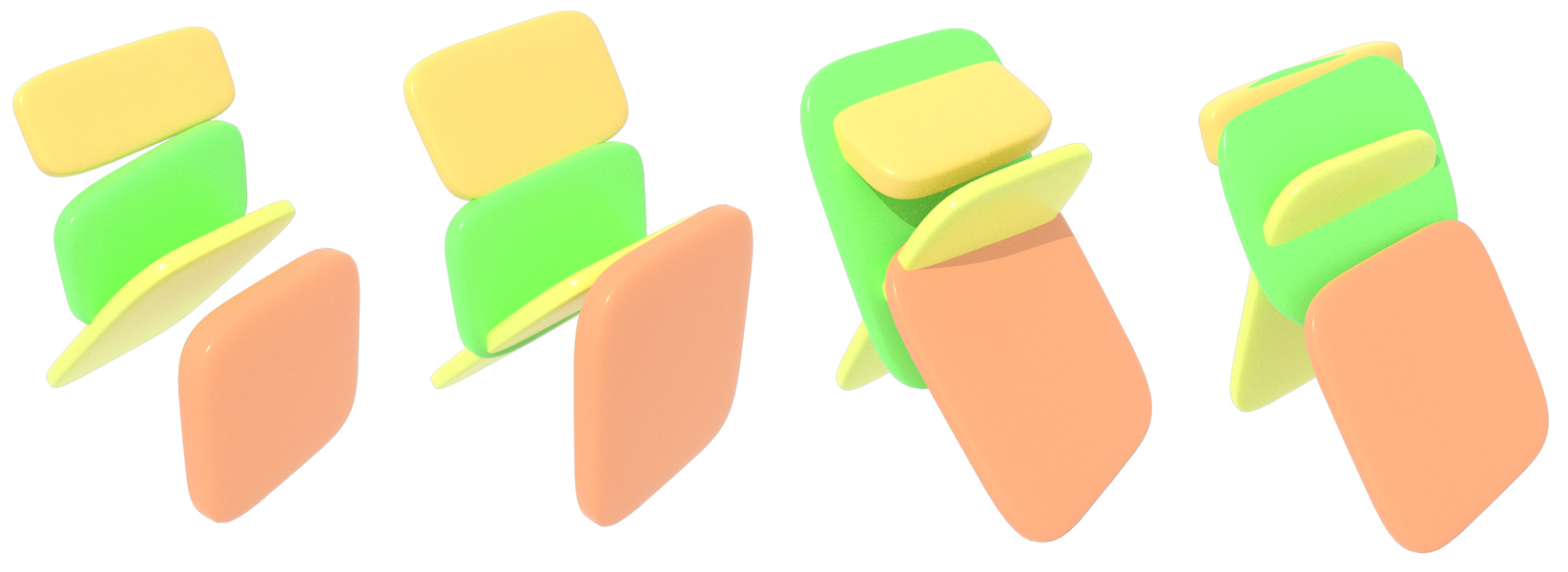}}
        & \reconqualiimage{\includegraphics[width=\linewidth]{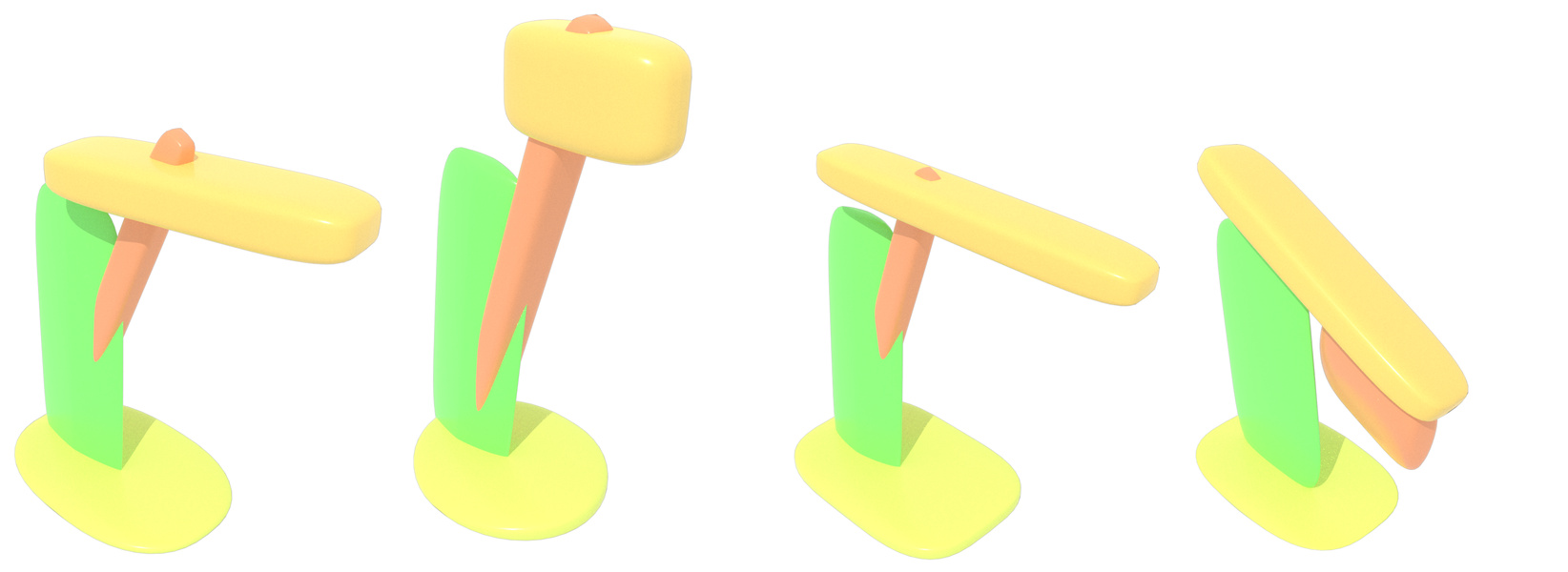}} \\ \addlinespace[2pt]
        \reconqualilabel{SuperDec~\cite{fedele2025superdec}}
        & \reconqualiimage{\includegraphics[width=\linewidth]{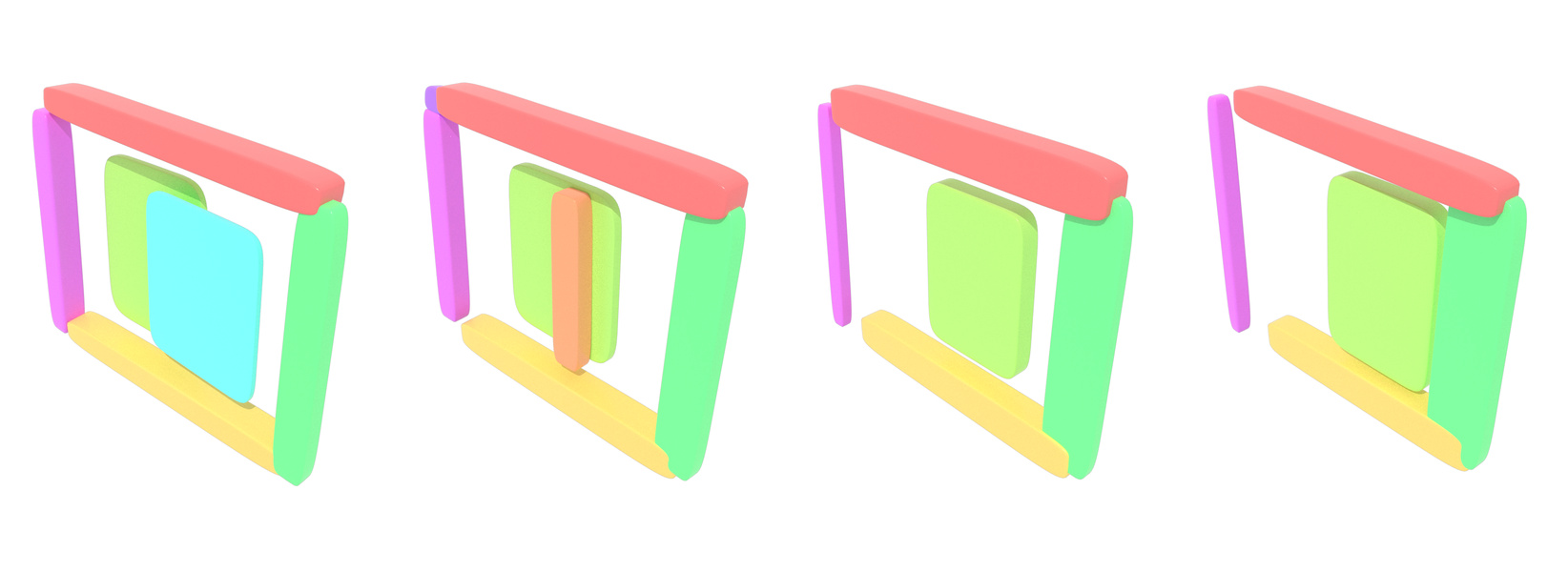}}
        & \reconqualiimage{\includegraphics[width=\linewidth]{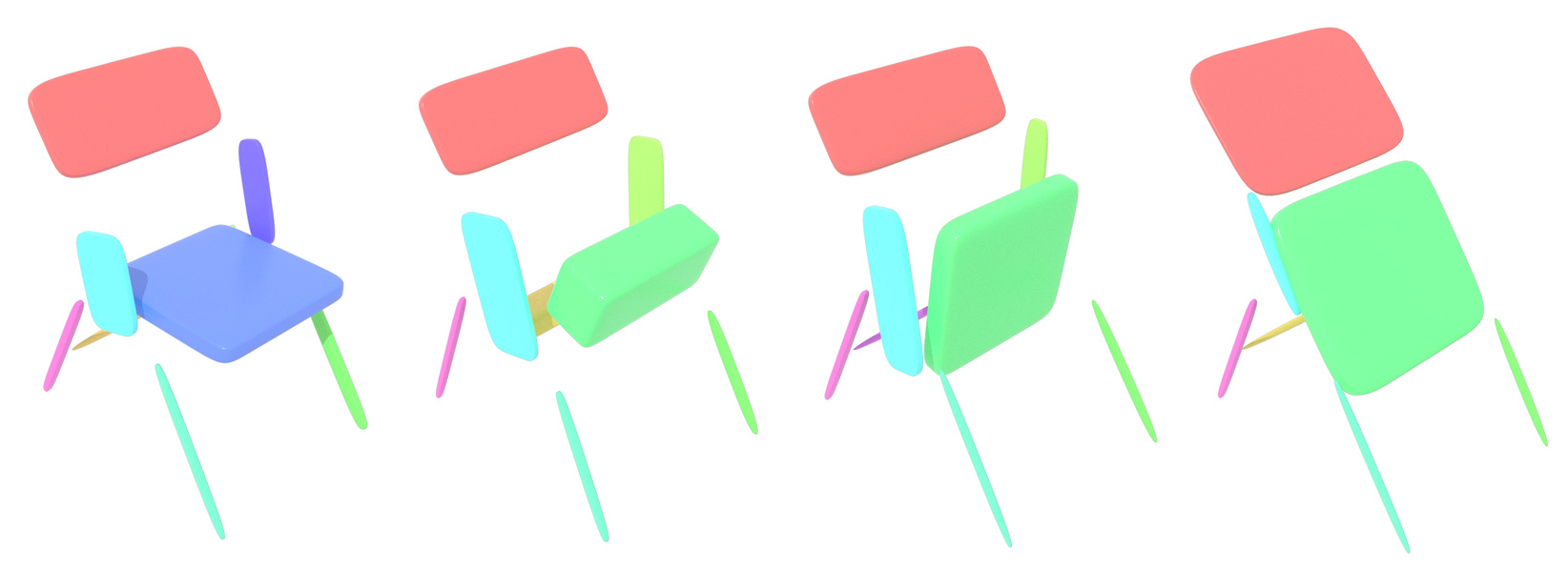}}
        & \reconqualiimage{\includegraphics[width=\linewidth]{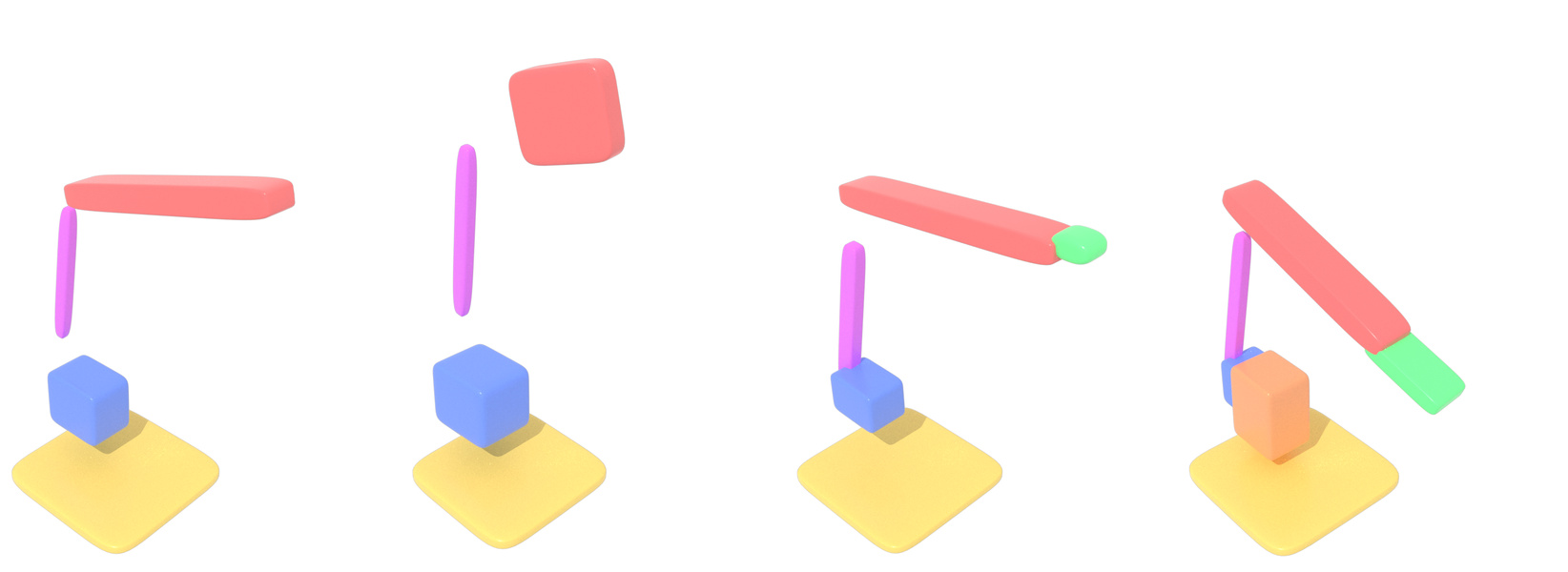}} \\ \addlinespace[2pt]
        \reconqualilabel{SuperFlex~\cite{tavernini2026superflex}}
        & \reconqualiimage{\includegraphics[width=\linewidth]{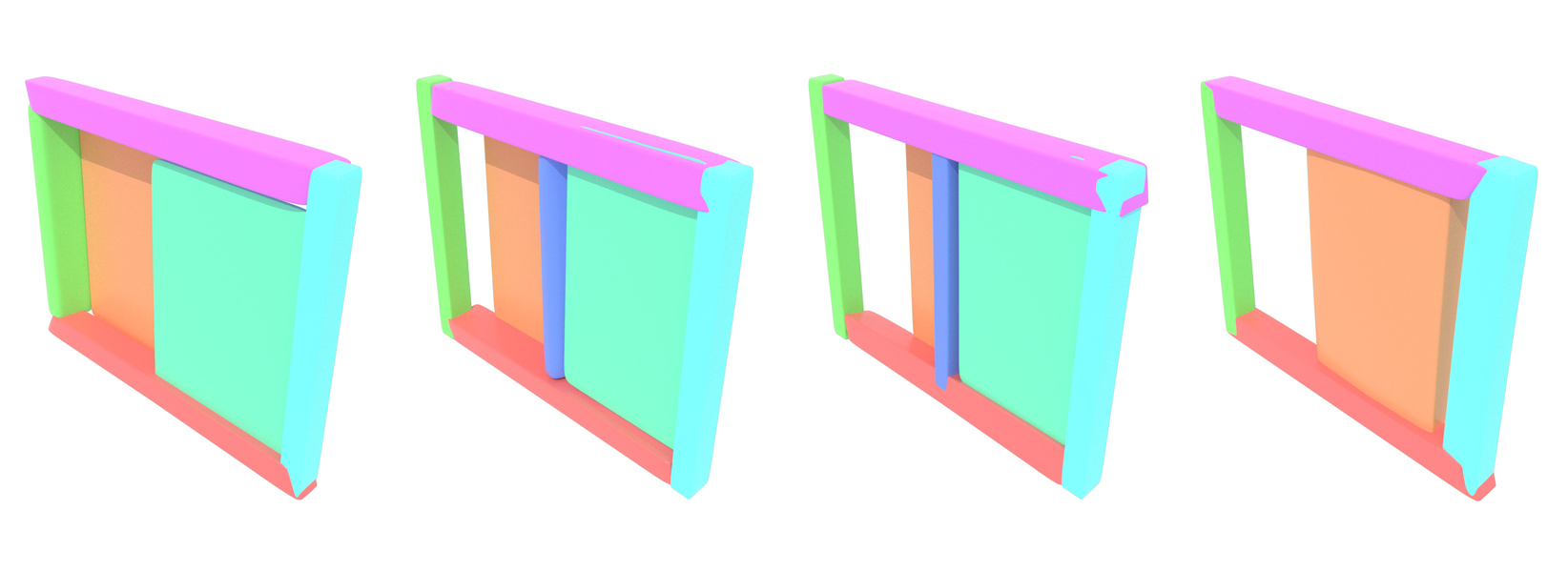}}
        & \reconqualiimage{\includegraphics[width=\linewidth]{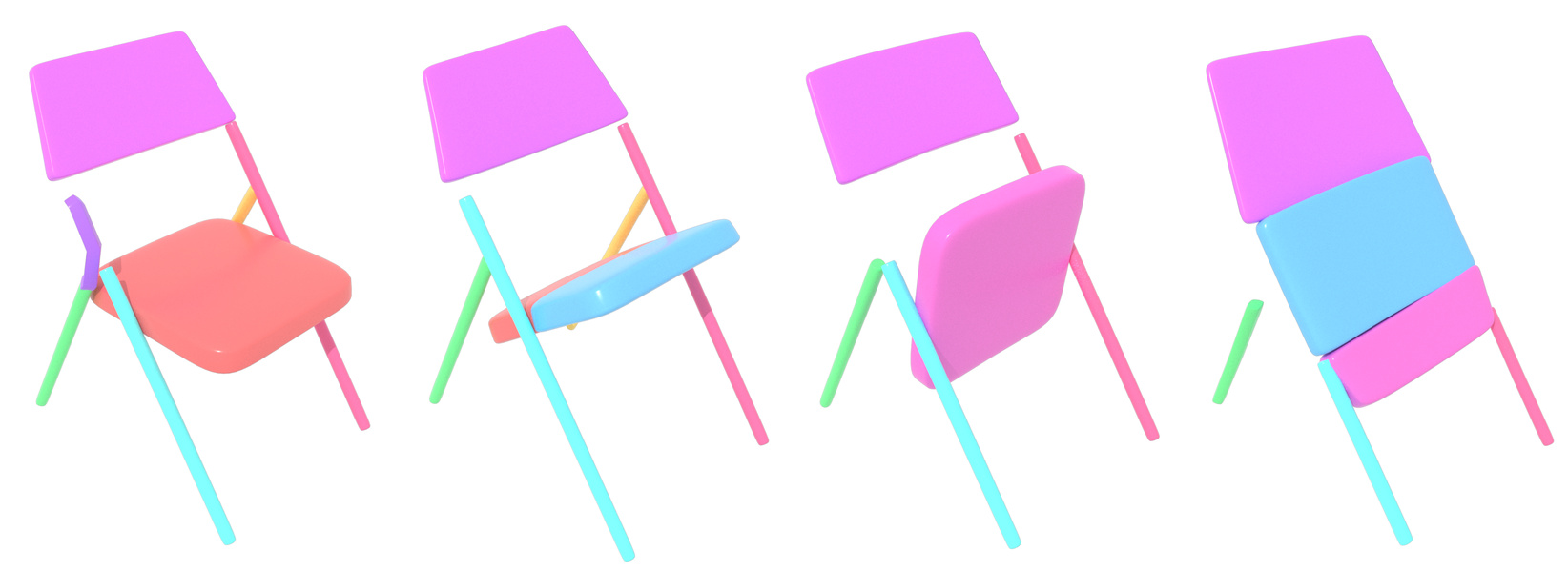}}
        & \reconqualiimage{\includegraphics[width=\linewidth]{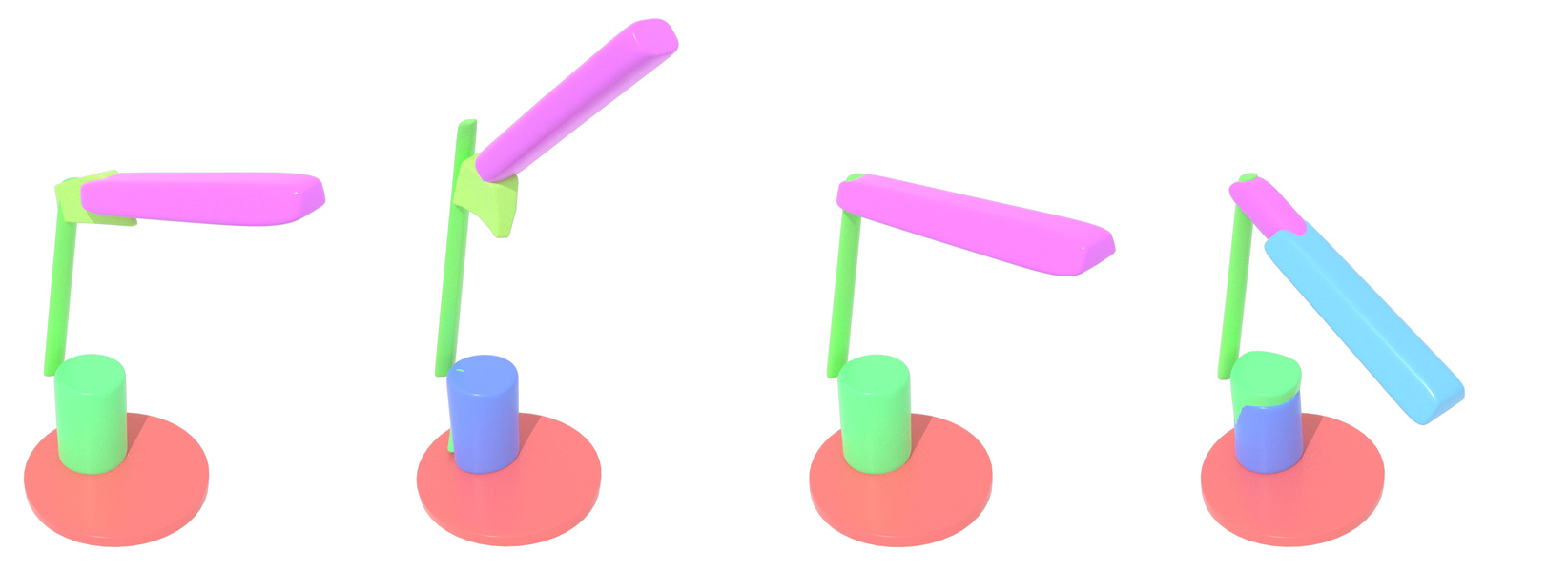}} \\ \addlinespace[2pt]
        \reconqualilabel{\textbf{\name{} (Ours)}}
        & \reconqualiimage{\includegraphics[width=\linewidth]{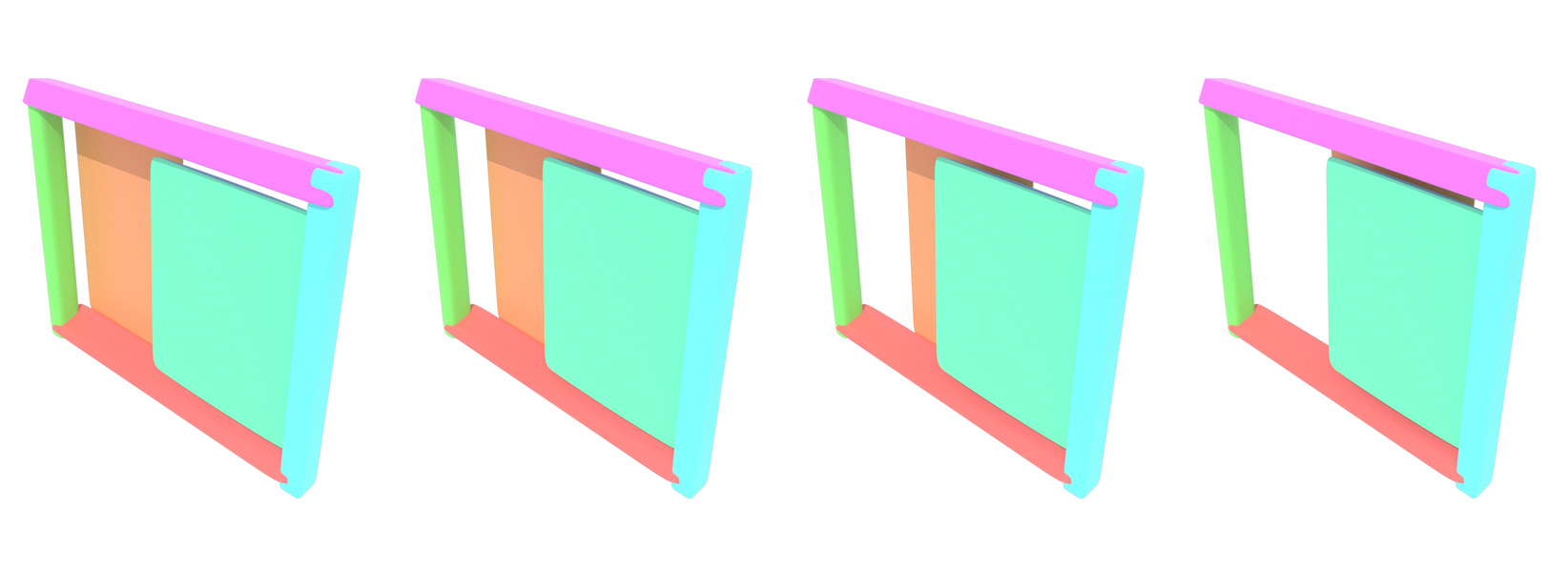}}
        & \reconqualiimage{\includegraphics[width=\linewidth]{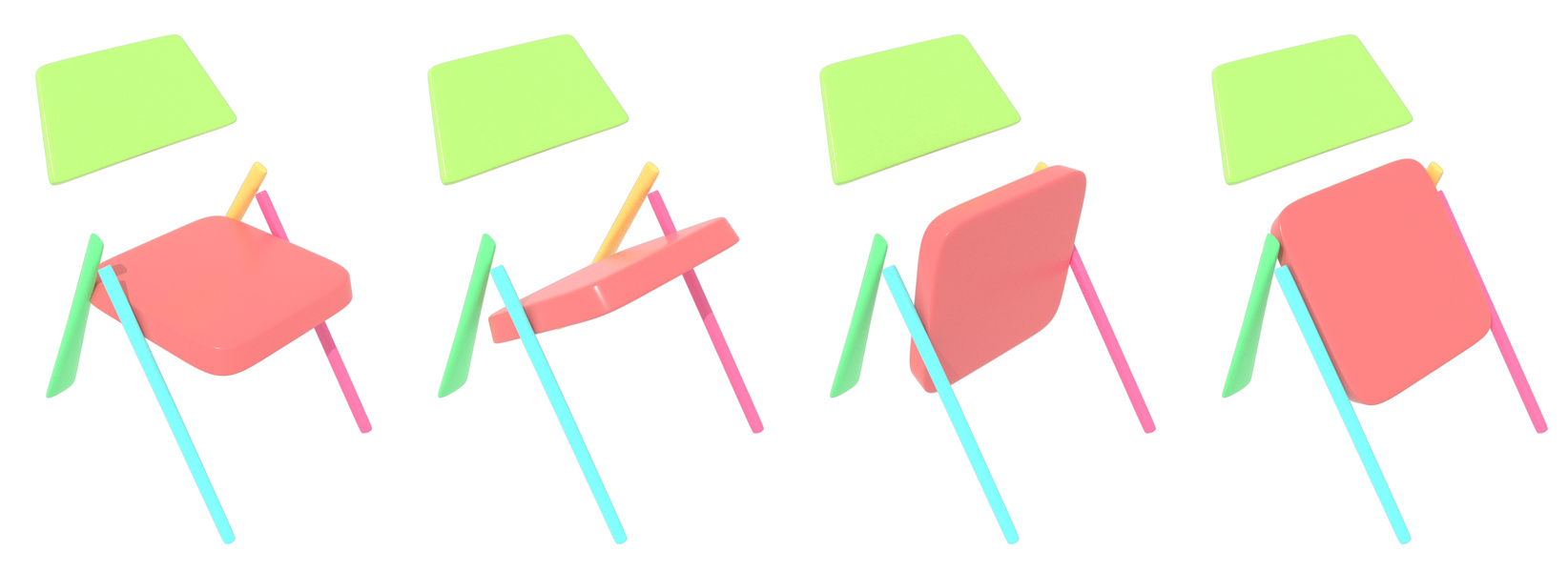}}
        & \reconqualiimage{\includegraphics[width=\linewidth]{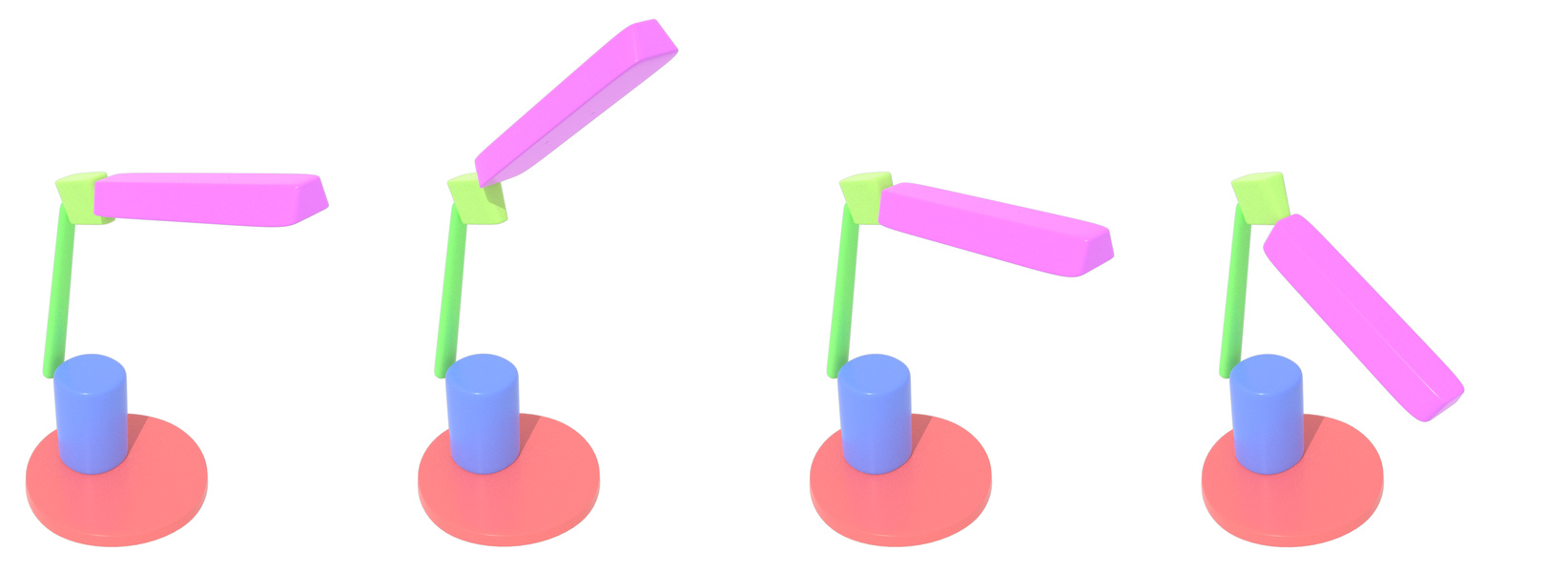}}
    \end{tabularx}
    \endgroup
    \caption{\textbf{Qualitative Results.}
    Colors correspond to predicted superquadric indices.
    }
    \label{fig:recon_quali}
\end{figure*}

Qualitative comparisons in \cref{fig:recon_quali} show that per-state methods prefer a more compact representation of nearby static and moving parts without separating them and produce inconsistent superquadric identities and shapes across states.
\name{} preserves this separation with a single superquadric decomposition per object, which also explains per-state observations throughout articulation.

\subsection{Articulated Motion Recovery}
\label{sec:exp-articulation}
We compare against three non-primitive-based baselines, MultiBodySync~(MBS)~\cite{huang2021multibodysync}, ReArt~\cite{liu2023reart}, and Particulate~\cite{li2026particulate}.
As MBS estimates motion segmentation and rigid transformations without explicitly modeling joints, we recover axes from its predicted point trajectories using Kabsch fitting~\cite{kabsch1976solution}.
Particulate takes a 3D mesh from a single articulation state as input.

\paragraph{Quantitative Evaluation.}
\begin{table}[t]
\centering
\small
\setlength{\tabcolsep}{2pt}
\begin{tabular*}{\linewidth}{@{\extracolsep{\fill}}lcccc@{}}
\toprule
\textbf{Method} & \textbf{mIoU}$\uparrow$ & \textbf{EPE}$_{\mathrm{mov}}\!\downarrow$ & \textbf{SR}$_{\mathrm{axis}}\!\uparrow$ & \textbf{SR}$_{\mathrm{orig}}\!\uparrow$ \\
\midrule
MBS~\cite{huang2021multibodysync} & $0.470$ & $12.125$ & $0.444$ & $0.633$ \\
ReArt~\cite{liu2023reart} & $0.545$ & $9.955$ & $0.500$ & $0.600$ \\
Particulate~\cite{li2026particulate} & $0.631$ & -- & $0.778$ & $\mathbf{0.856}$ \\
\midrule
\textbf{\name{} (Ours)} & $\mathbf{0.720}$ & $\mathbf{5.278}$ & $\mathbf{0.815}$ & $0.833$ \\
\bottomrule
\end{tabular*}
\caption{\textbf{Articulated Motion Recovery on PartNet-Mobility.}
mIoU and success rates are reported in $[0,1]$, and EPE as a percentage of the GT reference extent.
EPE is unavailable for Particulate, as it takes only a single state as input.
}
\label{tab:eval-motion}
\end{table}

We evaluate motion group segmentation using mIoU.
For motion recovery, we report 3D endpoint error~(EPE) on moving points and the success rates of joint axis direction~(SR$_{\mathrm{axis}}$) and position~(SR$_{\mathrm{orig}}$).
Following the success-rate convention of prior work~\cite{yuan2025larm}, SR$_{\mathrm{axis}}$ and SR$_{\mathrm{orig}}$ measure the fractions of evaluated objects with direction error below $0.25$ rad and position error below $15\%$ of the GT reference extent, respectively.

\Cref{tab:eval-motion} shows that \name{} recovers articulated motion using a compact superquadric decomposition.
It achieves the highest motion group mIoU and the lowest EPE, while attaining joint axis success rates comparable to Particulate, which focuses on articulation prediction.
These results suggest that sharing superquadric geometry across states provides a constraint for articulated motion recovery.

\paragraph{Qualitative Evaluation.}
\begin{figure}[!t]
    \centering
    \begingroup
    \small
    \setlength{\tabcolsep}{2pt}
    \renewcommand{\arraystretch}{1}
    \newcommand{\jointaxisimage}[1]{\raisebox{-0.5\height}{#1}}
    \newcommand{\jointaxislabel}[1]{\raisebox{-0.5\height}{\rotatebox{90}{\footnotesize #1}}}
    \newcommand{\jointaxisheading}[1]{\parbox[c][2\baselineskip][c]{\linewidth}{\centering #1}}
    \begin{tabularx}{\linewidth}{@{}c*{4}{Y}@{}}
        & \jointaxisheading{MBS~\cite{huang2021multibodysync}}
        & \jointaxisheading{ReArt~\cite{liu2023reart}}
        & \jointaxisheading{\makebox[\linewidth][c]{Particulate~\cite{li2026particulate}}}
        & \jointaxisheading{\textbf{\name{}\newline (Ours)}} \\ \addlinespace[2pt]
        \jointaxislabel{\shortstack{Motion group\\Seg.}}
        & \jointaxisimage{\includegraphics[width=\linewidth,height=0.11\textheight,keepaspectratio]{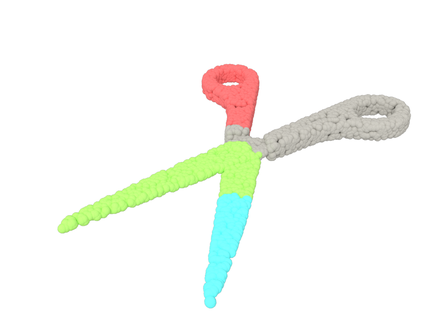}}
        & \jointaxisimage{\includegraphics[width=\linewidth,height=0.11\textheight,keepaspectratio]{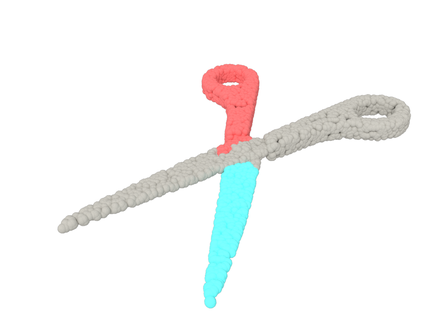}}
        & \jointaxisimage{\includegraphics[width=\linewidth,height=0.11\textheight,keepaspectratio]{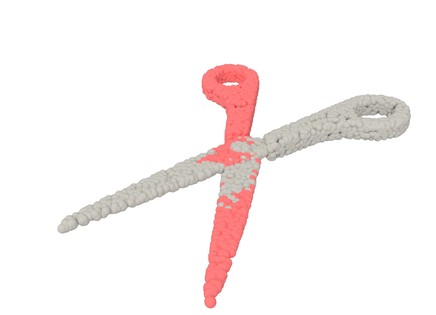}}
        & \jointaxisimage{\includegraphics[width=\linewidth,height=0.11\textheight,keepaspectratio]{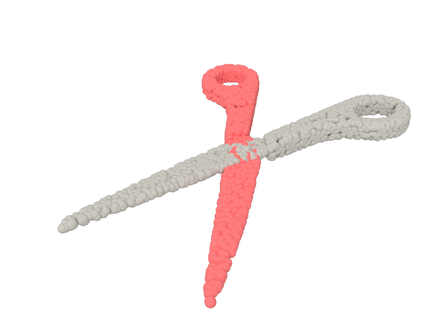}} \\ \addlinespace[5pt]
        \jointaxislabel{Articulation}
        & \jointaxisimage{\includegraphics[width=\linewidth,height=0.11\textheight,keepaspectratio]{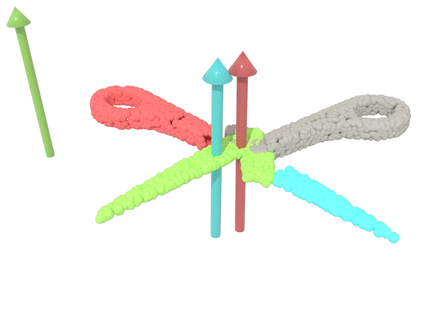}}
        & \jointaxisimage{\includegraphics[width=\linewidth,height=0.11\textheight,keepaspectratio]{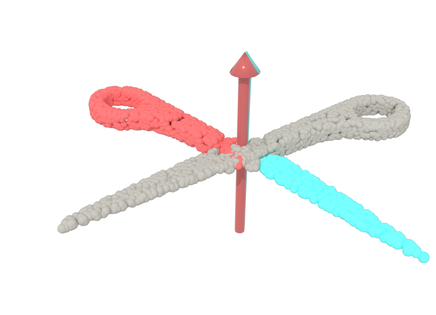}}
        & \jointaxisimage{\includegraphics[width=\linewidth,height=0.11\textheight,keepaspectratio]{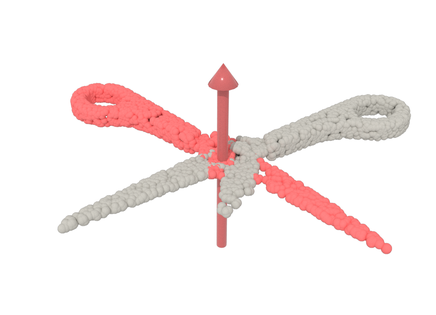}}
        & \jointaxisimage{\includegraphics[width=\linewidth,height=0.11\textheight,keepaspectratio]{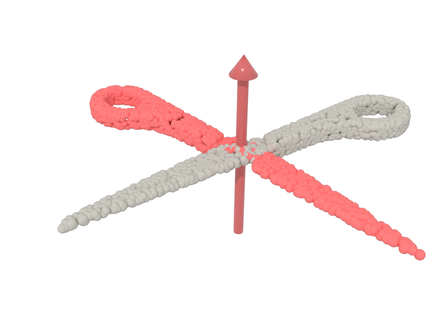}}
    \end{tabularx}
    \endgroup
    \caption{\textbf{Qualitative Joint Axis Comparison.}
    Colors distinguish motion groups, with matching colors for their joint axes.}
    \label{fig:articulation-quali}
\end{figure}

\Cref{fig:articulation-quali} shows that MBS and ReArt split the moving handle and blade into separate motion groups, although they undergo the same rigid motion.
Particulate and \name{} capture this shared motion with a single motion group and recover an axis near the hinge.

\subsection{Ablations}
\label{sec:exp-ablations}
\begin{table}[t]
\centering
\small
\setlength{\tabcolsep}{1pt}
\begin{tabular*}{\linewidth}{@{\extracolsep{\fill}}lccccc@{}}
\toprule
& \multicolumn{3}{c}{\textbf{Reconstruction}} & \multicolumn{2}{c}{\textbf{Articulation}} \\
\cmidrule(lr){2-4}\cmidrule(l){5-6}
\textbf{Variant} & \mbox{\textbf{L1-w}$\downarrow$} & \mbox{\textbf{L1-m}$\downarrow$} & \mbox{\textbf{Std-m}$\downarrow$} & \textbf{EPE}$_{\mathrm{mov}}\downarrow$ & \textbf{mIoU}$\uparrow$ \\
\midrule
w/o alignment module & $2.516$ & $5.447$ & $1.541$ & $8.858$ & $0.678$ \\
\midrule
w/o $\GroupDecoder$ and $\lgrouping$ & $2.568$ & $3.995$ & $0.915$ & $7.184$ & $0.293$ \\
w/o $\lgrouping$ & $\mathbf{2.479}$ & $4.264$ & $1.229$ & $8.107$ & $0.541$ \\
\midrule
\textbf{\name{} w/o TTO} & $2.621$ & $\mathbf{3.693}$ & $\mathbf{0.700}$ & $\mathbf{6.641}$ & $\mathbf{0.707}$ \\
\bottomrule
\end{tabular*}
\caption{\textbf{Ablation of Architectural Components.}
Results are measured on PartNet-Mobility.
All variants and \name{} are evaluated without TTO.}
\label{tab:ablation}
\end{table}

\paragraph{Model components.}
We evaluate model components without TTO in \cref{tab:ablation}.
Removing cross-state feature alignment degrades moving-part reconstruction across articulation states and motion recovery, as the model can no longer aggregate motion information across states.
Without $\GroupDecoder$ and $\lgrouping$, motion is predicted independently for each superquadric rather than at the motion group level, leading to poor motion group segmentation~(mIoU).
We provide qualitative comparisons in~\cref{fig:supp_ablation} to further illustrate these effects.
These results highlight the complementary roles of cross-state alignment in aggregating motion information and motion grouping in enforcing coherent motion, enabling joint modeling of superquadric geometry and articulation.

\paragraph{Test-time optimization.}
Our multi-state TTO improves both reconstruction quality and motion recovery.
It reduces L1-w from $2.621$ to $1.740$ and EPE from $6.641$ to $5.278$, as shown in \cref{tab:ablation,tab:eval-shape,tab:eval-motion}.
Despite focusing solely on superquadric fitting, TTO also improves motion estimation and motion group segmentation accuracy, as reflected in the improvement of EPE and mIoU.
This suggests that consistent superquadric decomposition across states provides an effective representation for articulated objects.

\subsection{Downstream Applications}
\label{sec:exp-applications}

\name{} represents articulated objects as sets of superquadrics with associated screw parameters.
We demonstrate the applicability of this representation through robotic manipulation and articulated object generation.

\paragraph{Articulated Object Manipulation.}
\label{sec:exp-app-manipulation}
\begin{figure}[t]
    \centering
    \begingroup
    \edef\manipinputwidth{\the\dimexpr\linewidth*26/100\relax}
    \edef\manipplanwidth{\the\dimexpr\linewidth*345/1000\relax}
    \edef\maniprealwidth{\manipplanwidth}
    \def\manipcolgap{1.5pt}
    \newcommand{\manipheading}[2]{%
        \parbox[c][18pt][c]{#1}{\centering\fontsize{8}{9}\selectfont\itshape\strut #2\strut}%
    }
    \newsavebox{\maniprealbox}
    \sbox{\maniprealbox}{%
        \includegraphics[width=\maniprealwidth]{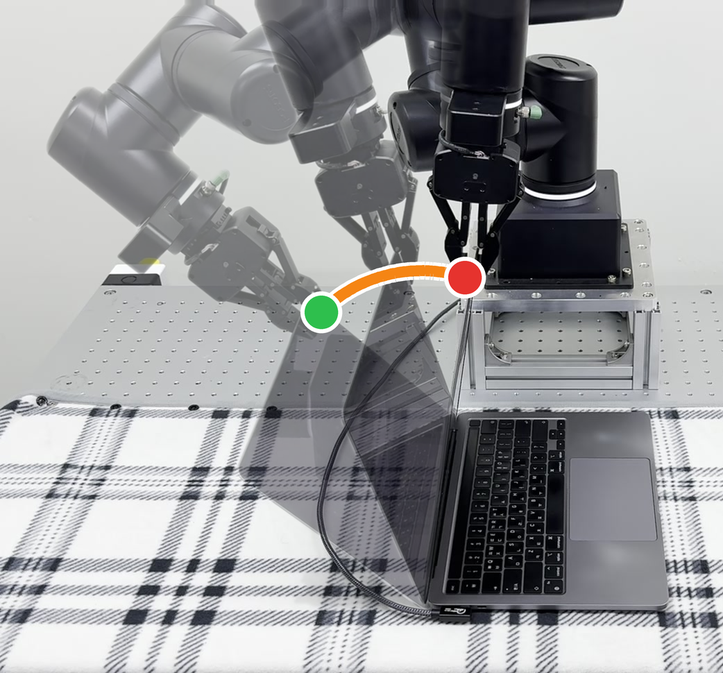}%
    }
    \edef\manipviewheight{\the\dimexpr\ht\maniprealbox+\dp\maniprealbox\relax}
    \newsavebox{\manipinputsbox}
    \sbox{\manipinputsbox}{%
        \vbox{%
            \offinterlineskip
            \kern1pt
            \hbox{\includegraphics[width=\manipinputwidth,trim=37 38 39 196,clip]{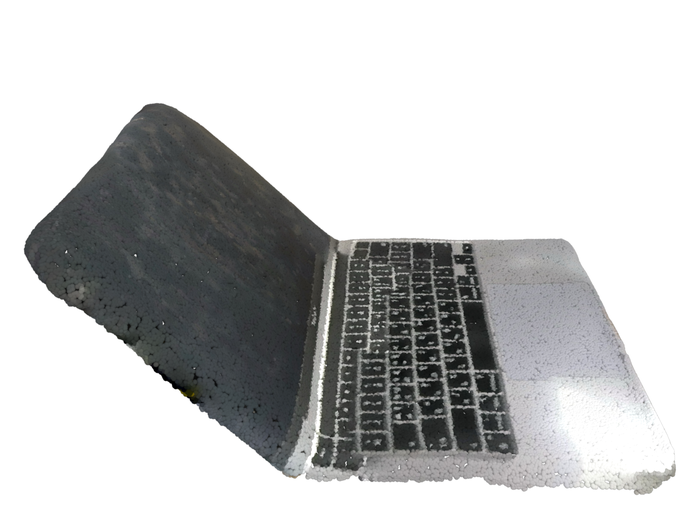}}%
            \hbox to\manipinputwidth{\hfil\includegraphics[height=44pt,trim=607 38 46 31,clip]{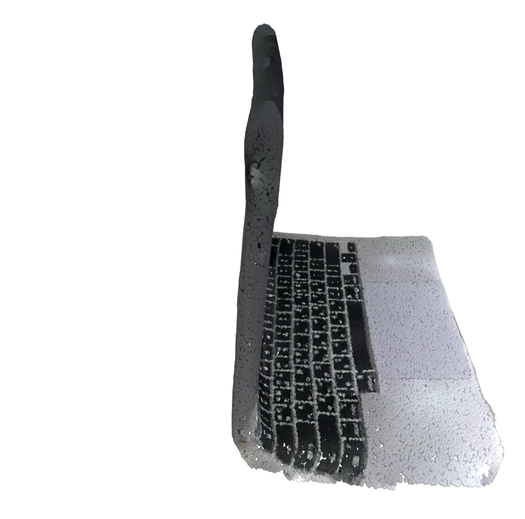}\hfil}%
        }%
    }
    \newsavebox{\manipfitbox}
    \sbox{\manipfitbox}{%
        \resizebox{\dimexpr\linewidth-\manipcolgap*2\relax}{!}{%
            \resizebox*{!}{\manipviewheight}{\usebox{\manipinputsbox}}%
            \usebox{\maniprealbox}%
            \usebox{\maniprealbox}%
        }%
    }
    \edef\manipviewheight{\the\dimexpr\ht\manipfitbox+\dp\manipfitbox\relax}
    \sbox{\manipinputsbox}{\resizebox*{!}{\manipviewheight}{\usebox{\manipinputsbox}}}
    \edef\manipinputwidth{\the\wd\manipinputsbox}
    \edef\manipplanwidth{\the\dimexpr(\linewidth-\manipinputwidth-\manipcolgap*2)/2\relax}
    \edef\maniprealwidth{\manipplanwidth}
    \sbox{\maniprealbox}{%
        \includegraphics[width=\maniprealwidth]{figures/app/manip/real_ghost_traj.png}%
    }
    \begin{tabular}{@{}c@{\hspace{\manipcolgap}}c@{\hspace{\manipcolgap}}c@{}}
        \manipheading{\manipinputwidth}{Input\\point clouds} &
        \manipheading{\manipplanwidth}{Motion planning} &
        \manipheading{\maniprealwidth}{Real execution}\\[3pt]
        \parbox[c]{\manipinputwidth}{%
            \centering
            \usebox{\manipinputsbox}%
        } &
        \parbox[c]{\manipplanwidth}{%
            \centering
            \includegraphics[width=\manipplanwidth]{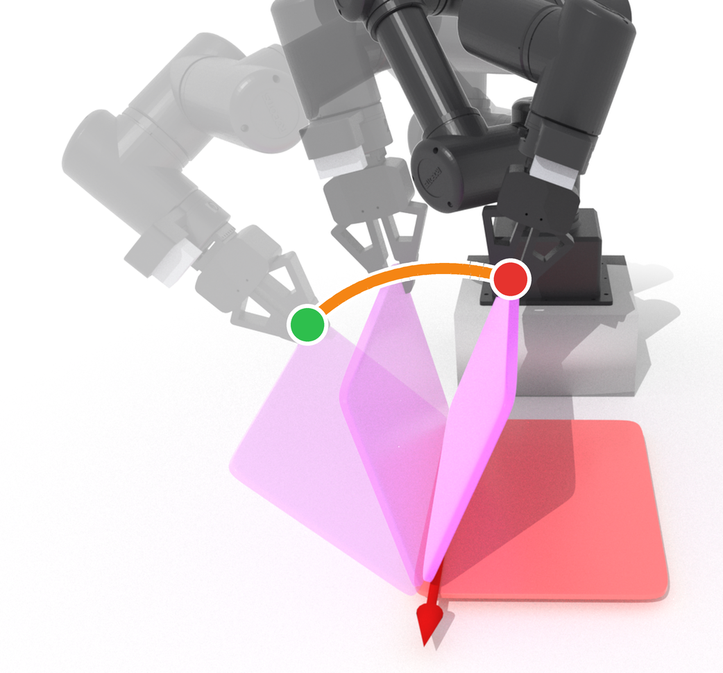}%
        } &
        \parbox[c]{\maniprealwidth}{\usebox{\maniprealbox}}
    \end{tabular}
    \endgroup
    \caption{\textbf{Articulated Object Manipulation.}
    A real robot opens and closes a laptop following a trajectory planned using \name{}'s predicted superquadrics and joint parameters.}
    \label{fig:app-manipulation}
\end{figure}

Recent work, including learning-free grasping with hidden superquadrics~\cite{wu2023hidden} and SuperQ-GRASP~\cite{tu2025superq}, shows how superquadric representations can guide grasp pose generation.
The joint parameters predicted by \name{} complement these grasping strategies by specifying how the grasped part can move.
From a selected grasp, we can then generate an end-effector trajectory for articulated manipulation.
For the real-robot experiment in \cref{fig:app-manipulation}, we use a ROBOTIS OMY-F3M robot to open and close a laptop.
We obtain point clouds of the laptop in two articulation states using an iPhone.

\paragraph{Articulated Object Generation.}
\label{sec:exp-app-generation}
\begin{figure}[t]
    \centering
    \begingroup
    \edef\genviewwidth{\the\dimexpr(\linewidth-8pt-\arrayrulewidth)*10/29\relax}
    \edef\genpairshift{\the\dimexpr\genviewwidth*78/100\relax}
    \def\gensuperquadricwidth{43.5pt}
    \edef\genrefwidth{\the\dimexpr\linewidth-\gensuperquadricwidth-\genviewwidth*180/100-9pt-\arrayrulewidth\relax}
    \edef\genlidwidth{\the\dimexpr\genrefwidth*8632/10000\relax}
    \newcommand{\genheading}[2]{%
        \parbox[c][18pt][c]{#1}{\centering\fontsize{7.5}{8.5}\selectfont\itshape\strut #2\strut}%
    }
    \newsavebox{\genrefsbox}
    \sbox{\genrefsbox}{%
        \parbox[c]{\genrefwidth}{%
            \centering
            \includegraphics[width=\genrefwidth,trim=44bp 44bp 44bp 44bp,clip]{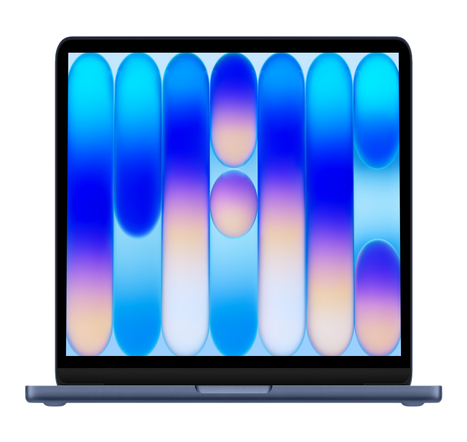}\\[2pt]
            \includegraphics[width=\genlidwidth,trim=35bp 35bp 35bp 35bp,clip]{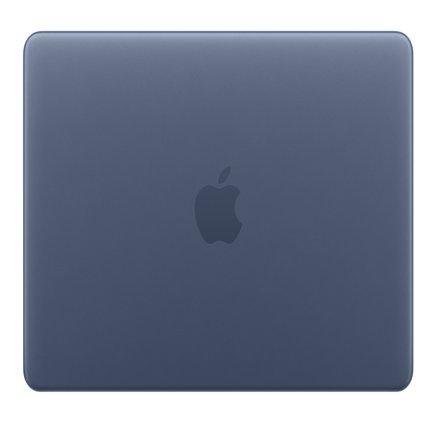}%
        }%
    }
    \edef\genrefheight{\the\dimexpr\ht\genrefsbox+\dp\genrefsbox\relax}
    \newsavebox{\gensuperquadricbox}
    \sbox{\gensuperquadricbox}{%
        \includegraphics[height=\genrefheight,trim=0 18bp 0 18bp,clip]{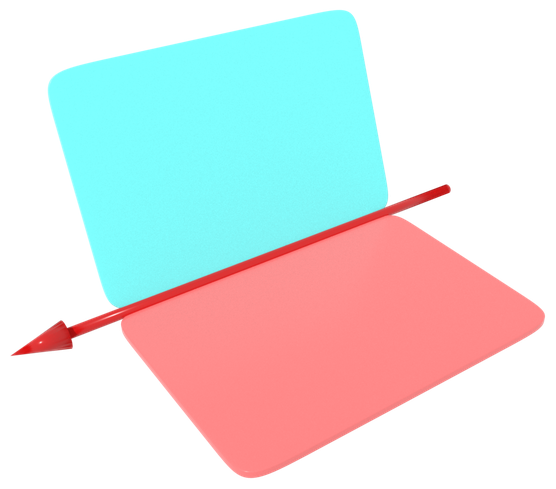}%
    }
    \edef\gensuperquadricwidth{\the\wd\gensuperquadricbox}
    \newsavebox{\genurdfbox}
    \sbox{\genurdfbox}{%
        \resizebox*{!}{\genrefheight}{%
            \begin{tikzpicture}
                \node[anchor=west,inner sep=0pt,outer sep=0pt] at (0,0)
                    {\includegraphics[width=\genviewwidth,trim=0 18bp 0 18bp,clip]{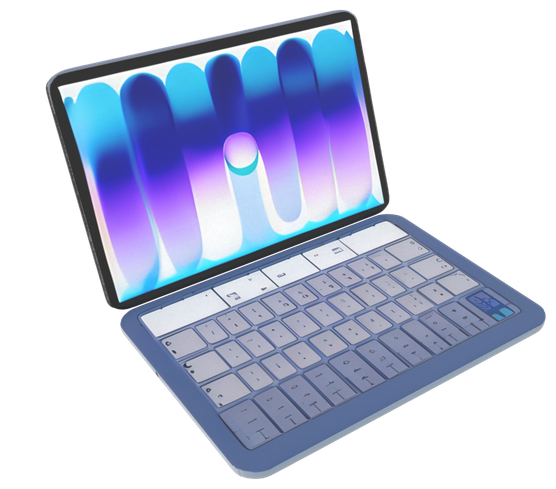}};
                \node[anchor=west,inner sep=0pt,outer sep=0pt] at (\genpairshift,0)
                    {\includegraphics[width=\genviewwidth,trim=0 132bp 0 18bp,clip]{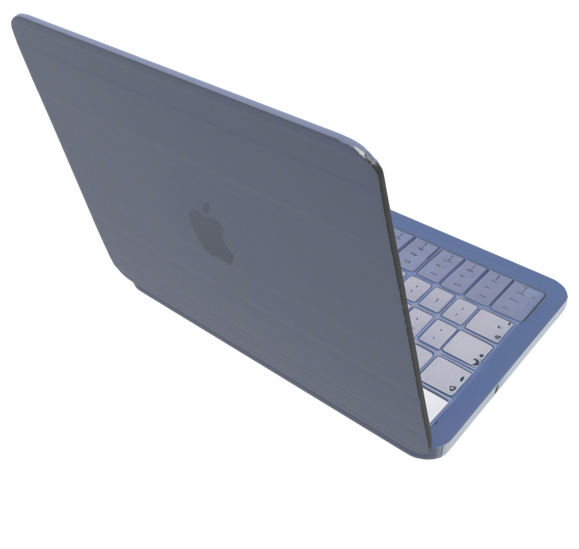}};
            \end{tikzpicture}%
        }%
    }
    \edef\genpairwidth{\the\wd\genurdfbox}
    \edef\gencolgap{\the\dimexpr(\linewidth-\gensuperquadricwidth-\genrefwidth-\genpairwidth-\arrayrulewidth)/2\relax}
    \edef\genruleleftgap{\the\dimexpr\gencolgap*3/4\relax}
    \edef\genrulerightgap{\the\dimexpr\gencolgap-\genruleleftgap\relax}
    \begin{tabular}{@{}c@{\hspace{\gencolgap}}c@{\hspace{\genruleleftgap}}|@{\hspace{\genrulerightgap}}c@{}}
        \genheading{\gensuperquadricwidth}{\textup{\name{}} output} &
        \genheading{\genrefwidth}{Ref. images} &
        \genheading{\genpairwidth}{Generated URDF}\\[3pt]
        \parbox[c]{\gensuperquadricwidth}{%
            \usebox{\gensuperquadricbox}%
        } &
        \usebox{\genrefsbox} &
        \parbox[c]{\genpairwidth}{\usebox{\genurdfbox}}
    \end{tabular}
    \endgroup
    \caption{\textbf{Articulated Object Generation.}
    \name{}'s predicted superquadrics guide part-wise mesh generation by motion group, with its predicted joints incorporated into the URDF.}
    \label{fig:app-generation}
\end{figure}

SpaceControl~\cite{fedele2026spacecontrol} and Prox-E~\cite{sella2026prox} illustrate the use of superquadric representations for visual content generation and editing.
By combining superquadrics with joint parameters, \name{} extends this use to the generation of articulated objects, as illustrated in \cref{fig:app-generation}.
Specifically, we use the superquadrics and their motion group labels to guide StructParts~\cite{zhao2026structparts} in generating part meshes from reference images.
For visualization, we texture the generated meshes using Hunyuan3D-2.1 Paint~\cite{hunyuan3d2025hunyuan3d}.
The generated parts inherit their motion groups' joint parameters, enabling continuous rearticulation and reanimation as well as URDF export for simulation.

\section{Conclusion}

We present \name{}, a feed-forward framework for state-consistent superquadric decomposition and group-wise screw motion prediction from unordered multi-state point clouds.
Our approach aligns geometric and motion features across observations, using their complementary information to infer shared geometry and identify superquadrics that move together.
The resulting representation supports articulated manipulation and guides the generation of rearticulable objects.

\begingroup
    \small
    \bibliographystyle{ieeenat_fullname}
    \bibliography{main}
\endgroup

\clearpage
\setcounter{section}{0}
\setcounter{figure}{0}
\setcounter{table}{0}
\setcounter{equation}{0}

\renewcommand{\thesection}{\Alph{section}}
\renewcommand{\theHsection}{supp.\Alph{section}}
\renewcommand{\theequation}{A\arabic{equation}}
\renewcommand{\theHequation}{supp.\arabic{equation}}
\renewcommand{\thefigure}{A\arabic{figure}}
\renewcommand{\thetable}{A\arabic{table}}
\maketitlesupplementary

\section{Representation Details}
\label{sec:supp_representation}

\subsection{Superquadric Tapering and Bending}
\label{sec:supp_deformations}

Following SuperFlex~\cite{tavernini2026superflex}, we deform canonical superquadrics~\cite{Barr1981SuperquadricsAA} using tapering and bending.
The deformation $D_{\boldsymbol{\tau},\boldsymbol{\beta}}$ in \cref{eq:superquadric_transform} applies tapering first, followed by bending along the $y$-, $x$-, and $z$-axes in that order:
\begin{equation}
\label{eq:supp_deformation_composition}
D_{\boldsymbol{\tau},\boldsymbol{\beta}}
=\mathcal B_z\circ\mathcal B_x\circ\mathcal B_y\circ\mathcal T_{\boldsymbol{\tau}}.
\end{equation}
Here, $\mathcal T_{\boldsymbol{\tau}}$ denotes tapering and $\mathcal B_j$ denotes bending along axis $j$ with parameters $\beta_j$.

\paragraph{Tapering.}
For a canonical point $\vu=(u_x,u_y,u_z)^\top$, tapering scales the $x$- and $y$-coordinates according to height $u_z$, leaving $u_z$ unchanged:
\begin{equation}
\label{eq:supp_tapering}
\mathcal T_{\boldsymbol{\tau}}(\vu)=
\begin{bmatrix}
(1+\tau_x u_z/s_z)u_x\\
(1+\tau_y u_z/s_z)u_y\\
u_z
\end{bmatrix}.
\end{equation}
We constrain $|\tau_x|<1$ and $|\tau_y|<1$ so that the scale factors remain positive over the canonical surface.

\paragraph{Bending.}
Bending curves the central axis into a circular arc by moving and tilting the cross-sections.
For $z$-axis bending with $\beta_z=(k_z,\alpha_z)$, $|k_z|$ controls how sharply the shape bends, while $\alpha_z$ selects the bending direction.

Here, $\vu$ denotes the input point to each bending operator after any preceding deformations.
For $k_z\ne0$, define the coordinate $r$ along the bending direction, the signed radius $\rho$, and the rotation angle $\varphi$ of the slice at height $u_z$ as
\[
\begin{aligned}
r&=u_x\cos\alpha_z+u_y\sin\alpha_z,\\
\rho&=k_z^{-1},\qquad \varphi=k_z u_z.
\end{aligned}
\]
The transformed point is
\begin{equation}
\label{eq:supp_bending}
\begin{aligned}
r'&=\rho-(\rho-r)\cos\varphi,\\
\mathcal B_z(\vu)&=
\begin{bmatrix}
u_x+(r'-r)\cos\alpha_z\\
u_y+(r'-r)\sin\alpha_z\\
(\rho-r)\sin\varphi
\end{bmatrix}.
\end{aligned}
\end{equation}
Here, $r'$ is the transformed value of $r$.
At $k_z=0$, this bending operator leaves its input unchanged.
Bending along the other axes follows by permuting the coordinates.

\subsection{Screw Representation Details}
\label{sec:supp_screw}

For motion involving rotation, $\vomega$ is the unit axis direction and $\vq$ is any point on the axis~\cite{lynch2017modern}.
The \emph{pitch} $\ScrewPitch$ is the translation distance along the axis per radian of rotation.
The linear component $\vv$ in~\cref{eq:screw_matrix} is
\begin{equation}
\label{eq:supp_screw_geometry}
\vv=-\vomega\times\vq+\ScrewPitch\vomega.
\end{equation}
The term $-\vomega\times\vq$ encodes the axis location, while $\ScrewPitch\vomega$ accounts for translation along the axis.

For a revolute joint, $\ScrewPitch=0$ and $\JointDisp$ is the rotation angle in radians.
The case $\vv=\mathbf 0$ in~\cref{fig:screw-theory} corresponds to choosing the coordinate origin on the rotation axis.
Otherwise, $\vv=-\vomega\times\vq$ is nonzero.
For a prismatic joint, $\vomega=\mathbf 0$ and $\vv$ is a unit vector along the translation direction, with $\JointDisp$ specifying the translation distance.
This formulation also represents helical motion, which combines rotation about an axis with translation along it.
In this work, we use this unified representation to model how each motion group moves across articulation states.
Specifically, we focus on objects with depth-one kinematic trees and parameterize their motion as in~\cref{eq:group_screw_motion}.

\section{Architecture and Implementation Details}
\label{sec:supp_architecture}

\subsection{Architecture Details}
\label{sec:supp_architecture_details}

\begin{figure}[t]
    \centering
    \includegraphics[width=\linewidth]{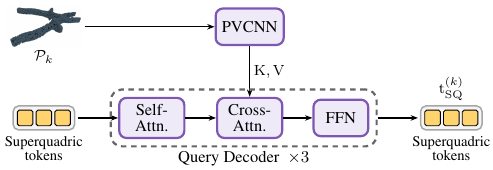}
    \caption{\textbf{Superquadric Encoder.}}
    \label{fig:supp_encoder}
\end{figure}

\paragraph{Superquadric Encoder.}
The encoder $\SQEncoder$ combines a PVCNN point encoder and a query decoder to map each input point cloud $\pc_{\StateIdx}$ to $\NumPrim=16$ superquadric tokens $\SQTokens^{(\StateIdx)}$ of dimension $\FeatureDim=128$.
The superquadric query decoder has three Transformer layers, each comprising self-attention, cross-attention, and a feed-forward network with a hidden dimension of 512.
\Cref{fig:supp_encoder} illustrates the encoder for a single articulation state, and the encoder weights are shared across all $\NumStates$ states.

\paragraph{Cross-state Feature Alignment.}
Cross-state feature alignment refines the encoder outputs $\SQTokens^{(\StateIdx)}$ and their copies into aligned superquadric tokens $\RefinedSQTokens^{(\StateIdx)}$ and motion tokens $\MotionTokens^{(\StateIdx)}$, respectively.
It uses $L=4$ blocks, each applying frame attention followed by slot-wise attention.
Frame attention jointly processes the $2\NumPrim$ superquadric and motion tokens within each state.
Slot-wise attention operates on $2\NumPrim$ sequences of $\NumStates$ tokens, one for each superquadric slot and token type.
We also apply sinusoidal positional encodings across input states.

\begin{figure}[t]
    \centering
    \includegraphics[width=\linewidth]{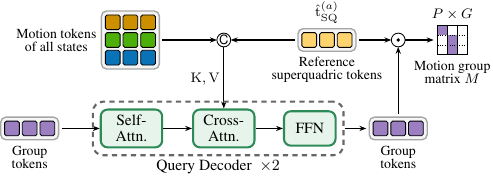}
    \caption{\textbf{Motion Group Decoder.}
    The symbols \motionconcatsym{} and \motionopsym{circle}{$\bullet$} denote concatenation and dot product, respectively.}
    \label{fig:supp_group_decoder}
\end{figure}

\paragraph{Motion Group Decoder.}
\Cref{fig:supp_group_decoder} illustrates the motion group decoder $\GroupDecoder$.
It refines $\NumGroups=16$ learnable group tokens with a two-layer Transformer decoder.
The decoder applies self-attention among the group tokens and cross-attention to the concatenated reference superquadric tokens $\RefinedSQTokens^{(\AnchorIdx)}$ and motion tokens $\{\MotionTokens^{(\StateIdx)}\}_{\StateIdx=1}^{\NumStates}$ from all states.
We compute scaled dot products between projections of the reference superquadric tokens and the refined group tokens, then apply a softmax over motion groups to obtain the motion group matrix $\MotionGroupMatrix\in[0,1]^{\NumPrim\times\NumGroups}$.

\subsection{Loss Details}
\label{sec:supp_training_objectives}

\paragraph{IoU Loss.}
The IoU loss in \cref{eq:iou_reconstruction} uses a soft union of existence-weighted superquadric occupancies, following SuperFlex~\cite{tavernini2026superflex}:
\begin{equation}
\label{eq:supp_occupancy_union}
\begin{aligned}
o_{\PrimIdx}^{(\StateIdx)}(\vx)&=\existparm_{\PrimIdx}\sigma\!\left(-d_{\PrimIdx}^{(\StateIdx)}(\vx)/\tau_{\mathrm{occ}}\right),\\
U_r^{(\StateIdx)}(\vx)&=1-\prod_{\PrimIdx\in\mathcal J_r^{(\StateIdx)}}\left(1-o_{\PrimIdx}^{(\StateIdx)}(\vx)\right).
\end{aligned}
\end{equation}
Here, $d_{\PrimIdx}^{(\StateIdx)}(\vx)$ is the signed radial distance from query point $\vx$ to superquadric $\PrimIdx$, positive outside its surface.
We use the sigmoid function $\sigma$ with temperature $\tau_{\mathrm{occ}}>0$.
For $r>0$, $\mathcal J_r^{(\StateIdx)}$ contains the indices of superquadrics assigned to GT motion group $r$.
For each state, the point-to-superquadric assignments $\AssignMatrix^{(\StateIdx)}$ used here are computed analogously to $\AssignMatrix^{(\AnchorIdx)}$.
Whole-object supervision includes all superquadrics, so $\mathcal J_0^{(\StateIdx)}=\{1,\ldots,\NumPrim\}$.

\paragraph{Overlap Loss.}
We penalize overlap between and within GT motion groups as
\begin{equation}
\label{eq:overlap_components}
\begin{aligned}
&\loverlap^{(\StateIdx)}=\mathbb E_{\vx}\Bigl[\lambda_{\mathrm{cross}}\bigl[\textstyle\sum_{r>0}\bar U_r^{(\StateIdx)}(\vx)-1\bigr]_+\\
&\qquad+\lambda_{\mathrm{intra}}\textstyle\sum_{r>0}\bigl[\sum_{\PrimIdx\in\mathcal J_r}\bar o_{\PrimIdx}^{(\StateIdx)}(\vx)-1\bigr]_+\Bigr].
\end{aligned}
\end{equation}
Using fixed reference-state index sets $\mathcal J_r$, we compute the soft unions $\bar U_r^{(\StateIdx)}$ from $\bar o_{\PrimIdx}^{(\StateIdx)}$ as in \cref{eq:supp_occupancy_union}.
The interior occupancy $\bar o_{\PrimIdx}^{(\StateIdx)}$ uses the same sigmoid after shifting the surface inward.
The coefficients $\lambda_{\mathrm{cross}}$ and $\lambda_{\mathrm{intra}}$ weight the two terms.
We use $[z]_+=\max(z,0)$, and $\mathbb E_{\vx}$ denotes averaging over sampled volumetric query points.

\paragraph{Parent-child Motion Regularization.}
Let $\mathcal A$ contain superquadric pairs $(\PrimIdx',\PrimIdx)$ from annotated parent-child motion groups.
For each pair, $(\DeltaPose_{\PrimIdx'}^{(\StateIdx)})^{-1}\DeltaPose_{\PrimIdx}^{(\StateIdx)}$ gives the child's motion relative to its parent.
We convert these transforms to 6D screw coordinates with the logarithm map and stack them as rows of $X_{\PrimIdx'\PrimIdx}\in\R^{\NumStates\times 6}$.
If the relative motions share a screw axis, each row is that axis vector scaled by a state-specific motion amount.
We fit a rank-one approximation $\widehat X_{\PrimIdx'\PrimIdx}$ with this property and penalize the error:
\begin{equation}
\label{eq:screw_consistency_loss}
\rpc=\frac{1}{\NumStates|\mathcal A|}\sum_{(\PrimIdx',\PrimIdx)\in\mathcal A}\bigl\|X_{\PrimIdx'\PrimIdx}-\widehat X_{\PrimIdx'\PrimIdx}\bigr\|_F^2.
\end{equation}
Here, $\|\cdot\|_F^2$ sums squared matrix entries, and $|\mathcal A|$ counts the pairs.
For root motion groups, we use a virtual parent with identity motion.
The reference-state row is zero, so $\rpc=0$ for $\NumStates<3$.

\subsection{Implementation Details}
\label{sec:supp_implementation}

\paragraph{Dataset Preprocessing.}
\label{sec:supp_data_preparation}
We use 1,917 objects across 36 categories, comprising 1,184 objects from PartNet-Mobility~\cite{xiang2020sapien} and 733 from Articraft~\cite{zhou2026articraft}.
We randomly split objects within each category while approximately preserving category proportions, yielding 1,590 training, 137 validation, and 190 test objects.
The test set contains 108 PartNet-Mobility and 82 Articraft objects.
Among these, 90 PartNet-Mobility objects and 71 Articraft objects have at least one revolute joint.
We compute SR$_{\mathrm{orig}}$ in~\cref{tab:eval-motion,tab:supp-motion} only over these objects, since the axis position is undefined for prismatic joints.

With assistance from OpenAI GPT-6 Astra, we check mesh integrity and repair defective meshes for ground-truth occupancy generation.
We visually inspect all processed samples for interpenetration across articulation states and verify their occupancy annotations.
Occupancy grids use a spacing of $1/2048$ of the reference object's longest bounding-box side.
Each grid is defined in the local coordinate frame of a rigid component.
For each articulation state, we evaluate query occupancy in these local frames and apply logical OR across all components or those within each GT motion group to obtain whole-object or group targets, respectively.

\paragraph{Implementation Details.}
Pretraining starts from pretrained SuperFlex weights and runs for approximately 50k updates using a one-cycle learning rate schedule peaking at $3\times10^{-4}$.
During joint training, we use an effective batch size of 20 objects and learning rates of $10^{-5}$ for pretrained parameters and $5\times10^{-4}$ for newly introduced modules (the alignment module, $\GroupDecoder$, $\MotionHead$, and $\MotionAmountHead$).
For each training batch, we sample $\NumStates$ uniformly from $\{2,3,4\}$ and choose each object's reference state uniformly from its sampled observations.
All sampled states of an object are centered and scaled together using a shared bounding box whose longest side is one.
For TTO, we use the Adam optimizer for 360 iterations with $\mu_{\Delta}=10^{-4}$.
We train the learning-based superquadric baselines, Superquadrics Revisited~(SQ), SuperDec, and SuperFlex, on the same training split as \name{}, starting from their publicly released weights.

\section{Additional Results}
\label{sec:supp_results}

\subsection{Number of Evaluation States}
\label{sec:supp_eval_states}
\begin{figure}[t]
    \centering
    \captionsetup[subfigure]{font=small,skip=2pt}
    \begin{subfigure}[t]{0.4975\linewidth}
        \centering
        \includegraphics[width=\linewidth]{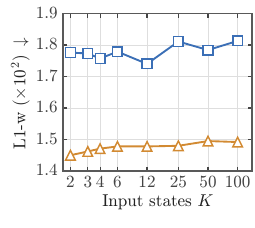}
        \captionsetup{margin={0.247059\linewidth,0.011765\linewidth}}
        \caption{L1-w}
        \label{fig:supp_eval_states_l1w}
    \end{subfigure}\hfill
    \begin{subfigure}[t]{0.4975\linewidth}
        \centering
        \includegraphics[width=\linewidth]{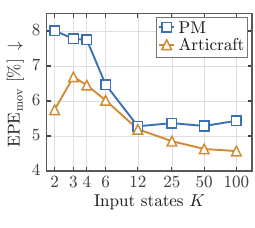}
        \captionsetup{margin={0.182353\linewidth,0.011765\linewidth}}
        \caption{EPE$_{\mathrm{mov}}$}
        \label{fig:supp_eval_states_epe3d}
    \end{subfigure}
    \caption{\textbf{Number of Evaluation States.}
    Mean (a) L1-w ($\times 10^{2}$) and (b) EPE$_{\mathrm{mov}}$ [\%] of \name{} on PartNet-Mobility~(PM) and Articraft.
    The horizontal axes use a logarithmic scale.}
    \label{fig:supp_eval_states}
\end{figure}

For all quantitative evaluations in the main paper, we perform inference using $\NumStates=12$ articulation states per object.
We choose this setting to assess whether \name{}, trained with 2, 3, or 4 states per object, generalizes to a larger number of input states.
We further evaluate \name{} on PartNet-Mobility~\cite{xiang2020sapien} and Articraft~\cite{zhou2026articraft}, varying the number of input articulation states from 2 to 100.
As shown in~\cref{fig:supp_eval_states}, the mean L1-w varies little across these input state counts, indicating stable reconstruction quality beyond the state counts used during training.
The mean EPE$_{\mathrm{mov}}$ tends to decrease as more articulation states are observed.

\subsection{Latency Analysis}
\label{sec:supp_efficiency}
\begin{figure}[t!]
    \centering
    \captionsetup[subfigure]{font=small,skip=2pt}
    \begin{subfigure}[t]{0.74625\linewidth}
        \centering
        \includegraphics[width=\linewidth]{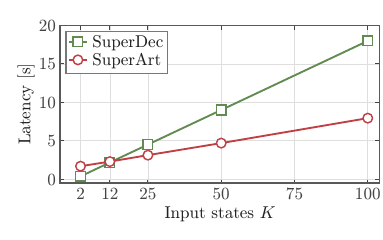}
        \captionsetup{margin={0.156863\linewidth,0.007843\linewidth}}
        \caption{Total latency}
        \label{fig:supp_latency_total}
    \end{subfigure}\hfill
    \begin{subfigure}[t]{0.24875\linewidth}
        \centering
        \includegraphics[width=\linewidth]{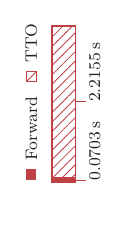}
        \captionsetup{margin=0pt}
        \caption{Breakdown}
        \label{fig:supp_latency_breakdown}
    \end{subfigure}
    \caption{\textbf{Latency Analysis on PartNet-Mobility and Articraft.}
    (a) Mean per-object latency versus the number of input articulation states.
    (b) Breakdown of \name{}'s latency into feed-forward prediction and TTO at $K=12$, averaged over all 190 test objects.}
    \label{fig:supp_latency}
\end{figure}

For the 12-state setting, \name{} takes 2.262 seconds per object on PartNet-Mobility and 2.317 seconds on Articraft, including feed-forward prediction and TTO, as reported in~\cref{tab:eval-shape,tab:supp-shape}.
\Cref{fig:supp_latency} shows how total processing time varies with the number of input states and provides a breakdown for 12 states.
With 100 input states, the mean total processing time over all 190 test objects is 7.941 seconds per object.

\subsection{Qualitative Ablation Analysis}
\label{sec:supp_ablations}
\begin{figure}[t!]
    \centering
    \begingroup
    \footnotesize
    \setlength{\tabcolsep}{0pt}
    \renewcommand{\arraystretch}{0}
    \edef\ablationlabelwidth{\the\dimexpr2\ht\strutbox+2\dp\strutbox\relax}
    \edef\ablationimagewidth{\the\dimexpr(\linewidth-\ablationlabelwidth-7pt)/3\relax}
    \edef\ablationinsetwidth{\the\dimexpr\ablationimagewidth*42/100\relax}
    \tikzset{
        ablation inset west/.style={anchor=south west, at={([xshift=0.3pt,yshift=0.3pt]whole.south west)}},
        ablation inset east/.style={anchor=south east, at={([xshift=-0.3pt,yshift=0.3pt]whole.south east)}},
        ablation zoom/.style={draw=black, line width=0.6pt},
        ablation link/.style={draw=black, line width=0.4pt},
    }
    \newcommand{\ablationlinkeast}{\draw[ablation link] (boxne) -- (inset.north east) (boxsw) -- (inset.south west);}
    \newcommand{\ablationlinkwest}{\draw[ablation link] (boxsw |- boxne) -- (inset.north west) (boxne |- boxsw) -- (inset.south east);}
    \newcommand{\ablationcell}[7]{\begin{tikzpicture}[x=\ablationimagewidth,y=\ablationimagewidth]
        \node[inner sep=0pt,outer sep=0pt,anchor=south west] (whole) at (0,0) {#1};
        \coordinate (boxsw) at (#4,#5);
        \coordinate (boxne) at (#6,#7);
        \draw[ablation zoom] (boxsw) rectangle (boxne);
        \node[ablation inset #3,inner sep=0pt,outer sep=0pt,fill=white] (inset) {#2};
        \csname ablationlink#3\endcsname
        \draw[ablation zoom] (inset.south west) rectangle (inset.north east);
        \pgfresetboundingbox
        \useasboundingbox (whole.south west) rectangle (whole.north east);
    \end{tikzpicture}}
    \newcommand{\ablationlabel}[1]{$\vcenter{\hbox{\rotatebox{90}{\renewcommand{\arraystretch}{1}\begin{tabular}{@{}c@{}}#1\end{tabular}}}}$}
    \newcommand{\ablationblock}[1]{$\vcenter{\hbox{\begin{tabular}{@{}c@{\hspace{2pt}}c@{\hspace{2pt}}c@{}}#1\end{tabular}}}$}
    \begin{tabular}{@{}c@{\hspace{3pt}}c@{}}
        & \begin{tabular}{@{}c@{\hspace{2pt}}c@{\hspace{2pt}}c@{}}
            \makebox[\ablationimagewidth]{Reference} & \makebox[\ablationimagewidth]{State A} & \makebox[\ablationimagewidth]{State B}
          \end{tabular} \\ \addlinespace[3pt]
        \ablationlabel{\name{} \\ w/o $\GroupDecoder$, $\lgrouping$} & \ablationblock{%
            \includegraphics[width=\ablationimagewidth]{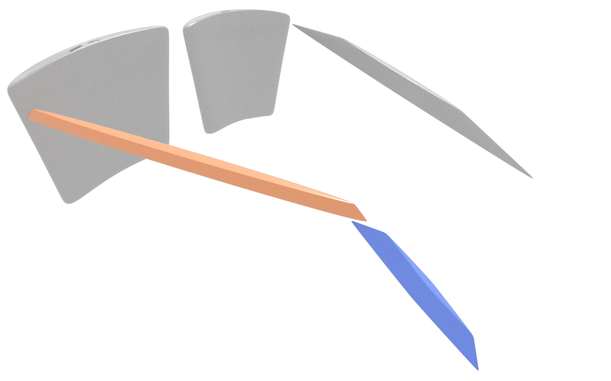} &
            \ablationcell{\includegraphics[width=\ablationimagewidth]{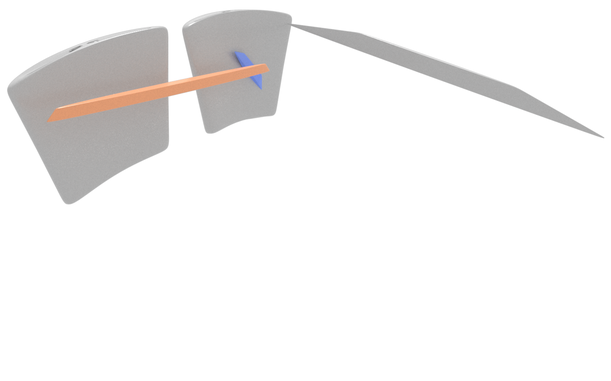}}{\includegraphics[width=\ablationinsetwidth]{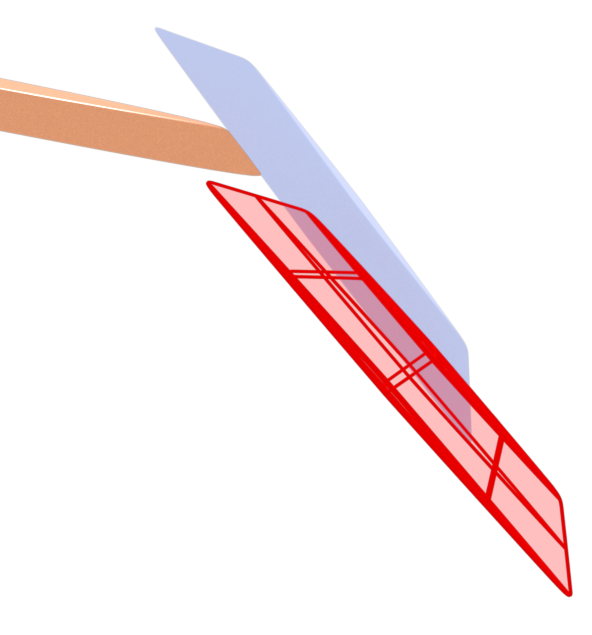}}{east}{0.328}{0.455}{0.463}{0.562} &
            \ablationcell{\includegraphics[width=\ablationimagewidth]{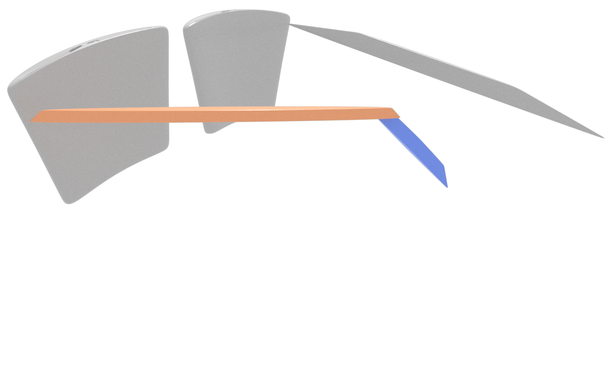}}{\includegraphics[width=\ablationinsetwidth]{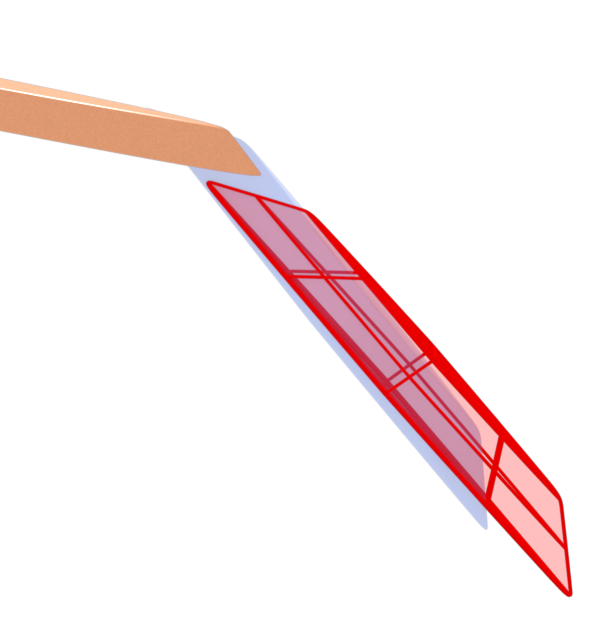}}{west}{0.554}{0.294}{0.755}{0.471}} \\ \addlinespace[8pt]
        \ablationlabel{\name{}} & \ablationblock{%
            \includegraphics[width=\ablationimagewidth]{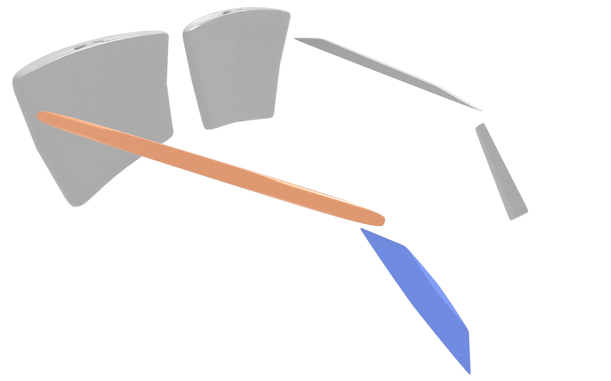} &
            \ablationcell{\includegraphics[width=\ablationimagewidth]{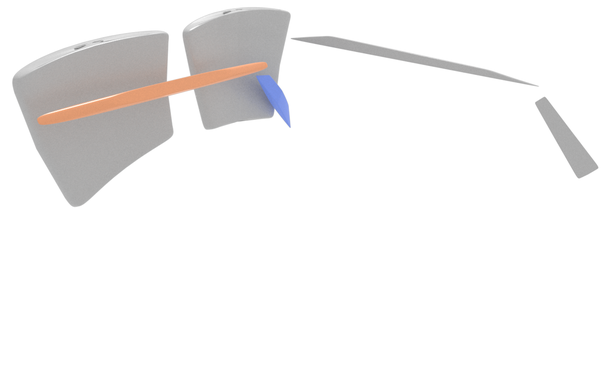}}{\includegraphics[width=\ablationinsetwidth]{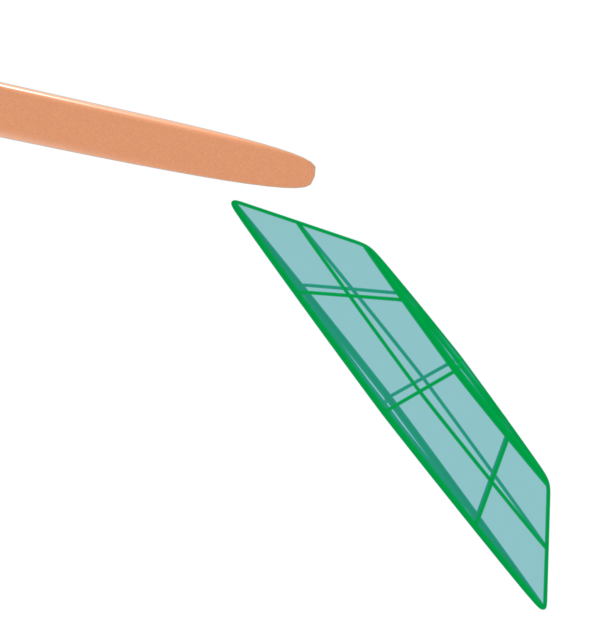}}{east}{0.353}{0.392}{0.498}{0.545} &
            \ablationcell{\includegraphics[width=\ablationimagewidth]{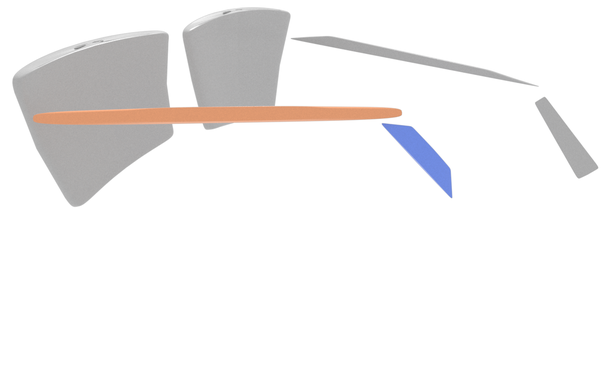}}{\includegraphics[width=\ablationinsetwidth]{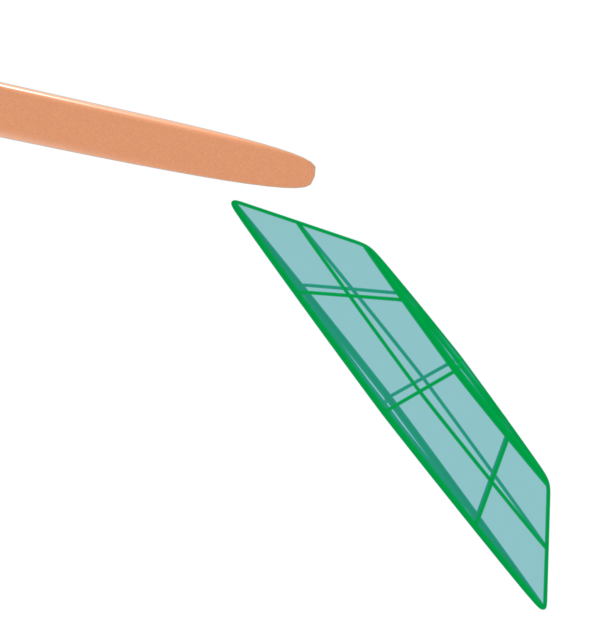}}{west}{0.559}{0.277}{0.762}{0.471}}
    \end{tabular}
    \endgroup
    \caption{\textbf{Ablation of Motion Grouping.}
    The wireframes show where the blue superquadric would be if it moved rigidly with the orange superquadric.}
    \label{fig:supp_ablation}
\end{figure}

\begin{table*}[t]
\centering
\small
\setlength{\tabcolsep}{2.5pt}
\renewcommand{\arraystretch}{1.12}
\begin{tabularx}{\textwidth}{@{}lcc|*{7}{Y}>{\columncolor{white}[\tabcolsep][0pt]}Y@{}}
\toprule
\multicolumn{3}{c|}{} & \multicolumn{3}{c}{\textbf{Reconstruction}} & \multicolumn{3}{c}{\textbf{Consistency}} & \multicolumn{1}{c}{\textbf{Sparsity}} & \multicolumn{1}{c}{\textbf{Latency}} \\
\cmidrule(lr){4-6}\cmidrule(lr){7-9}\cmidrule(lr){10-10}\cmidrule(l){11-11}
\textbf{Method} & \textbf{T\&B} & \textbf{Motion group} & \textbf{L1-s} $\downarrow$ & \textbf{L1-m} $\downarrow$ & \textbf{L1-w} $\downarrow$ & \textbf{Std-s} $\downarrow$ & \textbf{Std-m} $\downarrow$ & \textbf{Std-w} $\downarrow$ & \textbf{\#\,Prim.} $\downarrow$ & \textbf{Time} $\downarrow$ \\
\midrule
\rowcolor{black!5}
\multicolumn{11}{l}{\textit{Optimization-based, per-state}} \\
\cgray EMS~\cite{liu2022robust} & \cgray\xmark & \cgray\xmark & \cgray$7.520$ & \cgray$8.220$ & \cgray$4.552$ & \cgray$3.456$ & \cgray$2.611$ & \cgray$0.896$ & \cgray$13.720$ & \cgray$4.136$ \\
\cgray MP~\cite{liu2023marching} & \cgray\xmark & \cgray\xmark & \cgray$1.939$ & \cgray$1.940$ & \cgray$1.958$ & \cgray$0.414$ & \cgray$0.664$ & \cgray$0.336$ & \cgray$130.460$ & \cgray$618.051$ \\
\midrule
\rowcolor{black!5}
\multicolumn{11}{l}{\textit{Learning-based, per-state}} \\
SQ~\cite{Paschalidou2019CVPR} & \xmark & \xmark & $5.171$ & $7.043$ & $3.564$ & $1.236$ & $1.462$ & $0.391$ & \cellcolor{rankfirst}$\mathbf{4.000}$ & \cellcolor{rankfirst}$\mathbf{0.015}$ \\
SuperDec~\cite{fedele2025superdec} & \xmark & \xmark & $2.440$ & $3.008$ & $1.834$ & $0.719$ & \cellcolor{ranksecond}$0.942$ & $0.152$ & $7.132$ & \cellcolor{ranksecond}$2.191$ \\
SuperFlex~\cite{tavernini2026superflex} & \cmark & \xmark & \cellcolor{ranksecond}$1.932$ & \cellcolor{ranksecond}$2.453$ & \cellcolor{rankfirst}$\mathbf{1.451}$ & \cellcolor{ranksecond}$0.473$ & $1.091$ & \cellcolor{ranksecond}$0.098$ & \cellcolor{ranksecond}$6.140$ & $69.164$ \\
\midrule
\rowcolor{black!5}
\multicolumn{11}{l}{\textit{Learning-based, multi-state}} \\
\textbf{\name{} (Ours)} & \cmark & \cmark & \cellcolor{rankfirst}$\mathbf{1.599}$ & \cellcolor{rankfirst}$\mathbf{2.115}$ & \cellcolor{ranksecond}$1.478$ & \cellcolor{rankfirst}$\mathbf{0.088}$ & \cellcolor{rankfirst}$\mathbf{0.252}$ & \cellcolor{rankfirst}$\mathbf{0.039}$ & $7.280$ & $2.317$ \\
\bottomrule
\end{tabularx}
\caption{\textbf{Reconstruction on Articraft.}
Metric scales, units, and highlighting follow \Cref{tab:eval-shape}.}
\label{tab:supp-shape}
\end{table*}

\begin{table}[t]
\centering
\small
\setlength{\tabcolsep}{2pt}
\begin{tabular*}{\linewidth}{@{\extracolsep{\fill}}lcccc@{}}
\toprule
\textbf{Method} & \textbf{mIoU}$\uparrow$ & \textbf{EPE}$_{\mathrm{mov}}\!\downarrow$ & \textbf{SR}$_{\mathrm{axis}}\!\uparrow$ & \textbf{SR}$_{\mathrm{orig}}\!\uparrow$ \\
\midrule
MBS~\cite{huang2021multibodysync} & $0.628$ & $7.797$ & $0.573$ & $0.775$ \\
ReArt~\cite{liu2023reart} & $0.606$ & $8.521$ & $0.585$ & $0.662$ \\
Particulate~\cite{li2026particulate} & $0.500$ & -- & $0.634$ & $0.592$ \\
\midrule
\textbf{\name{} (Ours)} & $\mathbf{0.718}$ & $\mathbf{5.193}$ & $\mathbf{0.854}$ & $\mathbf{0.901}$ \\
\bottomrule
\end{tabular*}
\caption{\textbf{Articulated Motion Recovery on Articraft.}
Metric scales and units follow \cref{tab:eval-motion}.}
\label{tab:supp-motion}
\end{table}

\Cref{fig:supp_ablation} compares \name{} with the variant without $\GroupDecoder$ and $\lgrouping$.
This variant predicts a separate motion for each superquadric instead of a shared motion for each motion group.
In the eyeglasses example, superquadrics representing the same physical part move differently across states, changing the reconstructed shape of the glasses arm.
In contrast, \name{} preserves their relative configuration by applying a shared rigid transformation within each motion group.

\subsection{Experiments on Articraft}
\label{sec:supp_articraft}
We compare \name{} with the baselines on the test set from Articraft~\cite{zhou2026articraft}.
The reconstruction and motion recovery results in~\cref{tab:supp-shape,tab:supp-motion} broadly follow the trends observed on PartNet-Mobility.
\name{} yields lower L1 reconstruction errors on Articraft than on PartNet-Mobility.
For L1-s and L1-m, we assign superquadrics to GT regions by nearest-surface majority voting and compute Chamfer distances.

\subsection{D-Prism Comparison}
\label{sec:supp_dprism}
\begin{figure*}[t!]
    \centering
    \begingroup
    \small
    \setlength{\tabcolsep}{0pt}
    \renewcommand{\arraystretch}{1}
    \addtolength{\aboverulesep}{3pt}
    \addtolength{\belowrulesep}{3pt}
    \edef\dprismlabelwidth{\the\dimexpr\ht\strutbox+\dp\strutbox\relax}
    \edef\dprismimagewidth{\the\dimexpr(\textwidth-\dprismlabelwidth-\dprismlabelwidth-12pt)/3\relax}
    \newcommand{\dprismcenter}[1]{$\vcenter{\hbox{#1}}$}
    \newcommand{\dprismlabel}[1]{\dprismcenter{\rotatebox{90}{\strut#1}}}
    \newcommand{\dprismvideo}[2]{\dprismcenter{\begin{tikzpicture}[x=\dprismimagewidth,y=\dprismimagewidth]
        \node[inner sep=0pt,outer sep=0pt,anchor=south west] at (0,0) {#1};
        \node[inner sep=1pt,outer sep=0pt,anchor=south east,fill=white,fill opacity=0.8,text opacity=1] at (1,0) [xshift=-1pt,yshift=1pt] {\footnotesize#2};
        \fill[black!80] (0,{600/1644}) rectangle (1,{600/1644+0.034});
        \fill[black!80] (0,-0.034) rectangle (1,0);
        \foreach \hole in {0,...,19} {
            \fill[white,rounded corners=0.3pt] ({(\hole+0.5)/20-0.011},{600/1644+0.011}) rectangle ++(0.022,0.012);
            \fill[white,rounded corners=0.3pt] ({(\hole+0.5)/20-0.011},-0.023) rectangle ++(0.022,0.012);
        }
    \end{tikzpicture}}}
    \newcommand{\dprismrow}[4]{\hbox{\dprismlabel{#1}\hspace{3pt}#2\hspace{4pt}#3\hspace{4pt}#4}}
    \newcommand{\dprismgroup}[3]{\dprismlabel{#1}\hspace{1pt}\dprismcenter{\vbox{\offinterlineskip#2\kern2pt#3}}}
    \begin{tabular}{@{}c@{}}
        \hspace{\dprismlabelwidth}\hspace{\dprismlabelwidth}\hspace{4pt}%
        \makebox[\dprismimagewidth]{Box}\hspace{4pt}%
        \makebox[\dprismimagewidth]{Pliers}\hspace{4pt}%
        \makebox[\dprismimagewidth]{Folding chair} \\ \addlinespace[2pt]
        \dprismgroup{D-Prism~\cite{yu2026dprism}}
            {\dprismrow{Input Video}
                {\dprismvideo{\includegraphics[width=\dprismimagewidth]{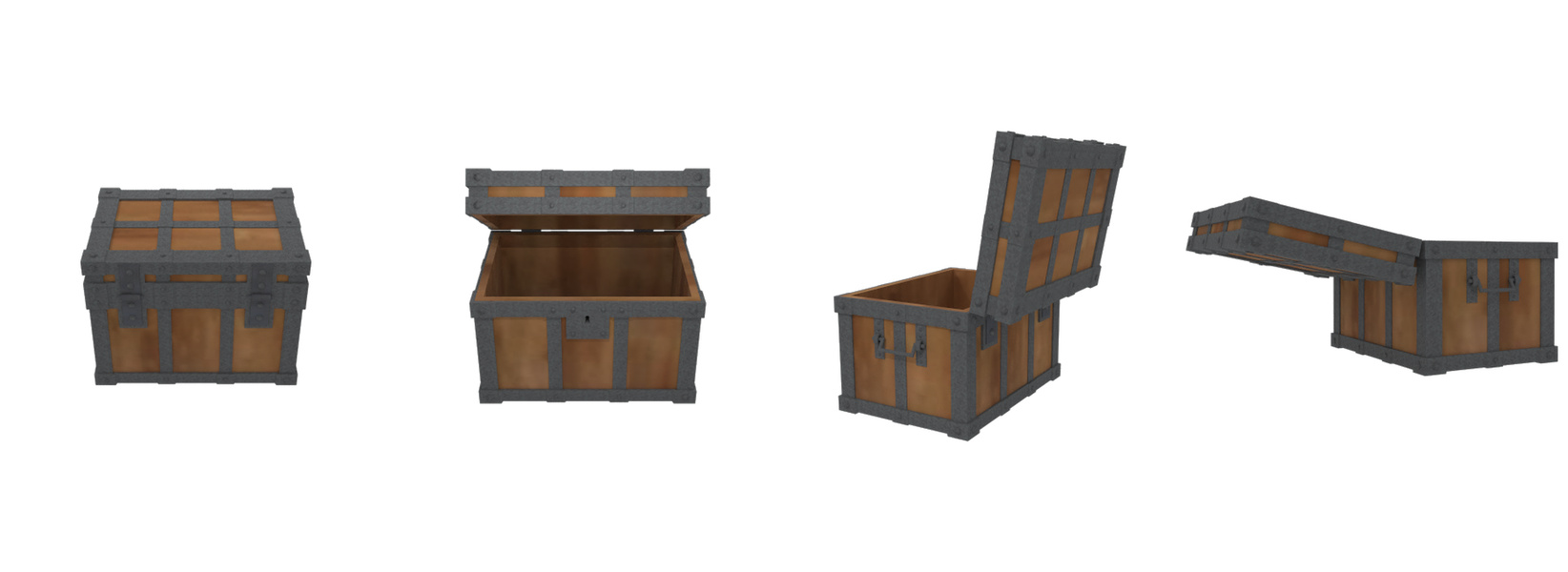}}{315 frames}}
                {\dprismvideo{\includegraphics[width=\dprismimagewidth]{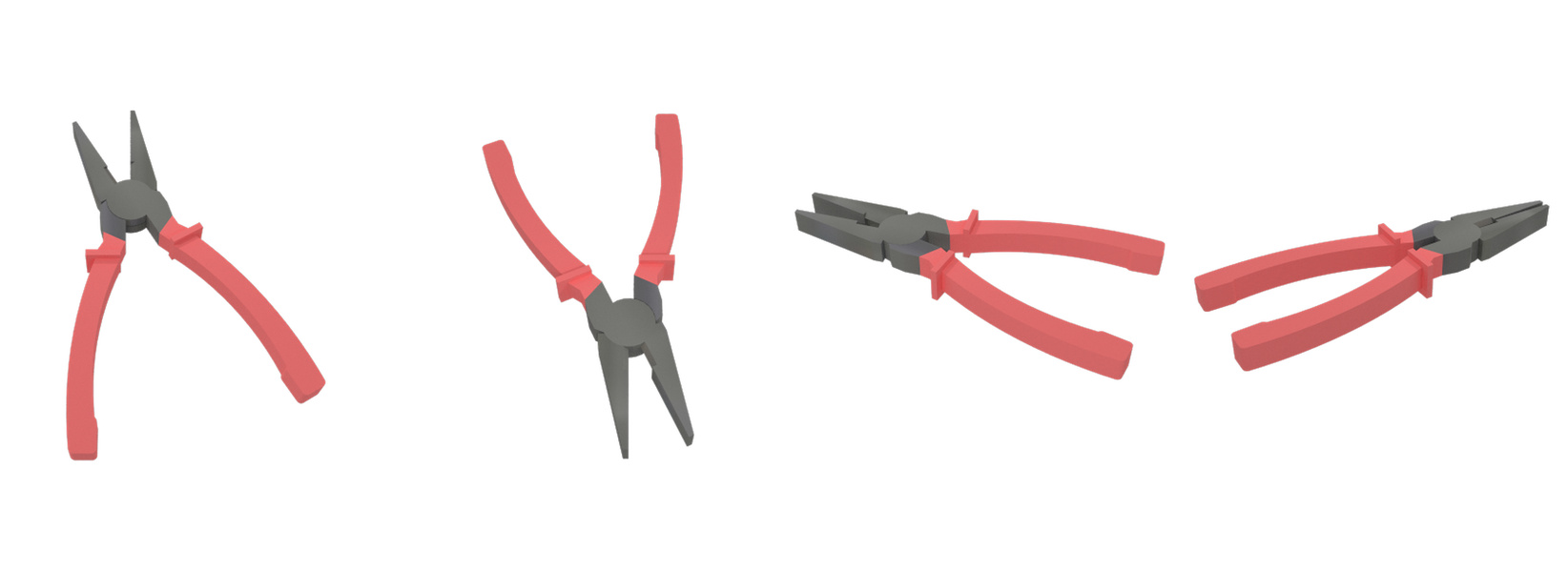}}{315 frames}}
                {\dprismvideo{\includegraphics[width=\dprismimagewidth]{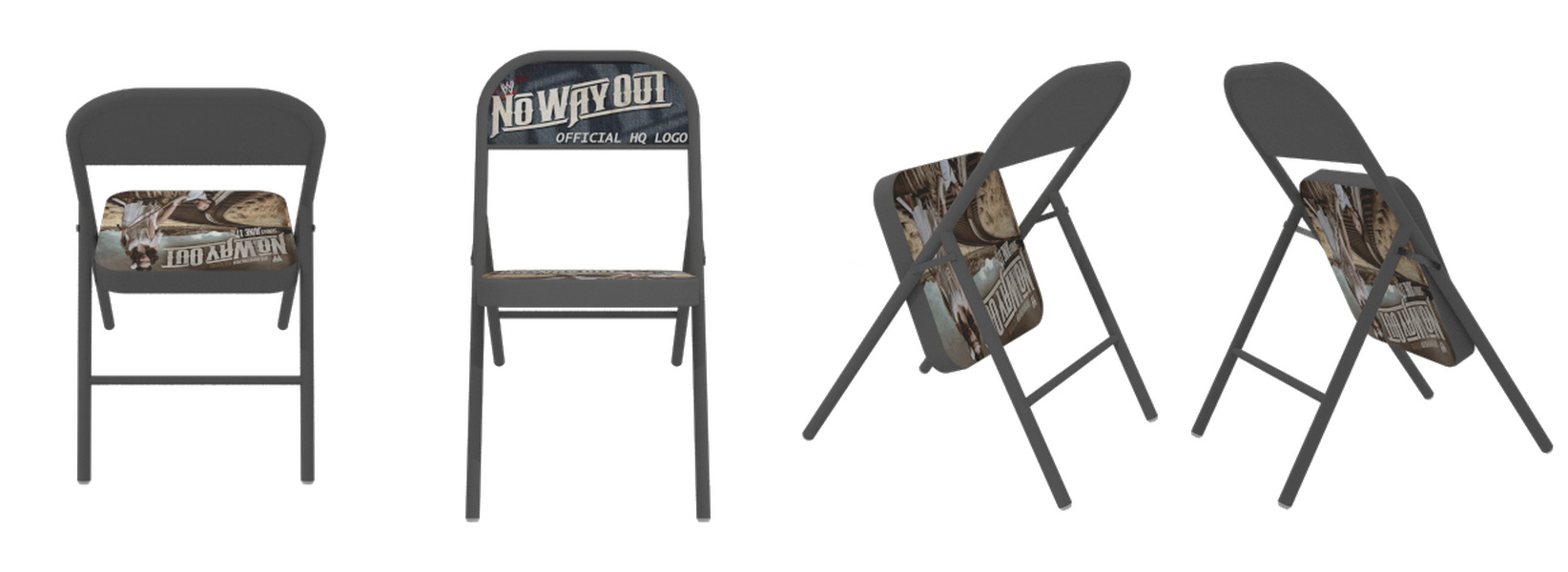}}{315 frames}}}
            {\dprismrow{SQ Output}
                {\dprismcenter{\includegraphics[width=\dprismimagewidth]{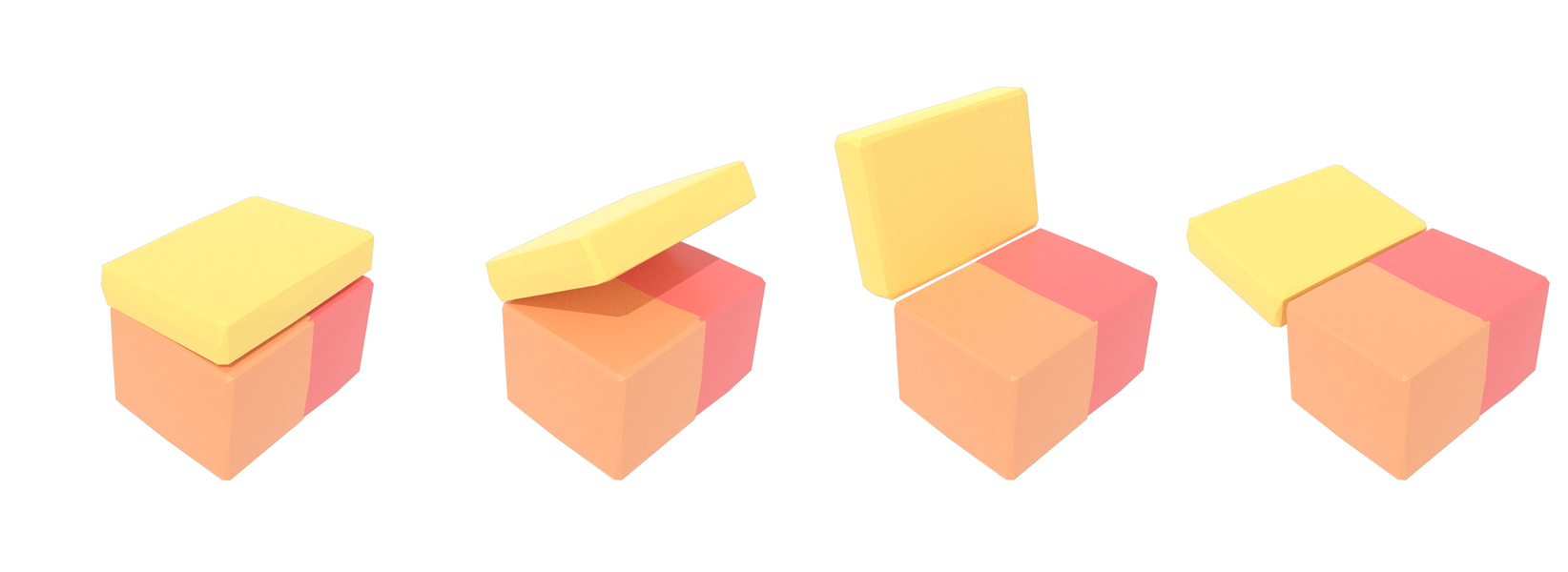}}}
                {\dprismcenter{\includegraphics[width=\dprismimagewidth]{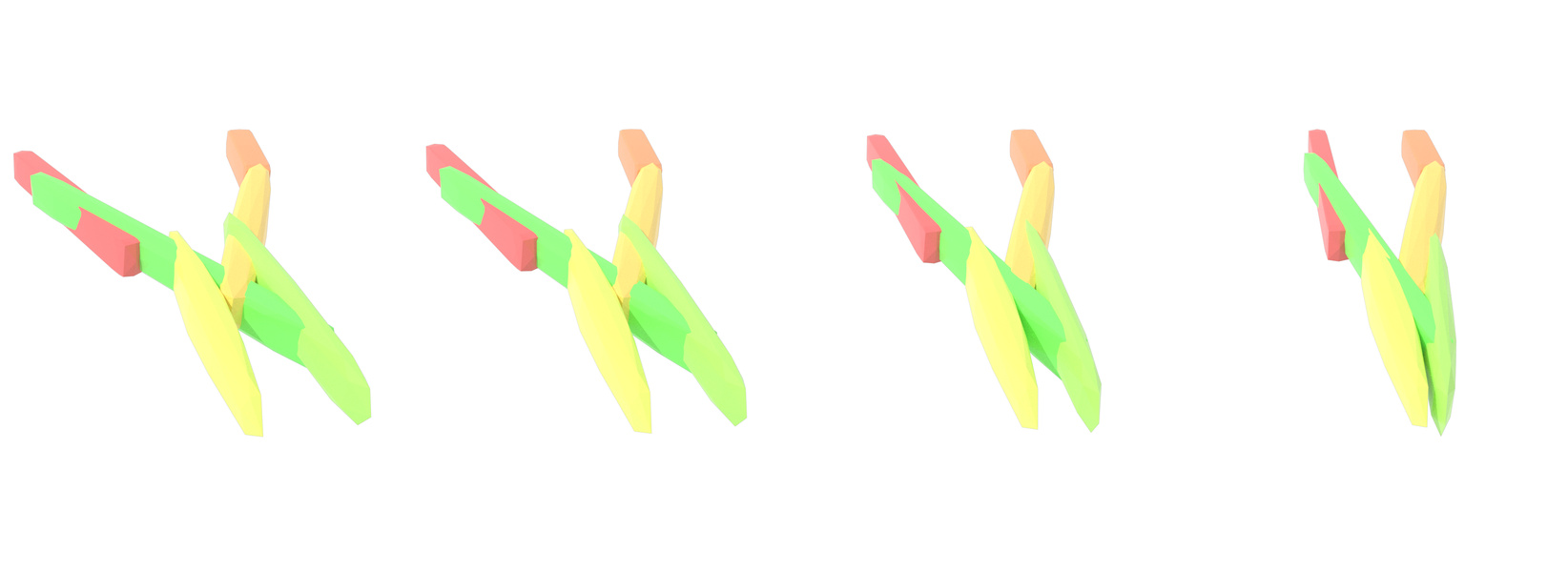}}}
                {\dprismcenter{\includegraphics[width=\dprismimagewidth]{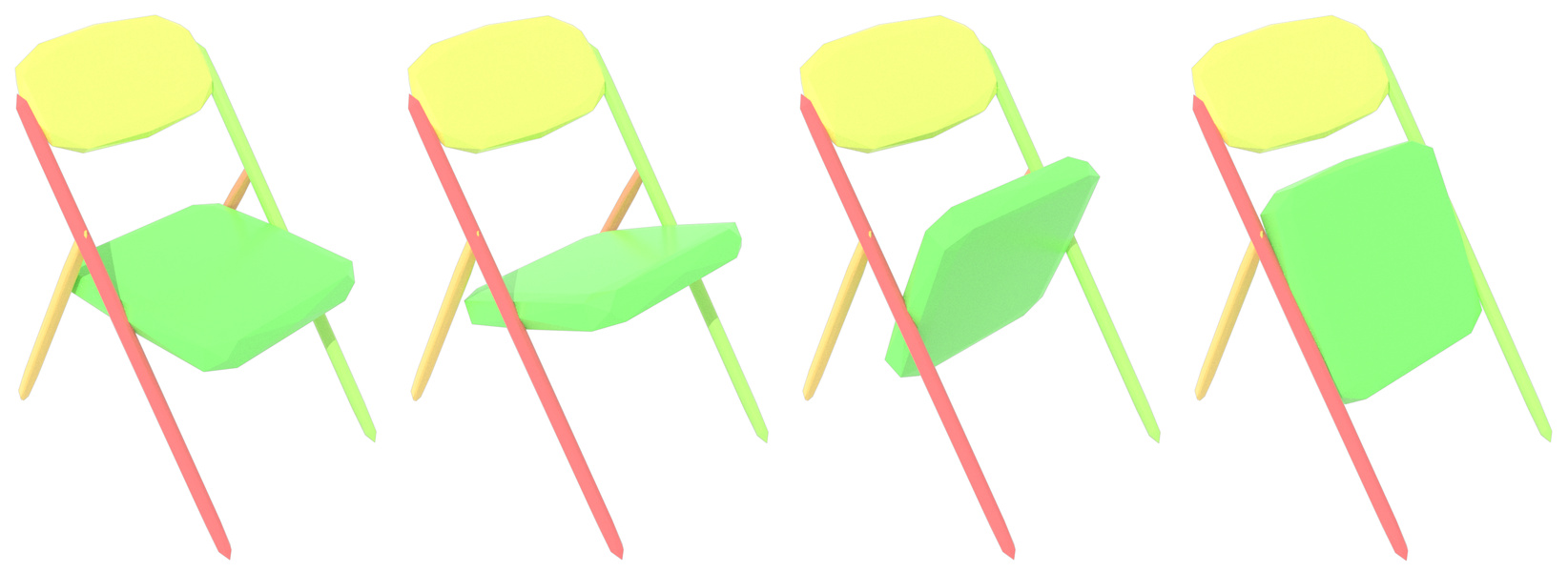}}}} \\
        \midrule[0.02em]
        \dprismgroup{\textbf{\name{} (Ours)}}
            {\dprismrow{Input Point Cloud}
                {\dprismcenter{\includegraphics[width=\dprismimagewidth]{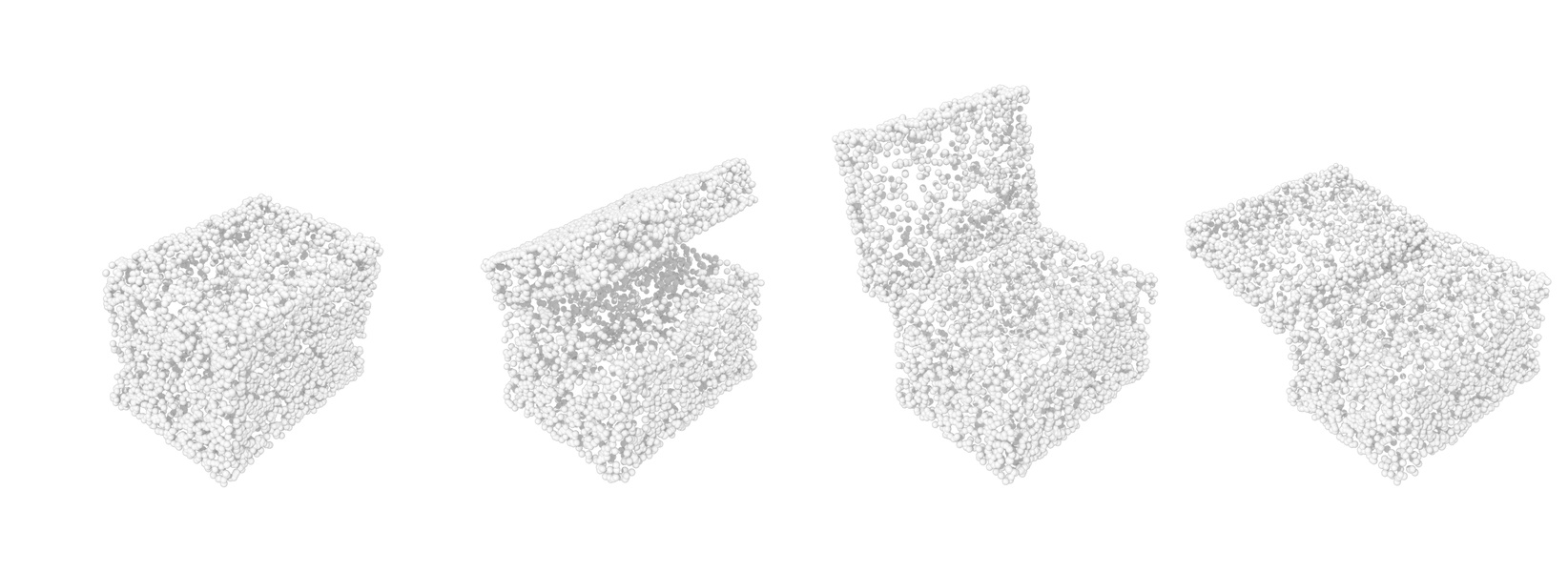}}}
                {\dprismcenter{\includegraphics[width=\dprismimagewidth]{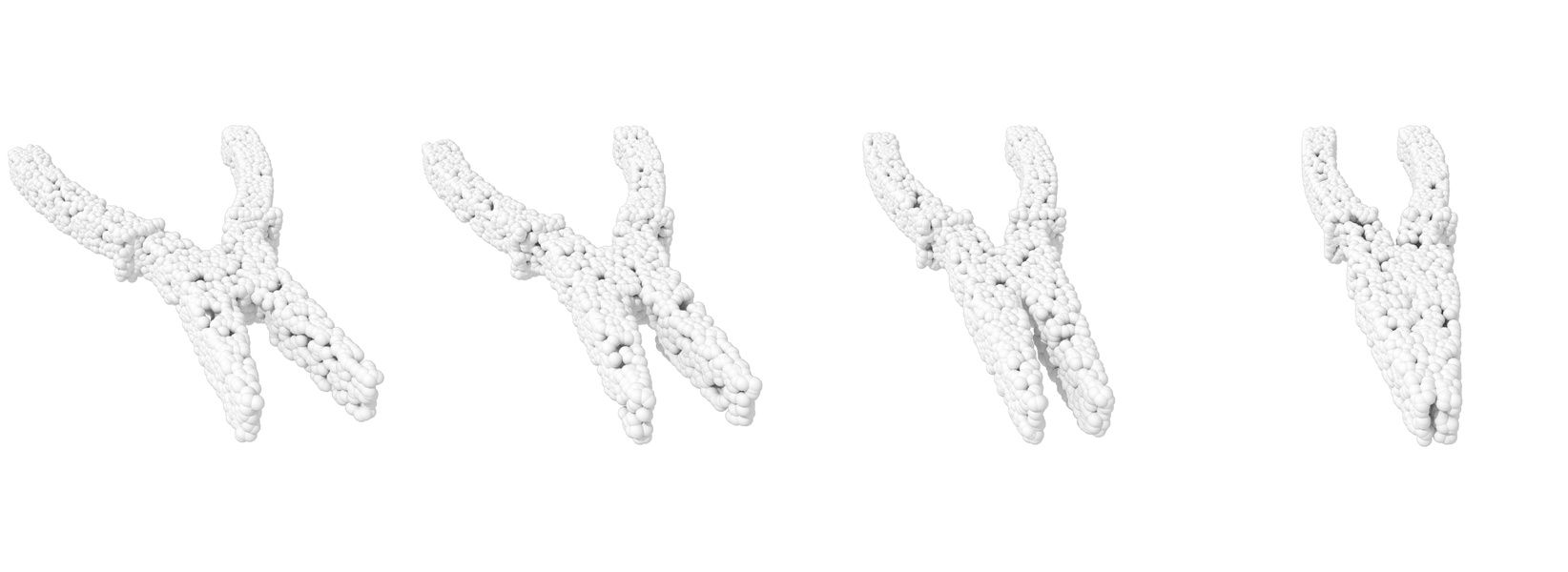}}}
                {\dprismcenter{\includegraphics[width=\dprismimagewidth]{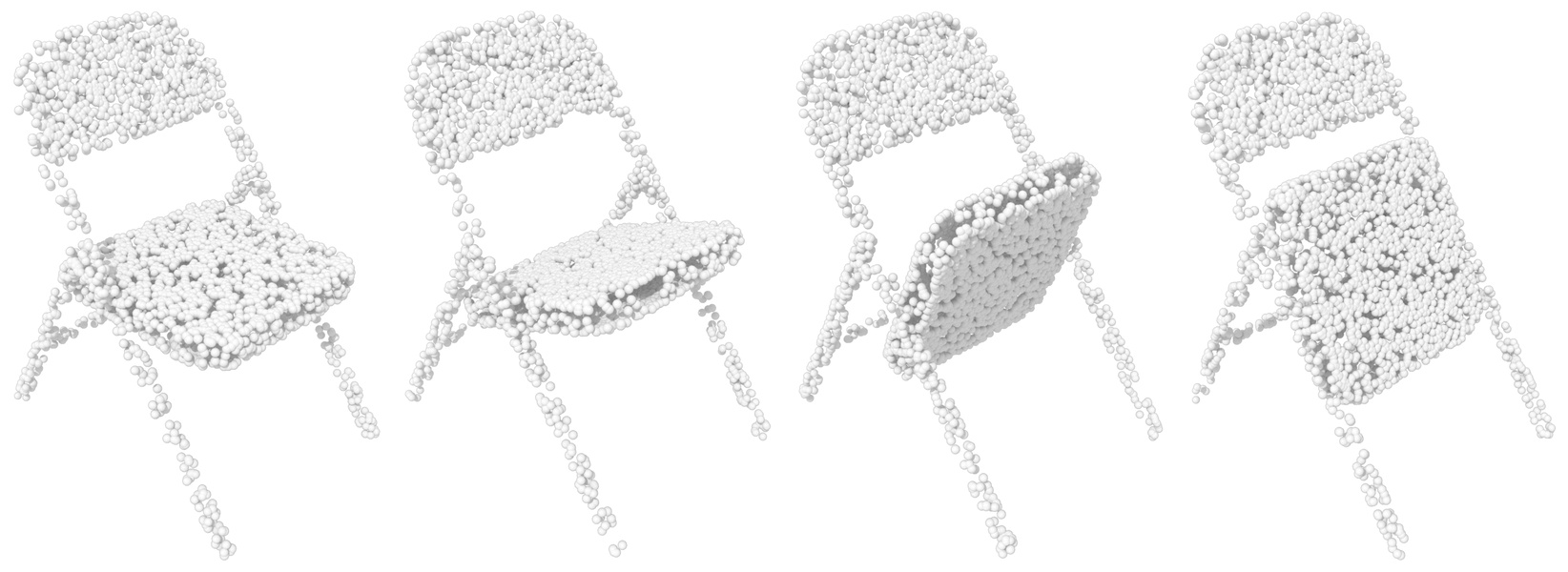}}}}
            {\dprismrow{SQ Output}
                {\dprismcenter{\includegraphics[width=\dprismimagewidth]{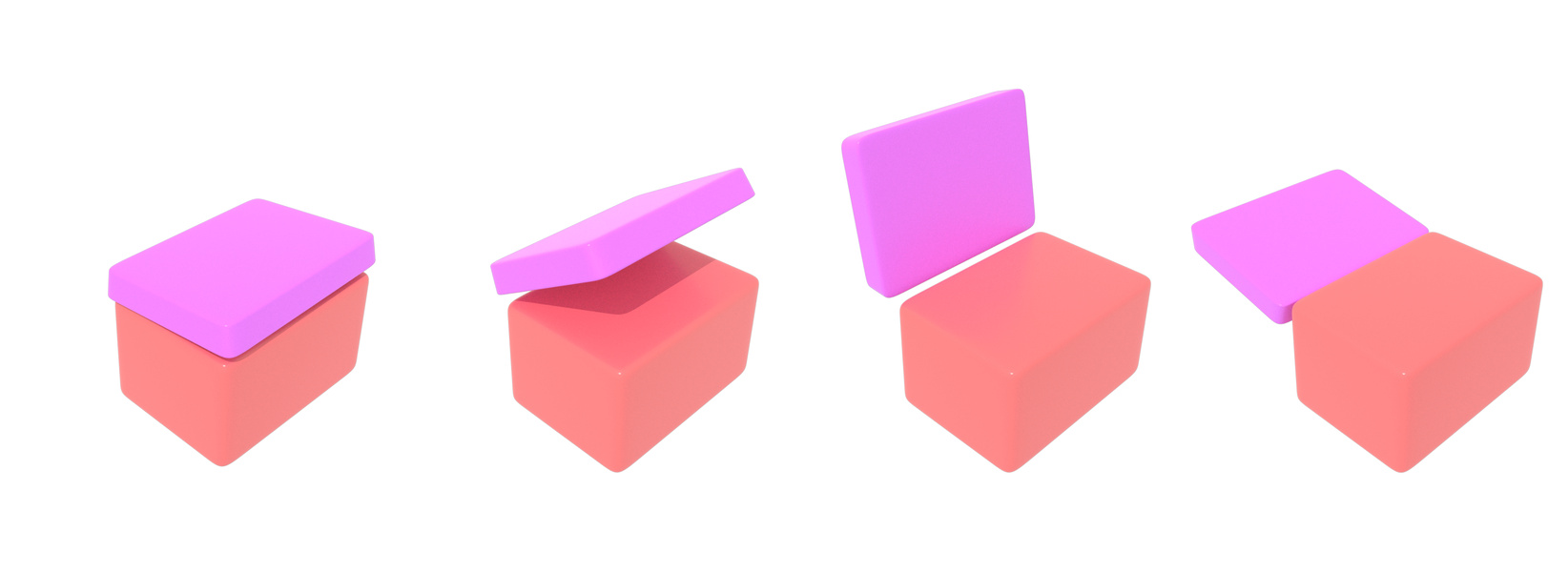}}}
                {\dprismcenter{\includegraphics[width=\dprismimagewidth]{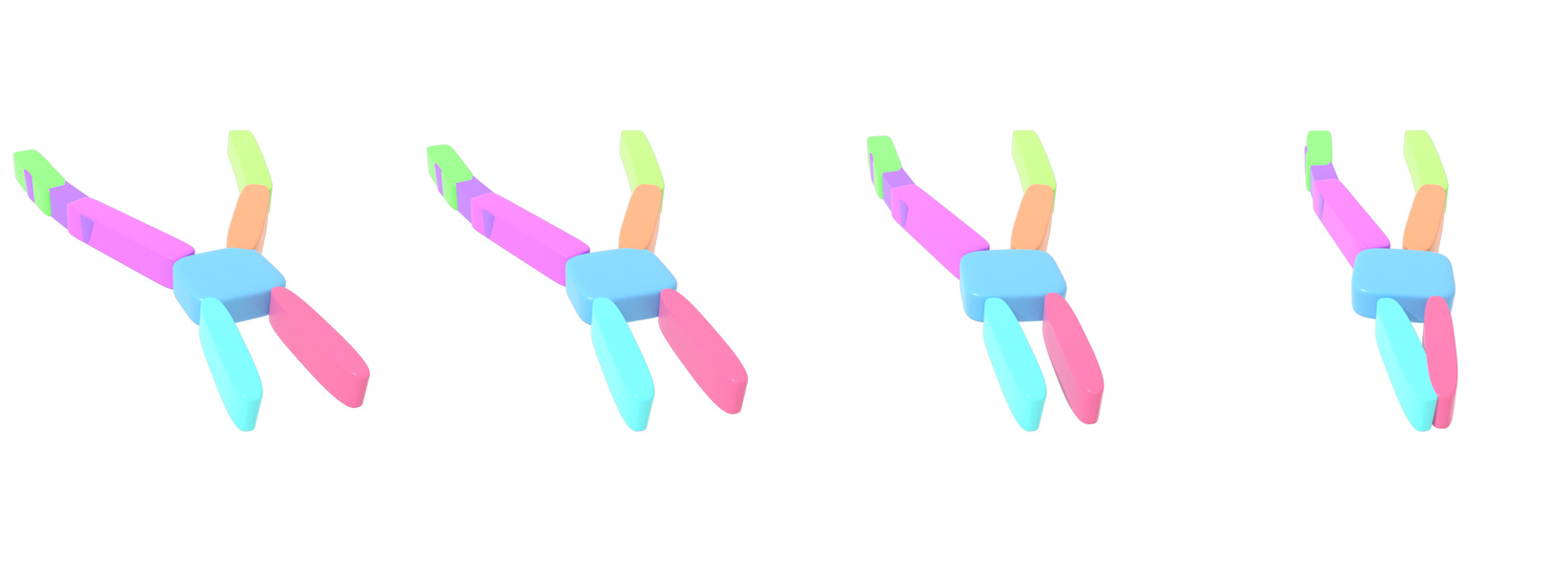}}}
                {\dprismcenter{\includegraphics[width=\dprismimagewidth]{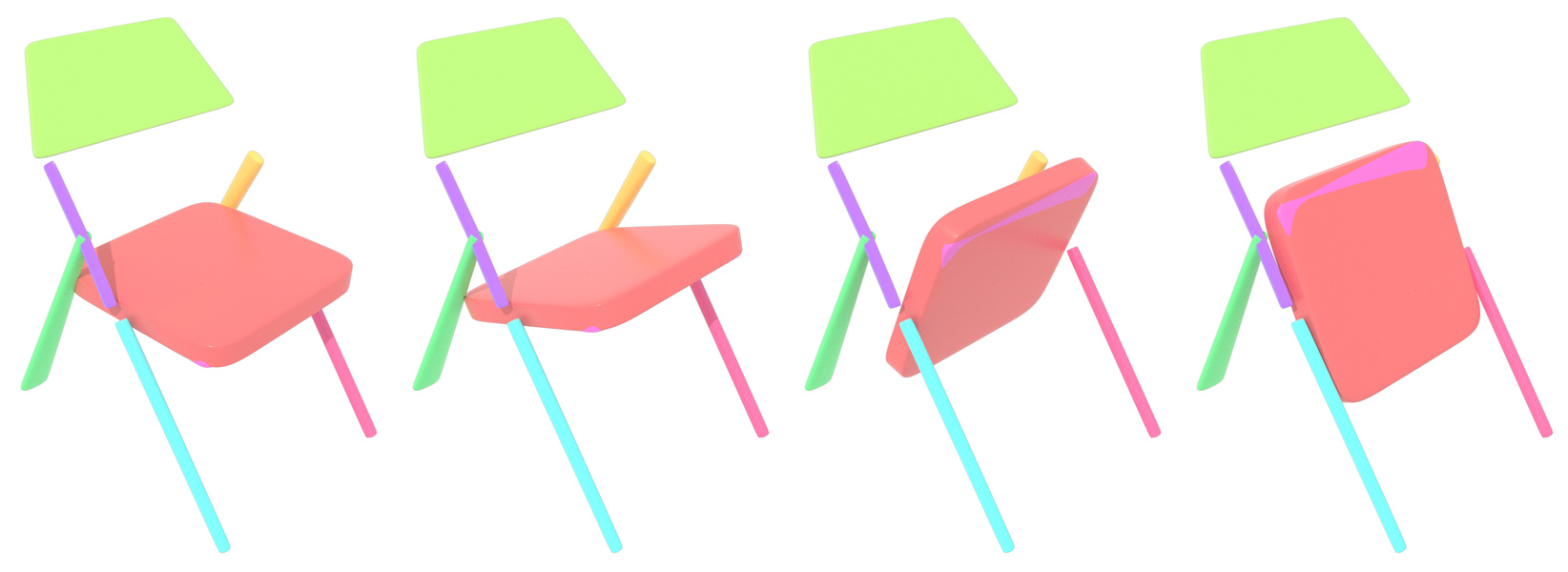}}}}
    \end{tabular}
    \endgroup
    \caption{\textbf{Qualitative Comparison with D-Prism.}
}
    \label{fig:supp_dprism}
\end{figure*}

D-Prism~\cite{yu2026dprism} recovers geometry and motion from calibrated monocular video and object masks through per-instance optimization.
It binds 3D Gaussians~\cite{kerbl3Dgaussians} to superquadric surfaces and uses Gaussian splatting to jointly optimize geometry, motion, and appearance for photorealistic reconstruction.
\name{} instead takes multi-state point clouds as input, so differences in inputs and reconstruction objectives make a direct quantitative comparison difficult.

We therefore compare the methods qualitatively on a box, pliers, and a folding chair from D-Prism's evaluation data, all absent from our training set.
For \name{}, we randomly select 12 timestamps from each video and sample input point clouds from the corresponding object meshes provided by the dataset.
For the results shown in~\cref{fig:supp_dprism}, D-Prism optimization and refinement took 1.6 to 3.0 hours per object on an NVIDIA RTX 4090 GPU.

\subsection{Limitations}
\label{sec:supp_limitations}
\begin{figure}[t]
    \centering
    \begingroup
    \footnotesize
    \setlength{\tabcolsep}{0pt}
    \renewcommand{\arraystretch}{0}
    \edef\limitationslabelwidth{\the\dimexpr\ht\strutbox+\dp\strutbox\relax}
    \edef\limitationsimagewidth{\the\dimexpr(\linewidth-\limitationslabelwidth-7pt)/2\relax}
    \newcommand{\limitationscenter}[1]{$\vcenter{\hbox{#1}}$}
    \newcommand{\limitationslabel}[1]{\limitationscenter{\rotatebox{90}{\strut#1}}}
    \newcommand{\limitationsstates}{\makebox[\dimexpr\limitationsimagewidth/2\relax]{Reference}\makebox[\dimexpr\limitationsimagewidth/2\relax]{State}}
    \captionsetup[subfigure]{font=small,skip=2pt}
    \begin{tabular}{@{}c@{\hspace{3pt}}c@{\hspace{4pt}}c@{}}
        & \limitationsstates & \limitationsstates \\ \addlinespace[3pt]
        \limitationslabel{Input}
            & \limitationscenter{\includegraphics[width=\limitationsimagewidth]{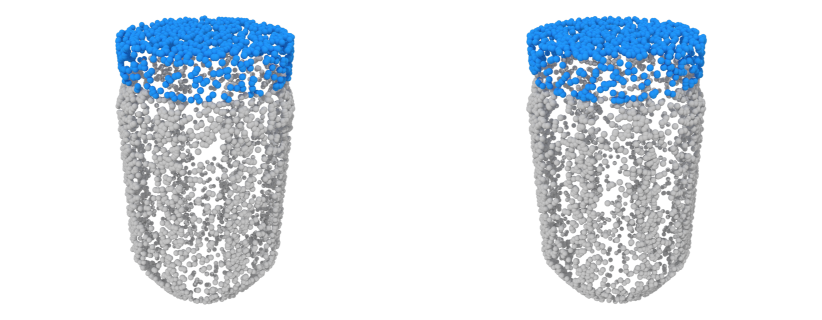}}
            & \limitationscenter{\includegraphics[width=\limitationsimagewidth]{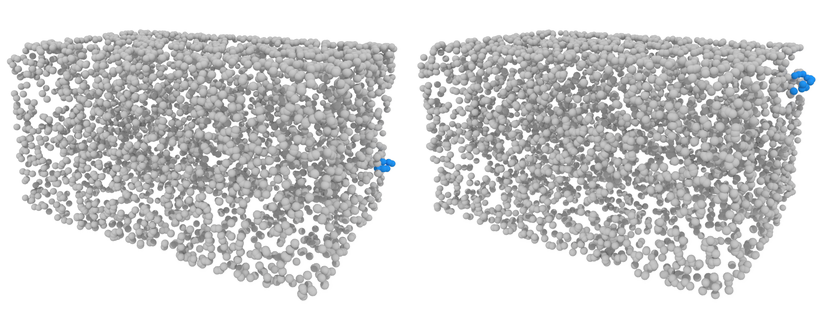}} \\ \addlinespace[3pt]
        \limitationslabel{\name{}}
            & \limitationscenter{\includegraphics[width=\limitationsimagewidth]{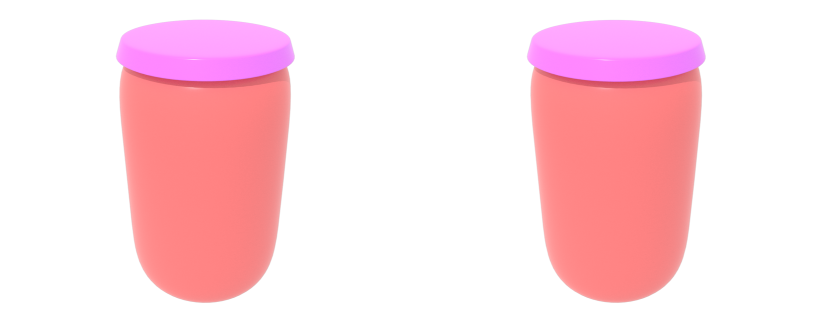}}
            & \limitationscenter{\includegraphics[width=\limitationsimagewidth]{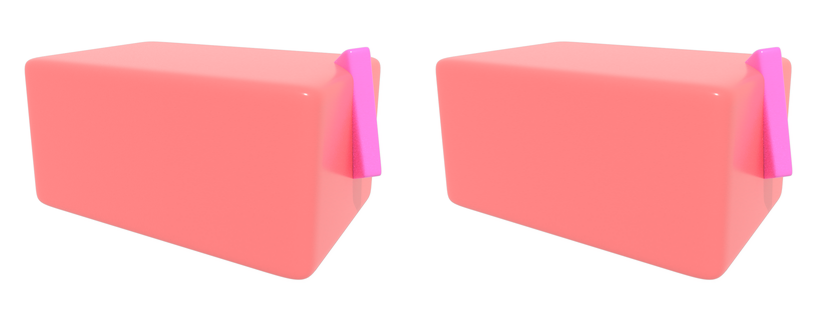}} \\ \addlinespace[2pt]
        & \begin{subfigure}[t]{\limitationsimagewidth}
            \centering
            \caption{Superquadric symmetry}
            \label{fig:supp_limitations_symmetry}
        \end{subfigure}
            & \begin{subfigure}[t]{\limitationsimagewidth}
            \centering
            \caption{Small moving part}
            \label{fig:supp_limitations_small}
        \end{subfigure}
    \end{tabular}
    \endgroup
    \caption{\textbf{Failure Cases of \name{}.}
    Input point clouds and reconstructions of a bottle and a toaster in two articulation states.
    In the inputs, blue points highlight the moving parts for visualization only.}
    \label{fig:supp_limitations}
\end{figure}

\Cref{fig:supp_limitations} illustrates two limitations of \name{}: difficulty in recovering motion with symmetric superquadrics and in reconstructing small moving parts.
In the bottle example, superquadric symmetry allows the model to reconstruct the cap across articulation states without predicting its rotation.
In the toaster example, \name{} struggles to reconstruct the moving part, which is small relative to the whole object.

\end{document}